%% file: main.tex
\pdfoutput=1
\documentclass[10pt,a4paper]{article}
\usepackage[hmargin=2cm,vmargin=2.2cm]{geometry}
\usepackage[T1]{fontenc}
\usepackage[utf8]{inputenc}
\usepackage{lmodern}
\usepackage{xcolor}

\usepackage[numbers]{natbib}
\usepackage{amsmath}
\usepackage{amssymb}
\usepackage{amsthm}
\usepackage{graphicx}
\usepackage{tabularx}
\usepackage{array}
\usepackage{placeins}
\usepackage{multirow}
\usepackage{algorithm}
\usepackage{algpseudocode}
\usepackage{url}
\usepackage{listings}
\usepackage{longtable}
\usepackage{pdflscape}
\usepackage{xurl}
\usepackage[colorlinks=true,allcolors=blue]{hyperref}
\hypersetup{hypertexnames=false}
\newcolumntype{Y}{>{\raggedright\arraybackslash}X}
\newcolumntype{L}[1]{>{\raggedright\arraybackslash}p{#1}}

\input{numbers_auto}
\newtheorem{theorem}{Theorem}
\newtheorem{lemma}{Lemma}
\newtheorem{corollary}{Corollary}
\newtheorem{proposition}{Proposition}

\begin{document}
\setlength{\emergencystretch}{2em}
\title{Which functions do neural networks get wrong? A census of small networks on Boolean functions}
\author{Miit Daga\thanks{ORCID: 0009-0005-4629-458X. Email: \href{mailto:miit.daga2022@vitalum.ac.in}{miit.daga2022@vitalum.ac.in}}
\qquad Swarna Priya Ramu\thanks{Corresponding author. ORCID: 0000-0002-8287-9690. Email: \href{mailto:swarnapriya.rm@vit.ac.in}{swarnapriya.rm@vit.ac.in}}\\[6pt]
\normalsize School of Computer Science Engineering and Information Systems,\\
\normalsize Vellore Institute of Technology, Vellore 632014, Tamil Nadu, India}
\date{}
\maketitle

\begin{abstract}
A neural network can fit every example shown and still be wrong on nearly every unseen one, and it is hard to tell whether data, code or the problem itself is to blame. Averaged over all problems, every learning method is right half the time, so each must fail on some; which ones is known mainly for single functions such as parity. We map where small networks fail over all 4.3 billion Boolean functions of four and five inputs, one per symmetry type, and show that most of their answers can be predicted without training. A one-hidden-layer network sees a function's table without one row and predicts that row. Asked whether four bits are in order, rising or falling, tanh networks with 16 units get 1\% of hidden rows right and ReLU networks 74\%; another function shows the reverse. With half the rows hidden this contrast largely fades. The network tends to choose the completed table that takes less weight to fit. On random five-input functions this price rule matches 78\% of tanh and 85\% of ReLU answers, a low-degree least-squares fit 75\% and 83\%. A rule based on starting weights gains on it with width and loses with longer training; on five inputs, a vote of neighbouring rows predicts wide, briefly trained tanh networks better than either. A poor held-out score on a nearly complete binary table can come from function and activation alone, though such functions were uncommon in 32 real data sets.
\end{abstract}


\section{Introduction}\label{sec:intro}
Averaged over all possible functions, every learning method is right half the time on inputs it has not seen \citep{wolpert1996lack,schaffer1994conservation}. A network that fills gaps well on one problem must therefore fill them badly on another, and the open question is which problems are which. Take a table of four switches and a lamp, with one of the sixteen combinations never tried. A small network fits the fifteen known rows and returns an answer for the missing one. It does so whether the answer is right or wrong, and the training error is zero in both cases. In practice such an error looks like a bug or a lack of data, although it may come from the choice of activation.

Most of what is known about the wrong answers comes from single functions. Deep ReLU networks do worse than chance on unseen rows of the parity function, and a shallow network with a sine activation repairs this \citep{simon2022reverse}. Multi-layer perceptrons and support vector machines fall well below one half on tables built from exclusive-or \citep{roadknight2018teaching}. One early study did train a small network on all four-input functions, and found that accuracy on unseen rows falls, on average, as more neighbouring rows differ in output \citep{franco2001measure}. It reported averages over groups of functions, without a comparison of activations. For parity there is also an explanation of the failure: the least-norm formula that fits the visible rows can be wrong on every hidden one \citep{mingard2025characterising}. Theory describes the solution that training should approach, but in limits. A very wide ReLU network trained long enough should end at the cheapest network that separates the data, which is proved under extra assumptions, among them that training converges \citep{chizat2020implicit}. Early in training, a wide network with suitable starting weights behaves like a kernel method fixed by those weights \citep{jacot2018neural,chizat2019lazy}. For a network of sixteen units and a thousand training steps, neither limit applies by itself, and we found no study that scores both on the same hidden answers of the same networks.

\begin{figure}[!htbp]
\centering
\includegraphics[width=\textwidth]{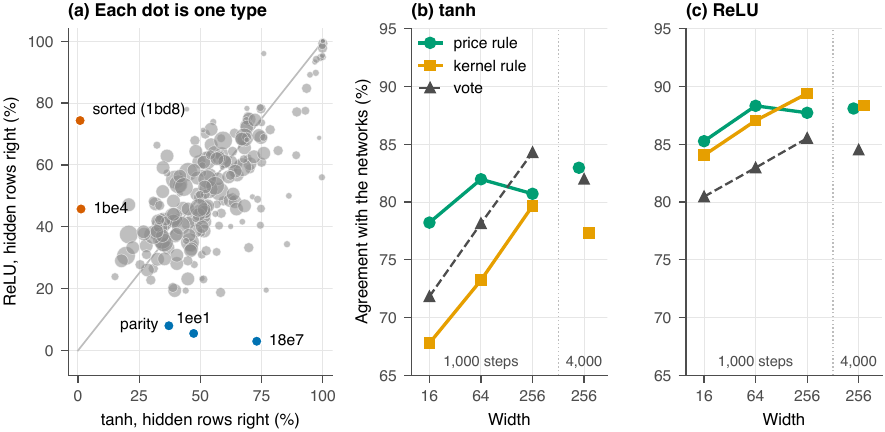}
\caption{Which functions a small network gets wrong depends on its activation, and two costs computed without training predict most of the answers. (a) Accuracy on hidden rows for all \typesFour{} types of four-input functions, tanh against ReLU, 16 hidden units, 50 random starts; the area of a dot grows with the number of functions of that type. In (a), orange marks the named functions that tanh networks almost always get wrong (below 10\%) and blue those that ReLU networks almost always get wrong; on the grey line both are equally accurate. Names such as 18e7 are truth tables in hexadecimal. (b, c) Share of the networks' answers that the price rule, the kernel rule and a vote of the five neighbouring rows predict, for tanh and ReLU, by width after 1{,}000 steps on 1{,}500 five-input types, and at width 256 after 4{,}000 steps on 500 of them. The axis starts at 65\%; a coin flip would agree on 50\%. Colours follow the legend and are unrelated to (a). Figure~\ref{fig:width}b compares the two training lengths on the same 500 types.}
\label{fig:main}
\end{figure}

We do this at a size where every case can be tested. Nobody has to choose the test problems there, so a failure cannot be put down to that choice, and the cost of a table can be computed and compared with what the network answers. A Boolean function of four or five inputs is a table with 16 or 32 rows. Up to renaming inputs and negating inputs or the output there are \typesFour{} such tables for four inputs and \typesFive{} for five, which stand for all \funcsFour{} and \funcsFive{} functions. For each one we hid one row at a time, trained tanh and ReLU networks with one hidden layer on the remaining rows, and recorded the answer for the hidden row. The five-input census alone, at 16 units and with one random start per hidden row, took \netsFive{} million networks. The average accuracy is one half, as it has to be, but the two activations fail on different functions (Figure~\ref{fig:main}a). Asked whether four bits are in order, rising or falling (``sorted'' below), tanh networks with 16 units are right on \aTanhlooSsorted\% of the hidden rows and ReLU networks on \aRelulooSsorted\%. For another function, which we call 18e7 after its truth table, the numbers are \aTanhlooSreluA\% and \aRelulooSreluA\%. Such contrasts belong to nearly complete tables. When half of the rows are hidden, no function of four inputs separates the two activations by more than \dHalfLargest{} points.

Most of these answers can be computed without training a network. One hidden row leaves two ways to complete the table, and the network tends to give the answer from the cheaper one. We call this the price rule. The price of a table is the smallest total weight of any network that fits it; for tanh we compute a lower bound on that weight. On a random sample of 1{,}500 five-input types the rule matches \priceTanh\% of the answers of tanh networks with 16 units and \priceRelu\% of those of ReLU networks, where the best rule we tried that uses neither a network nor a kernel, a least-squares fit of low degree, matches \fitSampleTanh\% and \fitSampleRelu\% and a vote of the five neighbouring rows \nearSampleTanh\% and \nearSampleRelu\%. The competing account, a kernel fixed by the starting weights, does worse than the price rule for tanh and about equally well for ReLU at this width.

The picture changes with width and training time (Figure~\ref{fig:main}b,~c). As networks get wider the kernel rule catches up, and for ReLU it is ahead at width 256. Longer training moves the balance back towards the price rule, clearly for tanh and to about level for ReLU. Wide networks mostly answer with the majority of the neighbouring rows where that majority is clear. For tanh the kernel rule is ahead of the price rule only there, and on five inputs the plain vote predicts wide tanh networks better than both rules after a thousand steps.

The paper makes the following contributions.
\begin{itemize}
\item A census of the hidden rows that small tanh and ReLU networks get right, over every Boolean function of four and five inputs, and, for four inputs, the functions that each activation gets almost always wrong and what is left of them when more rows are hidden (Section~\ref{sec:results:who}).
\item A test of two theoretical limits, the cheapest network and the kernel at the starting weights, on the same answers of the same networks, for three widths and two training lengths and next to simpler rules (Sections~\ref{sec:results:rules}, \ref{sec:results:width} and~\ref{sec:results:time}).
\item A mix of the two costs with a single weight, fixed on 1{,}500 function types, which predicts the answers on 300 others better than either cost alone (Section~\ref{sec:results:mix}).
\item A description, by the number of inputs that interact in a function, of which tables are cheap for one activation and expensive for the other, with a partial explanation for ReLU, and the exact price of one such table, $4\sqrt6$ for ``sorted'' with ReLU (Sections~\ref{sec:method:sorted} and~\ref{sec:results:why}).
\item A comparison with \realTables{} tables built from \realSets{} real data sets, in which functions that networks mostly get wrong are uncommon (Section~\ref{sec:results:real}).
\end{itemize}

A poor score on held-out rows of a small, nearly complete binary table therefore need not mean a bug or too little data. It can come from the function and the activation.

We wrote ten claims down before testing them. Table~\ref{tab:claims} lists each one with its outcome. Two did not hold: at width 16 no function is wrong without exception (claim 2), and for wide tanh networks on five inputs the kernel rule does not overtake the price rule (claim 8). The mathematical statements are proved in Appendix~\ref{app:proofs} and checked in the proof assistant Lean (Appendix~\ref{app:lean}). Section~\ref{sec:related} covers related work, Sections~\ref{sec:background} to~\ref{sec:setup} the background, the method and the experiments, and Sections~\ref{sec:results} and~\ref{sec:conclusion} the results and conclusions.

\section{Related Work}\label{sec:related}
This study builds on work about learners that fail on Boolean tables, about the cheapest network as a description of training, and about the passage between kernel behaviour and feature learning. Table~\ref{tab:comparison} sets the closest papers next to this study.

\begin{table}[!htbp]
\centering
\caption{Prior work closest to this study: setting, main finding, kind of evaluation, and what it leaves open that is taken up here. The final row summarises this study.}
\label{tab:comparison}
\footnotesize
\begin{tabularx}{\textwidth}{|L{2.1cm}|L{2.5cm}|Y|L{2.3cm}|Y|}
\hline
\textbf{Work} & \textbf{Setting} & \textbf{Key finding} & \textbf{Evaluation} & \textbf{Gap} \\ \hline
\citet{simon2022reverse} & Kernel of a network as a design target; parity & A deep ReLU network is below chance on parity, a shallow sine network is not & Held-out accuracy & All functions, where parity is one of \typesFour{} types \\ \hline
\citet{roadknight2018teaching} & Three synthetic tables: a Hadamard matrix and two built from exclusive-or & Networks and support vector machines end well below one half when few rows are hidden & Cross-validation & Which other tables fail, and a rule that says so in advance \\ \hline
\citet{franco2001measure} & All four-input functions; one network with seven hidden units, half of the rows visible & Mean accuracy falls from 1.00 to 0.35 as neighbouring rows differ more (parity: 0.50); 0.50 over all functions & Exhaustive training & Results per function and row; activations; a rule from the network's own cost; five inputs \\ \hline
\citet{mingard2025characterising} & Discrete two-layer networks as logical formulas & Prior, training path and generalisation can be followed step by step; a least-norm formula explains failure on parity & Model with Monte Carlo learning & Ordinary networks trained by gradients on every function; a least-norm rule tested row by row \\ \hline
\citet{chizat2020implicit} & Infinitely wide two-layer networks, logistic loss & Training ends at the max-margin classifier of a weight-based norm, if it converges (ReLU: under stronger assumptions) & Theorem, simulations & Finite width and time; tanh; a test answer by answer \\ \hline
\citet{kowalczyk2005analysis} & Kernel machines on data whose similarities depend only on class & Hidden points are all right or all wrong, up to a threshold, for every split with both classes on each side & Theorem & Neural networks; tables without that symmetry; a single hidden row \\ \hline
\citet{abbe2024generalization} & Boolean functions with a region never seen & Several network classes learn the solution with least weight on high-order terms & Theory for sparse functions, experiments & Small dense tables, in which every input matters \\ \hline
\citet{mingard2025deep} & Fully connected tanh networks; functions of seven binary inputs & The prior over functions at random weights, with the errors on the data, predicts where training ends & Prior estimated by sampling, trained networks & Which functions fail, on which rows; the costs of the two training limits \\ \hline
\citet{ardeshir2023intrinsic} & Smallest-norm ReLU networks that fit parity & The norm needed, up to constants, and bounds on the sample size & Theorem & Exact values for other functions; trained networks \\ \hline
\citet{woodworth2020kernel} & Diagonal linear networks and matrix factorisation, regression & Starting scale, width and depth move the solution between a kernel and a sparse limit; a similar change in ReLU networks on images & Theorem, experiments & Answers function by function and row by row; tanh \\ \hline
\citet{moroshko2020implicit}; \citet{lyu2024dichotomy} & Classification with diagonal linear or smooth homogeneous models & With large starting weights, training starts near a kernel solution and ends near a margin solution & Theorem, experiments & How far small tanh and ReLU networks have moved after a given number of steps \\ \hline
\textbf{This work} & \textbf{All Boolean functions of four and five inputs; one-hidden-layer tanh and ReLU networks} & \textbf{Failures depend on the activation; the price rule predicts most answers at width 16, and its lead over a kernel rule shrinks with width} & \textbf{Complete census, claims fixed in advance, samples for the rules} & \textbf{Open: more inputs, many hidden rows, a margin theorem for tanh} \\ \hline
\end{tabularx}
\end{table}

\subsection{Failures on Boolean functions}\label{sec:related:fail}
A learner that is reliably wrong on hidden data has been called anti-learning. \citet{kowalczyk2005analysis} proved it for kernel machines on data where the similarity of two points depends only on their classes. If points are always less similar within a class than between classes, then, with a suitable threshold, every hidden point is wrong; if they are always more similar, every hidden point is right. Both classes must occur among the hidden points. \citet{roadknight2018teaching} showed the effect in classroom examples. On a Hadamard matrix and two tables built from exclusive-or, naive Bayes got none of the hidden rows right when one row was hidden at a time. A multi-layer perceptron was always wrong on the first table and fell well below 50\% on the other two as fewer rows were hidden. Decision trees go the same way on parity as the training share grows \citep{lisitsa2023strong}. These papers study a few chosen tables or one special family. \citet{franco2001measure} covered all \funcsFour{} functions of four inputs with a network of seven hidden units trained on half of the rows, with a quarter used to stop training, and ordered them by the share of neighbouring rows with different outputs. Mean accuracy on unseen rows fell with this measure from 1.00 to 0.35, with parity and its negation as an exception at 0.50; a later paper extends the approach \citep{franco2006generalization}. For eight inputs he argued from the average of one half that some very complex functions must fall below it, and confirmed this with networks of 1 to 45 hidden units. The results are averages over groups of functions, without a comparison of activations or a prediction for single rows. Our neighbour vote (Section~\ref{sec:setup:other}) applies the same idea row by row.

For networks trained by gradients, \citet{abbe2024generalization} hid a whole region of the input space, for instance every row in which one chosen bit is $-1$. They showed for sparse functions that several model classes pick the solution with the least weight on high-order terms, and noted that the preference can become weak when all or nearly all inputs matter, which is our setting. On our five-input tables their rule matches \mindegTanh\% of the tanh answers and \mindegRelu\% of the ReLU answers, close to a coin flip. A least-squares fit restricted to low levels, which need not interpolate, does far better (Section~\ref{sec:results:rules}). \citet{mingard2025characterising} followed a discrete network from its prior to its final formula, with Monte Carlo steps in place of gradients. For full parity they saw accuracy on unseen rows get worse with more training rows, and explained it by the least-norm formula that fits the visible rows, which can miss every hidden one. The price rule carries this idea over to ordinary networks and to all functions. Neither paper compares activations in fully trained networks, although \citet{abbe2024generalization} show for random features that the preference is weaker with ReLU than with a polynomial activation, and \citet{teney2024neural} found that untrained networks already prefer simple or complex functions depending on the activation.

Which function a network represents at random weights is itself a possible predictor. \citet{valle2018deep} sampled ReLU networks with seven binary inputs and found that simple functions come up far more often than complex ones. For one target function they also compared how often training ends at each individual function with a Gaussian process posterior, and found close agreement. For ten-layer tanh networks on inputs of the same size, \citet{mingard2025deep} combined this prior with the errors on the training data and predicted from it how complex and how wrong the trained function is. \citet{mingard2021sgd} extended the comparison with the posterior to networks trained mostly on image and text data. These studies predict the outcome of training from a prior over functions, for chosen targets. We compare two other predictors, the cheapest network and the tangent kernel, row by row and on samples that stand for all functions.

\subsection{The cheapest network}\label{sec:related:cheap}
The least total weight with which a one-hidden-layer network of any width fits a function is a norm, given by a convex problem over hidden units \citep{bach2017breaking}. It is known as the variation norm or $\mathcal F_1$ norm. \citet{savarese2019infinite} worked the norm out for ReLU networks with a single input, and \citet{ongie2020function} for several inputs. \citet{pilanci2020neural} showed that training a two-layer ReLU network of finite but sufficient width with weight decay can itself be written as a convex program. For parity on $d$ inputs, \citet{ardeshir2023intrinsic} proved that the norm grows like $d$, but like $d^{3/2}$ if all hidden units look in the same direction, and that the smallest-norm solution generalises poorly when far fewer than $d^2$ examples are given. The price used in this paper is a norm of the same family. We charge the shifts of the hidden units, as \citet{bach2017breaking} and \citet{chizat2020implicit} do, whereas \citet{savarese2019infinite}, \citet{ongie2020function} and \citet{ardeshir2023intrinsic} leave them free, so our values cannot be compared directly with theirs. We also compute the price for tanh.

Why training should end at the cheapest network is a separate question. Gradient descent on a linear classifier converges to the direction of maximum margin \citep{soudry2018implicit}. In homogeneous networks a normalised margin grows once the loss is small, and the limits are stationary points of a margin problem \citep{lyu2020gradient}. \citet{chizat2020implicit} proved the statement closest to the one tested here: at infinite width, for smooth homogeneous units and losses such as the logistic one, the limit of gradient flow is a max-margin classifier for a norm of this kind, provided that training converges. For ReLU units they prove it under stronger assumptions. With a weak penalty on the weights the statement holds for the global minimum of the loss: in homogeneous networks it is the max-margin network, which \citet{wei2019regularization} contrast with the tangent kernel. Homogeneity rules out tanh, and nothing is said about sixteen units or a thousand steps. We treat the theorem as a hypothesis about finite networks of both kinds and test it on every hidden row.

\subsection{Between kernel and feature learning}\label{sec:related:regimes}
With suitable scaling and infinite width, training a network is regression with a fixed kernel, the tangent kernel at the starting weights \citep{jacot2018neural}. \citet{chizat2019lazy} traced this behaviour to the scale of the model and showed that it can occur at any width. On the Boolean cube the eigenvectors of such a kernel are the parity functions, and its spectrum indicates which of them are easy to learn \citep{yang2019fine}. For inputs on a sphere, two-layer ReLU networks without shifts cannot learn odd frequencies above one at all \citep{basri2019convergence}. \citet{simon2023eigenlearning} proved a conservation law: summed over a complete orthogonal set of target functions, what a kernel can learn equals the number of examples without a ridge penalty, and is less with one. This sharpens the average of one half. From it they derived that every rotation-invariant kernel needs a number of examples exponential in the number of inputs to learn full parity with a small squared error. Theorem~\ref{thm:always} below is close to a consequence of the same law; it concerns a single hidden row and says on which side of zero the answer falls.

Between the two limits the picture is a gradual passage. \citet{woodworth2020kernel} computed it exactly for diagonal linear networks, where a larger starting scale moves the solution towards the kernel, and studied width in a matrix factorisation model with the same outcome. They also showed a similar transition in the test error of ReLU networks on images. \citet{chizat2020implicit} illustrate both stages within one training run of a wide ReLU network on two-dimensional data, and \citet{geiger2020disentangling} map the change between the two regimes by width and output scale for networks trained on images. On images, \citet{lee2020finite} compared trained networks of finite width with their kernels at length; kernels did better than fully connected networks, and a large learning rate or weight decay broke the match between the two. In classification the passage also depends on how far the loss is driven down: \citet{moroshko2020implicit} found that some limits are reached only at training losses far below those used in practice, and \citet{lyu2024dichotomy} proved that homogeneous networks with large starting weights and small weight decay stay near a kernel solution for a long time and then turn to a margin solution. These theorems concern simplified or homogeneous models. For ordinary tanh and ReLU networks they suggest a direction that can be checked: more width should move the answers towards the kernel, and more training steps towards the cheapest network.

\subsection{Open questions}\label{sec:related:gaps}
The papers above leave open which functions each activation gets wrong, row by row, when nobody chooses the examples. They also do not say how well each limit describes small finite networks, for tanh in particular, where we know of no margin theorem of this kind, or how this changes with width and training length. Enumeration answers the first point. For the other two we compute both costs for the same tables and score them against the answers of the same trained networks.

\section{Background and Fundamentals}\label{sec:background}
This section fixes the notation for Boolean functions and hidden rows, and recalls what is known about kernels and about networks of least weight on such tables. The theorems and propositions are proved in Appendix~\ref{app:proofs}. Lemma~\ref{lem:loo} there is the classical leave-one-out formula, used for tangent kernels by \citet{bachmann2022generalization}, and the part of Proposition~\ref{prop:amgm} on ReLU is the usual rescaling argument \citep{savarese2019infinite,ongie2020function}. Theorems~\ref{thm:allornothing} and~\ref{thm:always} apply the former to functions on a single level; we have not found them stated in this form.

\subsection{Boolean functions, types and levels}\label{sec:back:functions}
We write the inputs as $x\in Q=\{-1,1\}^n$ and the function as $f:Q\to\{-1,1\}$, so that $f$ is a table with $N=2^n$ rows. Two functions have the same \emph{type} if one becomes the other by renaming inputs, negating inputs or negating the output. In circuit design these are the NPN classes, whose number is known \citep{harrison1963number}. There are \typesFour{} of them for $n=4$ and \typesFive{} for $n=5$, and their sizes add up to all \funcsFour{} and \funcsFive{} functions. A network whose random starting weights are symmetric around zero and have the same law for every input cannot tell the members of a type apart, so its expected accuracy is the same for all of them. One function per type is therefore enough, if each result is weighted by the number of functions in the type.

Every such function is a sum of products of inputs,
\begin{equation}
\begin{aligned}
f(x)&=\sum_{T\subseteq\{1,\dots,n\}}\hat f(T)\,\chi_T(x),\\
\chi_T(x)&=\prod_{i\in T}x_i,\qquad \sum_T\hat f(T)^2=1
\end{aligned}
\label{eq:fourier}
\end{equation}
\citep{odonnell2014analysis}. The \emph{level} of a product is the number $|T|$ of inputs in it, and the weight of level $d$ is the sum of $\hat f(T)^2$ over all $T$ with $|T|=d$. By \eqref{eq:fourier} the weights add up to one, so they say what share of the function is due to single inputs, pairs, triples and so on. Parity of four bits has all its weight on level 4. The function ``sorted'', which is $1$ if $x_1\le x_2\le x_3\le x_4$ or $x_1\ge x_2\ge x_3\ge x_4$ and $-1$ otherwise, has all its weight on level 2, although it depends on all four inputs. \citet{ambainis2006polynomial} introduced a function of this type in the study of quantum algorithms.

\subsection{Hidden rows and the average of one half}\label{sec:back:hidden}
A learner receives the pairs $(x,f(x))$ for every row except one, the hidden row $r$, and returns a prediction for $f(r)$. Exactly two functions agree with what it has seen: $f$ itself and its \emph{rival} $f^r$, which equals $f$ except that $f^r(r)=-f(r)$. The learner cannot tell the two apart, and an answer that is right for one of them is wrong for the other. This gives the average of one half.

\begin{theorem}\label{thm:nfl}
For every learner, deterministic or random, and every row $r$, the probability of predicting $f(r)$ correctly, averaged over all $2^N$ functions $f$, is exactly $1/2$. The same holds for the expected share of correct predictions on any fixed non-empty set of hidden rows.
\end{theorem}

Theorem~\ref{thm:nfl} is a small case of the no-free-lunch results \citep{wolpert1996lack,schaffer1994conservation}; \citet{franco2001measure} gave the same pairing argument for Boolean functions. It also tests our code, because a census with one hidden row must average one half up to sampling error. Using one function per type needs a learner that treats all members of a type alike (Corollary~\ref{cor:types} in Appendix~\ref{app:proofs}); nearest neighbours with ties broken by the order of the rows do not, and average 0.427 over the types. The theorem also requires that the hidden rows are chosen without looking at the labels. Hiding one row of each class, our second design, does look at them, and its average is free to differ from one half.

\subsection{Kernels are all right or all wrong on a single level}\label{sec:back:kernels}
A kernel method predicts $f(r)$ from the similarity of $r$ to the visible rows. The statements here concern kernel regression; the kernel rule of Section~\ref{sec:method:kernel} uses a margin instead. Let $K(x,y)=\kappa(\langle x,y\rangle)$ be strictly positive definite on $Q$, let $\lambda\ge0$, and let $p_r$ be the value at $r$ of kernel ridge regression fitted to the other $N-1$ rows, with interpolation as the case $\lambda=0$. The products $\chi_T$ are the eigenvectors of $K$, and the eigenvalue of $K+\lambda I$ depends only on the level; write it $\mu_{|T|}$. Let $H$ be the harmonic mean of the $N$ eigenvalues.

\begin{theorem}\label{thm:allornothing}
If all the weight of $f$ is on one level $d$, then for every row $r$
\begin{equation}
f(r)\,p_r=1-\frac{H}{\mu_d}.
\label{eq:allornothing}
\end{equation}
\end{theorem}

The right-hand side of \eqref{eq:allornothing} does not contain $r$. A kernel is therefore right on every row of such a function if $\mu_d>H$ and wrong on every row if $\mu_d<H$. ``Sorted'' and parity are of this kind. \citet{kowalczyk2005analysis} proved a statement of the same form for data whose similarities depend only on class; theirs allows other learners and splits that hide rows of both classes, and ours covers functions like ``sorted'' whose similarities do not follow the classes. We also checked \eqref{eq:allornothing} numerically on every such function of four and five inputs. Since a harmonic mean lies strictly between the smallest and the largest value unless all are equal, some level always falls on the wrong side.

\begin{theorem}\label{thm:always}
Unless $\mu_0,\dots,\mu_n$ are all equal, there is a level on which the kernel predicts every parity function wrongly on every row, and another on which it predicts every parity function correctly on every row. If they are all equal, then $p_r=0$ for every $f$ and every $r$.
\end{theorem}

Averaged over all $N$ parity functions, \eqref{eq:allornothing} gives zero, which for $\lambda=0$ is what the conservation law of \citet{simon2023eigenlearning} gives for $N-1$ training rows. For functions with weight on several levels the rows no longer share one value, but their mean is still a weighted sum over levels (Theorem~\ref{thm:margin} in Appendix~\ref{app:proofs}). No theorem of this kind is known to us for trained networks, which is one reason for a census.

\subsection{The price of a table}\label{sec:back:price}
A network with one hidden layer and activation $\varphi$ computes
\begin{equation}
g(x)=c+\sum_{j=1}^{m}a_j\,\varphi(\langle w_j,x\rangle+b_j),\qquad \theta_j=(w_j,b_j).
\label{eq:net}
\end{equation}
It separates $f$ with margin 1 if $f(x)g(x)\ge1$ on every row. We define its cost as $\sum_j(a_j^2+\|\theta_j\|^2)$, the sum of its squared weights with the output constant $c$ left out. Since $a^2+\|\theta\|^2\ge2|a|\|\theta\|$, no network that separates $f$ can cost less than
\begin{equation}
\begin{aligned}
\gamma_\varphi(f)=\inf\Bigl\{&2\sum_{j}|a_j|\,\|\theta_j\|\ :\\
&g\text{ separates }f\text{ with margin }1\Bigr\},
\end{aligned}
\label{eq:price}
\end{equation}
where $g$ in \eqref{eq:net} may have any number of units. We call $\gamma_\varphi(f)$ the \emph{price} of $f$. It depends on the table and the activation and on nothing else, in particular not on a width or on training.

\begin{proposition}\label{prop:amgm}
Every network that separates $f$ with margin $1$ has cost at least $\gamma_\varphi(f)$. If $\varphi(tz)=t\varphi(z)$ for all $t>0$, as for ReLU, the lowest cost over all widths equals $\gamma_\varphi(f)$.
\end{proposition}

For ReLU the price is thus the cost of the cheapest network. A tanh unit cannot be rescaled, and there the price is only a lower bound. How loose it is depends on the function. Searching for cheap tanh networks from many random starts, we found one with four units that reaches the price of ``sorted'' within the 0.2\% tolerance of our search, but none for parity that costs less than \realparityCost{}, against a price of \pTanhparity. For tanh networks the use of the price therefore rests on the experiments alone.

\begin{proposition}\label{prop:invariant}
$\gamma_\varphi$ takes the same value on all functions of one type.
\end{proposition}

Proposition~\ref{prop:invariant} means that \typesFour{} prices per activation cover all functions of four inputs, and that the price of a rival can be looked up once its type is known.

\section{Methodology}\label{sec:method}
We first describe how the answers of the networks are recorded, then the two rules that try to predict them, the mix of both, and one function worked out by hand.

\subsection{The census}\label{sec:method:census}
\begin{figure}[!htbp]
\centering
\includegraphics[width=\textwidth]{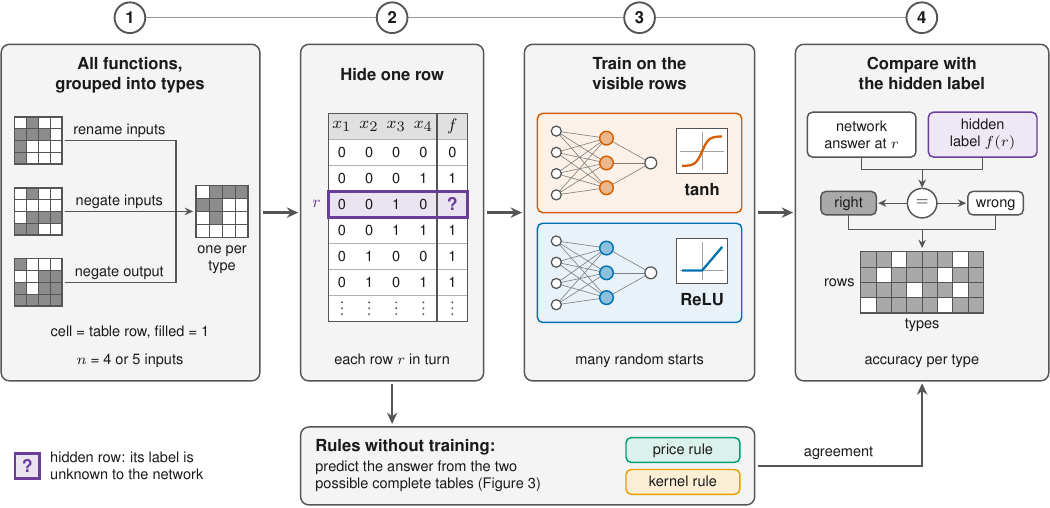}
\caption{The census. One function stands for each type (1); every row is hidden in turn (2); tanh and ReLU networks are trained on the visible rows (3); their answers are compared with the hidden labels (4). Two rules predict the same answers without training a network. Tables are drawn with bits; a bit $b$ stands for the value $1-2b$. The number of random starts is 50 for four inputs (20 at width 256) and 1 in the five-input census.}
\label{fig:census}
\end{figure}

For every type we take one function, hide rows of its table, train networks on the visible rows from random starting weights and read the sign of the output on the hidden rows (Figure~\ref{fig:census}, Algorithm~\ref{alg:census}). A network counts only if it fits every visible row, and we report the share that does. In the main design one row is hidden at a time, which gives $2^n$ problems per function. A row is fitted if the sign of the output is right on it. If the full table is balanced, the visible rows contain one more example of the class that is not hidden, and a learner that leans towards the majority is pushed to the wrong answer. A second design therefore hides one row of each class at once, for 16 random pairs per function, so the majority says nothing about the hidden rows. It leaves out the two types with fewer than two rows in one class. A third design hides half of the rows at random, with 16 choices per function that are the same for both activations. The accuracy of a type is the share of right answers over its hidden rows and random starts, and averages over functions weight each type by its size. We call the three designs one row, one per class and half. Row $i=0,\dots,N-1$ is the input with $x_j=1-2\beta_j$, where $\beta_j$ is the $j$-th binary digit of $i$ counted from the lowest. We write a function as its truth table in hexadecimal: bit $i$ of the code is the output on row $i$, and again a bit $b$ stands for the value $1-2b$. A type is named by the smallest code among its members. ``Sorted'' has the code 2e74 and belongs to type 1bd8; four-bit parity belongs to type 6996.

\begin{algorithm}[!htbp]
\caption{The census for $n$ inputs and one activation}
\label{alg:census}
\begin{algorithmic}[1]
\Require one function $f_t$ and the size $s_t$ of every type $t$; number of random starts $S$
\For{every type $t$ and every row $r$}
  \For{$k=1,\dots,S$}
    \State draw random starting weights
    \State train on $(x,f_t(x))$ for all $x\ne r$
    \If{the network fits every visible row}
      \State record whether $\operatorname{sign} g(r)=f_t(r)$
    \EndIf
  \EndFor
\EndFor
\State $A_t\gets$ share of right answers among the records of $t$
\State \Return all $A_t$ and the average $\sum_t s_tA_t/\sum_t s_t$ \Comment{expected: $1/2$ if all networks fit}
\end{algorithmic}
\end{algorithm}

With one hidden row, the answer of a fitted network completes the table, either to $f$ or to its rival $f^r$. Every rule in this paper predicts this choice. We score a rule by how often it names the answer that the network gave, whether that answer was right or wrong. A rule that foresaw all failures and all successes would score 100\%, and a rule that always expects the right answer scores 50\%.

\subsection{The price rule}\label{sec:method:price}
\begin{figure}[!htbp]
\centering
\includegraphics[width=\textwidth]{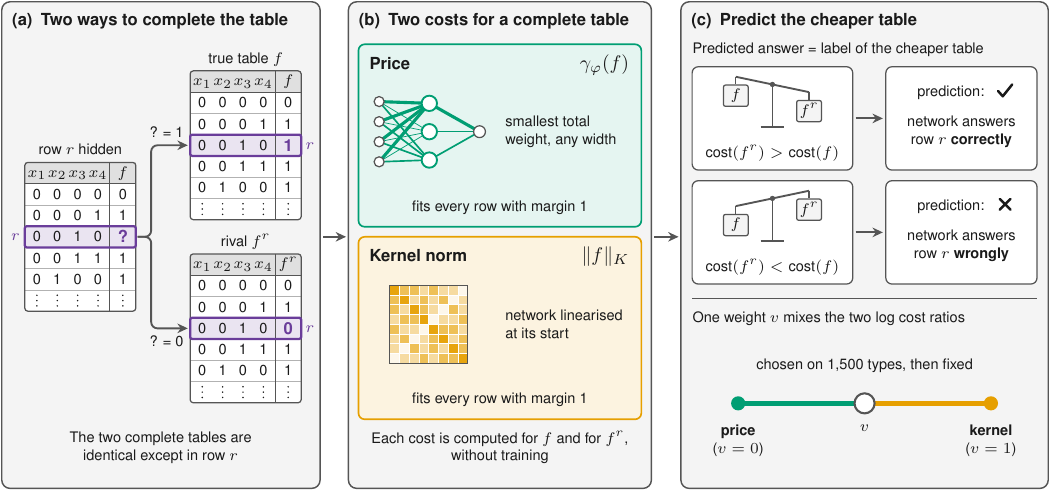}
\caption{The two rules. (a) A hidden row leaves two complete tables, the true one and its rival. (b) Each table has a price, the least total weight of a network that fits it with margin 1 (for tanh, a lower bound on it), and a kernel norm, the least norm of a function in the network's own kernel that does the same. (c) The predicted answer comes from the cheaper table; a weight $v$ mixes the two costs. Bits as in Figure~\ref{fig:census}.}
\label{fig:rules}
\end{figure}

The \emph{price rule} says that the network completes the table to the cheaper of the two: it expects the right answer if $\gamma_\varphi(f)<\gamma_\varphi(f^r)$ and the wrong one if $\gamma_\varphi(f)>\gamma_\varphi(f^r)$ (Figure~\ref{fig:rules}). No network is trained for this. The rule is close to, but not the same as, the limit described by \citet{chizat2020implicit}. Their limit is the cheapest network on the visible rows, and its answer is whatever that network outputs at $r$. We price two complete tables instead, which asks for margin 1 on the hidden row as well. Their norm charges the shifts as ours does, but their network has no output constant, whereas ours has one that is not charged. Both versions are compared in Section~\ref{sec:results:rules}. Pricing complete tables is also practical, because one list of prices, one per type, answers every hidden-row problem. For the full five-input census even that list is long, and there we replace the price by a \emph{trained cost}, the lowest value of loss plus weight penalty that a few networks reach on the complete table.

Computing \eqref{eq:price} is a linear program with one variable for every possible hidden unit, of which there are infinitely many. We solve its dual, which has one weight $u(x)\ge0$ for each row, and one constraint for each unit $\theta=(w,b)$:
\begin{equation}
\begin{aligned}
\max_{u\ge0}\ &\sum_xu(x)\quad\text{subject to}\quad\sum_xu(x)f(x)=0,\\
&\frac{\bigl|\sum_xu(x)f(x)\varphi(\langle w,x\rangle+b)\bigr|}{2\|\theta\|}\le1\ \text{ for all }\theta\ne0.
\end{aligned}
\label{eq:dual}
\end{equation}

\begin{proposition}\label{prop:dual}
If $u$ satisfies all constraints of \eqref{eq:dual}, then $\gamma_\varphi(f)\ge\sum_xu(x)$.
\end{proposition}

Algorithm~\ref{alg:price} starts from a fixed list of units, solves \eqref{eq:dual} over the list, looks for units that break the constraint by gradient ascent on its left-hand side, and adds them. If the worst unit found reaches the value $\sigma$, dividing $u$ by $\sigma$ satisfies every constraint, as far as the search can tell, and Proposition~\ref{prop:dual} then places the price between $P/\sigma$ and $P$, where $P$ is the current solution. We stop at $\sigma\le1.002$; one of the 49{,}500 ReLU tables of the first sample ended at 1.019. A table with a single label has price 0. The search is not exhaustive, so we checked \checkedTables{} tables with a much wider one. Where that search settled, the errors are below one percent (Table~\ref{tab:accuracy} in Appendix~\ref{app:more}); on the other \unsettledTables{} tables the price is known less exactly.

\begin{algorithm}[!htbp]
\caption{The price of a table}
\label{alg:price}
\begin{algorithmic}[1]
\Require labels $f$, activation $\varphi$, list $L$ of units $(w,b)$, tolerance $\tau=0.002$
\State $D\gets$ 300 random units of $L$
\Repeat
  \State solve \eqref{eq:dual} with the units in $D$; let $u$ be the solution and $P=\sum_xu(x)$
  \State $C\gets$ the 100 units of $L$ with the largest left-hand side in \eqref{eq:dual}
  \If{the largest value exceeds 1.02}
    \State add to $D$ the units of $C$ that exceed 1; start the next round
  \EndIf
  \State move the best 48 units of $C$ uphill on that left-hand side for 60 steps
  \State $\sigma\gets$ the largest left-hand side found, at least 1
  \State add to $D$ all units found that exceed 1
\Until{$\sigma\le1+\tau$ or 250 rounds are over}
\State \Return $P$ and $\sigma$
\end{algorithmic}
\end{algorithm}

\subsection{The kernel rule}\label{sec:method:kernel}
The second rule describes a network that hardly moves from its starting weights. Such a network behaves like a kernel method whose kernel is the inner product of its gradients at the start \citep{jacot2018neural}. For the networks used here, with $m$ hidden units and the starting distribution of Section~\ref{sec:setup:nets}, averaging over that distribution gives
\begin{equation}
K_m(x,x')=m\,A(x,x')+B(x,x')\bigl(\langle x,x'\rangle+1\bigr)+1,
\label{eq:kernel}
\end{equation}
where $A$ and $B$ are the averages of $\varphi(h)\varphi(h')$ and $\varphi'(h)\varphi'(h')$ over a random unit with inputs $h$ and $h'$ at the rows $x$ and $x'$. The three terms come from the output weights, the hidden weights and the output constant. Width enters through the first term, so each width has its own kernel. The last term has no effect on the rule below, which allows a free constant. We define the \emph{kernel norm} $\|f\|_K$ as the least norm of a function $q$ in the space of $K_m$ such that $f(x)(q(x)+c)\ge1$ on every row for some constant $c$. This is a support vector machine without slack \citep{cortes1995support}. The \emph{kernel rule} expects the right answer if $\|f\|_K<\|f^r\|_K$. Margin and free constant are the same as in \eqref{eq:price}, so the two rules differ only in how a function is charged. With exact interpolation in place of the margin, the usual tangent kernel of Section~\ref{sec:setup:other} predicts ReLU networks less well (Table~\ref{tab:rules}).

\subsection{Mixing the two costs}\label{sec:method:mix}
If each of the two costs tells something about a network that the other does not, a weighted sum of them should predict it better than either. For a hidden row $r$ let
\begin{equation}
s_v(f,r)=(1-v)\log\frac{\gamma_\varphi(f^r)}{\gamma_\varphi(f)}+v\,\rho\log\frac{\|f^r\|_K}{\|f\|_K},
\label{eq:mix}
\end{equation}
and expect the right answer if $s_v(f,r)>0$. The case $v=0$ is the price rule and $v=1$ the kernel rule. Each logarithm is cut off at $\pm3$, because a table with a single label costs nothing. The constant $\rho$ is the ratio of the standard deviations of the two logarithms on 1{,}500 types and gives both terms the same spread. The value of $v$ depends on this scale. For every activation and width we chose the $v$ on a grid of 41 values that agreed best with the networks on the same 1{,}500 types. We then fixed $v$ and $\rho$ and tested \eqref{eq:mix} on 300 types that had played no part in choosing them or in any comparison of price and kernel. The five-input census had covered these types too, with other starting weights.

\subsection{One function by hand}\label{sec:method:sorted}
``Sorted'' shows how a table can be cheap for one activation. Two ReLU units with opposite inputs add up to an absolute value, $|z|=\varphi(z)+\varphi(-z)$, and two absolute values are enough for this function.

\begin{proposition}\label{prop:sorted}
Let $s(x)=1$ if $x_1\le x_2\le x_3\le x_4$ or $x_1\ge x_2\ge x_3\ge x_4$, and $s(x)=-1$ otherwise. Then for all $x\in\{-1,1\}^4$
\begin{equation}
s(x)=\tfrac12\bigl(|x_2+2x_3+x_4|-|2x_1-x_2+x_4|\bigr),
\label{eq:sorted}
\end{equation}
and $\gamma_{\mathrm{ReLU}}(s)=4\sqrt6\approx9.80$. This is also the lowest cost, over all widths, of a ReLU network that separates $s$ with margin $1$.
\end{proposition}

The four units in \eqref{eq:sorted} have output weights of size $\tfrac12$ and input weights of length $\sqrt6$, which gives the cost $2\cdot4\cdot\tfrac12\sqrt6$. That nothing cheaper exists follows from Proposition~\ref{prop:dual} with equal weights $\sqrt6/4$ on all 16 rows. The constraint for all units reduces to 512 sign patterns, which a computer found and Lean checks one by one. An absolute value does not change when all inputs are negated, and neither does a product of two inputs. A product of three does change sign. Functions made of pairs should therefore be cheap for ReLU and functions made of triples expensive. That ReLU units are weak on odd levels above one is known for random features \citep{abbe2024generalization} and for networks without shifts \citep{basri2019convergence}; here it appears in the price. The tanh function is odd, so without shifts its units give odd levels only, and one might expect the opposite. With shifts this argument no longer holds, and the price of ``sorted'' for tanh is \pTanhsorted{}, about twice that of ReLU. Section~\ref{sec:results:why} tests the pattern on all types.

\section{Experimental Setup}\label{sec:setup}
The experiments fall into two parts. Networks are trained on hidden-row problems, and costs are computed for the same tables without looking at the networks. This section gives the settings of both, the simpler rules used for comparison, the real tables, and the claims written down in advance.

\subsection{Networks}\label{sec:setup:nets}
All main experiments use \eqref{eq:net} with $\varphi=\tanh$ or ReLU. Input weights start from a normal distribution with variance $1/n$, shifts $b_j$ with variance 1 and output weights with variance $1/m$; the constant $c$ starts at zero. Training minimises the sum of the logistic losses over the visible rows with Adam \citep{kingma2014adam} at learning rate 0.01 and its default decay rates, using all visible rows in each of 1{,}000 steps and no weight decay. Table~\ref{tab:settings} lists the experiments. With four inputs we could afford 50 random starts for each hidden row. With five inputs the census uses one start, but every problem is met from both sides: hiding row $r$ of $f$ and hiding row $r$ of $f^r$ leave the same visible rows, and the two networks start from different weights.

\begin{table}[!htbp]
\centering
\caption{Experiments with networks. All use one hidden layer, tanh and ReLU, Adam at learning rate 0.01 and no weight decay. ``Types'' counts function types and ``Hidden'' the hidden rows; with four inputs there are 50 starts, 20 at width 256; the samples were drawn in proportion to the number of functions of a type, so that plain averages stand for all functions. The first sample was drawn with replacement and holds 1{,}497 different types.}
\label{tab:settings}
\footnotesize
\begin{tabularx}{\textwidth}{|L{2.9cm}|c|L{2.7cm}|c|c|c|c|Y|}
\hline
\textbf{Experiment} & \textbf{Inputs} & \textbf{Types} & \textbf{Hidden} & \textbf{Width} & \textbf{Steps} & \textbf{Starts} & \textbf{Used for} \\ \hline
Census, four inputs & 4 & all \typesFour{} & 1 & 16, 64, 256 & 1{,}000 & 50 or 20 & Failures by function and width \\ \hline
Census, one row of each class & 4 & all with two rows per class & 2 & 16, 64, 256 & 1{,}000 & 50 or 20 & Failures without a majority effect \\ \hline
Census, half of the rows & 4 & all \typesFour{} & 8 & 16, 64, 256 & 1{,}000 & 50 or 20 & Failures with fewer visible rows \\ \hline
Census, five inputs & 5 & all \typesFive{} & 1 & 16 & 1{,}000 & 1 & Trained-cost rule; other rules on the first sample \\ \hline
Width & 5 & sample of 1{,}500 & 1 & 16, 64, 256 & 1{,}000 & 8 & Price and kernel rules by width \\ \hline
Longer training & 5 & first 500 of the sample & 1 & 256 & 4{,}000 & 8 & Rules by training length \\ \hline
New sample & 5 & 300 types not in the sample & 1 & 16, 64, 256 & 1{,}000 & 8 & Test of the mix \\ \hline
\end{tabularx}
\end{table}

Seven further activations, widths 4 and 8, other learning rates and starting scales, gradient descent with momentum, and networks with two and three hidden layers were run on four inputs only. They show how far the picture depends on the settings (Table~\ref{tab:other} in Appendix~\ref{app:more}).

\subsection{Costs}\label{sec:setup:costs}
We computed prices with Algorithm~\ref{alg:price} for all \typesFour{} types of four inputs, for the 1{,}500 sampled types of five inputs and their 32 rivals each, and for the 300 new types and their rivals (for 20 of these types the ReLU prices were computed again with the same code after a solver failure, before the test). The list $L$ holds all units whose input weights are whole numbers from $-2$ to $2$ and whose shifts lie between $-n$ and $n$ in half steps, scaled to length 1; for tanh, where the length of a unit matters, each appears at seven lengths from 0.5 to 6.5. The averages $A$ and $B$ in \eqref{eq:kernel} come from 400{,}000 random units, and the kernel norms from the support vector solver of scikit-learn \citep{pedregosa2011scikit}. The trained cost of a table is the lowest value, over 8 starts for five inputs and 64 for four, of the training loss on the complete table plus 0.01 times the sum of squared weights, for a network with 16 units after 2{,}000 (five inputs) or 4{,}000 steps of Adam at learning rate 0.01, without charging the output constant. It exists for every type of both sizes. With four inputs we also used penalties 0.001 and 0.1, which changes the agreement of Section~\ref{sec:results:why} by at most one point (\penaltyLowTanh\% and \penaltyHighTanh\% for tanh, \penaltyLowRelu\% and \penaltyHighRelu\% for ReLU).

\subsection{Other rules}\label{sec:setup:other}
We compare the price and kernel rules with the following others. The \emph{neighbour vote} takes the majority of the rows that differ from the hidden row in one input. The \emph{low-level rule} follows \citet{abbe2024generalization} and answers with the sign of the interpolating function that has the least weight on high levels; with one hidden row this is the one with no weight on level $n$. The \emph{low-degree fit} is the least-squares fit of the visible rows by products of at most $d$ inputs, read at the hidden row. We use $d=1$ for tanh and $d=2$ for ReLU, the degrees that agree best with the networks; both this choice and the rule itself were made after the planned tests. If the fit gives exactly zero (\fitTies\% of the rows for $d=2$ on five inputs), it counts one half. The \emph{direct rule} computes the cheapest network on the visible rows only and reads its output at the hidden row, as the theorem of \citet{chizat2020implicit} suggests, apart from our free output constant. It needs one linear program per hidden row and was computed for the first \directTypesTanh{} (tanh) and \directTypesRelu{} (ReLU) types of the sample. We also apply the trained cost of one activation to the networks of the other.

Five fixed kernels are used as exact interpolators, with $\lambda=0$ and no free constant. Two are Gaussian, $\exp(-\eta\|x-x'\|^2)$ with $\eta=0.1$ and $\eta=0.5$. The third is the \emph{usual tangent kernel} of a wide ReLU network, in which input weights and shifts start with the same variance. The last two, one for tanh and one for ReLU, are $A(x,x')+B(x,x')(\langle x,x'\rangle+1)$ with $A$ and $B$ from \eqref{eq:kernel}. They give both layers equal weight whatever the width, and we call them tangent kernels with equal layer weights. The usual ReLU tangent kernel is also used with margin 1 and a free constant, like the network's own kernel.

No fixed rule can reach 100\%, because two networks with different starting weights often answer the same problem differently. We therefore estimate a \emph{ceiling}, the agreement of the best possible fixed answer for each hidden row. From the eight starts per row we estimate by maximum likelihood how the chance $p$ of a right answer is distributed over rows (on a grid of 101 values), and take the mean of $\max(p,1-p)$. Eight starts fix this value only to within one or two points. We had planned to choose the best answer on four starts and to score it on the other four. This split estimate is too low (\splitCeilTanhS{} to \splitCeilTanhL\% for tanh, \splitCeilReluS{} to \splitCeilReluL\% for ReLU), because four starts often pick the wrong answer. The ceiling also takes the place of a planned estimate of the share of answers that are due to the random start. Choosing the best answer and scoring it on the same eight starts would give a value that is too high.

\subsection{Real tables}\label{sec:setup:real}
To see whether the functions that networks get wrong occur in practice, we built four-input tables from the binary data sets of the OpenML-CC18 collection \citep{bischl2021openml}. A numeric feature becomes a bit by asking whether it lies above its median, which also replaces missing values, a categorical one by asking whether it takes its most common value. Features whose smaller side holds fewer than 20\% of the rows are dropped; this also removes 0/1 features whose median is 1, because nothing lies above it. From each data set we took up to 5{,}000 random groups of four features and kept a group if all 16 combinations occur at least five times. Of the 35 binary data sets three gave no such table; this left \realTables{} tables from \realSets{}. The label of a combination is its majority class (majority labels) or, in a second reading, whether its class rate is above that of the whole data set (rate labels). As a reference we shuffled the labels among the rows behind each table five times, which keeps the number of rows per combination and the total number of positive labels.

A table counts as hard for a network if the census accuracy of its type is below one half. For each data set we compare the share of hard tables with real and with shuffled labels. The data set is the unit of the test, since tables from one data set share features and rows; we use the exact one-sided Wilcoxon signed-rank test with Holm's correction over the eight tests. The plan named the set of all functions as the reference. The comparison with shuffled labels is stricter and was added after that test. Four of the \realSets{} data sets yield only two to five tables.

\subsection{Claims written down in advance}\label{sec:setup:claims}
We wrote each claim and its test into a dated plan before running the test. Table~\ref{tab:claims} lists them with their outcome and with what was already known at that time, because this differs a lot between them. Claims 4 and 5 were tested on networks that had already been trained for claim 1. Claim 4 was almost certain to hold, as the trained-cost rule had passed on the same networks. Claims 6 to 10 were fixed before any rule had been compared with the networks they concern. Claim 8 was added when we saw that the kernel in claim 7 is not the network's own. The threshold of 75\% was set after pilots on four inputs had given 87\% and 88\%. It is a weak test. Over the whole census the low-degree fit passes it as well (\fitCensusTanh\% for tanh, \fitCensusRelu\% for ReLU), and on the sample it falls just short for tanh (\fitSampleTanh\%). The plan also named rank tests between activations, which Appendix~\ref{app:more} gives, and the ceiling estimate that Section~\ref{sec:setup:other} replaces. It required that at least 95\% of the networks fit at width 8 and above, which held in every setting except the square activation (\squareFit\% with one hidden row, Table~\ref{tab:other}). It also asked that on 99\% of the tables no unit found by the search breaks the constraint of \eqref{eq:dual} by more than 1\%. This holds for the search of Algorithm~\ref{alg:price}, and for the wider search of Appendix~\ref{app:more} on the 500 five-input tables it was run on, but not on four inputs, where \wideReluFour{} of 221 ReLU and \wideTanhFour{} of 221 tanh tables stay above. The plan was kept by the authors and not deposited in a public registry. All other results in this paper are descriptive.

\begin{table}[!htbp]
\centering
\caption{Claims fixed before their test, and outcomes. A claim holds only if it holds for tanh and for ReLU. Claims 1, 4 and 6 hold if the share reaches 75\%, claims 5 and 7 to 10 if the 95\% interval of the stated difference lies on the claimed side of zero, claim 2 if such a type exists for each activation, and claim 3 if both parts hold on average over the data sets. ``Lead'' is the agreement of the price rule minus that of the kernel rule; differences are in points, for tanh and for ReLU.}
\label{tab:claims}
\footnotesize
\begin{tabularx}{\textwidth}{|c|X|p{4.9cm}|p{4.2cm}|}
\hline
\textbf{No.} & \textbf{Claim} & \textbf{Known when it was written} & \textbf{Outcome} \\ \hline
1 & Trained-cost rule matches at least 75\% of the hidden rows, five inputs & Four-input pilots & Holds (\ruleTanh\%, \ruleRelu\%) \\ \hline
2 & On four inputs, some type is wrong on every hidden row and start for tanh, another for ReLU & Pilots with few starts & Fails at width 16: lowest accuracies \aTanhlooSsorted\% and \aRelulooSreluA\%; exact zeros occur only in wider networks. A weaker version, below 20\% with one row of each class hidden, holds \\ \hline
3 & Networks score above one half on real tables, and types below one half are rarer there than among all functions & Four small data sets & Holds; with majority labels and one hidden row, shuffled labels do as well (Section~\ref{sec:results:real}) \\ \hline
4 & Price rule matches at least 75\%, five inputs & Claim 1; the price rule on four inputs; the networks existed & Holds (\priceTanh\%, \priceRelu\%) \\ \hline
5 & Price rule beats the best of five kernels used as interpolators & Agreement of these kernels on all types & Holds as written (\priceLeadTanhCi; \priceLeadReluCi); for ReLU not against a kernel with margin (Section~\ref{sec:results:rules}) \\ \hline
6 & Price rule matches at least 75\% at width 16 with new starts & Claims 1 to 5 & Holds (\wPriceTanhS\%, \wPriceReluS\%) \\ \hline
7 & Lead over a tangent kernel with equal layer weights shrinks from width 16 to 256 & Four-input widths & Holds (change \dTwoTanh; \dTwoRelu) \\ \hline
8 & Lead over the network's own kernel is smaller at width 256 than at 16, and negative at 256; for tanh it is positive at 16 & On four inputs the kernel was ahead at 256 for both activations (Table~\ref{tab:four}) & Holds for ReLU; fails for tanh, where the lead stays at \wLeadTanhL{} points (change \dThreeTanh; \dThreeRelu) \\ \hline
9 & At width 256 the lead is larger after 4{,}000 steps than after 1{,}000 & A check on 100 four-input types & Holds (change \tChangeCiTanh; \tChangeCiRelu) \\ \hline
10 & At widths 64 and 256 the mix beats the price rule and the kernel rule on 300 new types & The mix on the 1{,}500 types & \mixOutcome \\ \hline
\end{tabularx}
\end{table}

\subsection{Measures and intervals}\label{sec:setup:measures}
The accuracy of a network and the agreement of a rule are both shares of hidden rows, counted over fitted networks. Intervals are 95\% percentile intervals from resampling function types, because hidden rows of one type depend on each other. We resampled 2{,}000 times for the census, 4{,}000 or 5{,}000 times for the samples and for Table~\ref{tab:four}, and 1{,}000 times for the change of $v$ in Section~\ref{sec:results:mix}. Correlations over four-input types and over the samples count each type once; the one over the five-input census weights types by size. In the two censuses all types are present, so there an interval shows how much a result depends on individual types; it is not a sampling error. Differences between two rules are taken on the same rows before resampling. For the census the interval treats the types as independent although each problem occurs in two of them, so it is somewhat too narrow; at this sample size it is a few hundredths of a point wide either way.

\subsection{Implementation and formal check}\label{sec:setup:code}
Networks were trained with PyTorch 2.11 \citep{paszke2019pytorch} and Python 3.13, thousands at a time, on Kaggle graphics cards and processors. Linear programs were solved with the HiGHS solver in SciPy \citep{virtanen2020scipy}. The list of types was checked by the sum of the type sizes, which must be $2^{2^n}$, and by the known class counts. All theorems, the corollary, the lemmas and the propositions in this paper were also stated and proved in Lean~4 \citep{moura2021lean} with the library Mathlib \citep{mathlib2020lean}. Appendix~\ref{app:lean} shows the main statements as code and says where the formal version differs from the text. A reference implementation of the census, the price algorithm, the kernel norm, the rules of Sections~\ref{sec:method} and~\ref{sec:setup:other} and the tests over data sets is public under the MIT license at \url{https://github.com/researchbackup27-sudo/boolean-census} \citep{census_code}, together with a demonstration that runs the full pipeline on small examples and with the formal proofs.

\section{Results and Discussion}\label{sec:results}
Results are given in the order of the questions: which functions fail, whether the two rules see it coming, why a table is cheap, and what changes with width and training time. The mix, the real tables and a discussion follow.

\subsection{Which functions fail}\label{sec:results:who}
Nearly every network fits its visible rows (\fitFourTanh\% for tanh and \fitFourRelu\% for ReLU on four inputs, \fitTanh\% and \fitRelu\% on five), and the average accuracy is \meanFourTanh\% and \meanFourRelu\% on four inputs and \meanTanh\% and \meanRelu\% on five. Around this fixed average the types spread from almost never right to always right (Figure~\ref{fig:main}a). At width 16, \belowTanhS{} of the \typesFour{} types fall below 20\% for tanh and \belowReluS{} for ReLU. Table~\ref{tab:functions} shows three per activation, chosen by the second design. Networks with tanh units almost always get ``sorted'' and 1be4 wrong, on which ReLU networks reach \aRelulooSsorted\% and \aRelulooStanhB\%. ReLU networks do worst on 18e7, 1ee1 and parity. With one row of each class hidden, so that the majority gives no hint, three types stay below 20\% for each activation and no type is in both groups. Claim 2, which asked for a type that is wrong without exception, failed: at width 16 the lowest accuracy is \aTanhlooSsorted\%. Exact zeros do appear in wider networks. At width 256 parity is at \aTanhlooLparity\% for both activations, and the tanh networks begin to get ``sorted'' right.

\begin{table}[!htbp]
\centering
\caption{Accuracy on hidden rows, in percent, for the three four-input types that each activation gets wrong most often when one row of each class is hidden. ``Levels'' gives the weight of singles, pairs, triples and the product of all four; ``one per class'' is the design that hides one row of each class, at width 16. The levels of 07e2 add up to 98\% because its constant term carries the rest.}
\label{tab:functions}
\footnotesize
\resizebox{\textwidth}{!}{%
\begin{tabular}{|l|c|c|c|c|c|c|c|c|c|c|c|}
\hline
 & \textbf{Levels} & \multicolumn{5}{c|}{\textbf{tanh}} & \multicolumn{5}{c|}{\textbf{ReLU}} \\ \hline
\textbf{Function} & \textbf{1/2/3/4 (\%)} & \textbf{Price} & \textbf{Width 16} & \textbf{64} & \textbf{256} & \textbf{One per class} & \textbf{Price} & \textbf{Width 16} & \textbf{64} & \textbf{256} & \textbf{One per class} \\ \hline
sorted (1bd8) & \levsortedOne/\levsortedTwo/\levsortedThree/\levsortedFour & \pTanhsorted & \aTanhlooSsorted & \aTanhlooMsorted & \aTanhlooLsorted & \aTanhpairSsorted & \pRelusorted & \aRelulooSsorted & \aRelulooMsorted & \aRelulooLsorted & \aRelupairSsorted \\ \hline
1be4 & \levtanhBOne/\levtanhBTwo/\levtanhBThree/\levtanhBFour & \pTanhtanhB & \aTanhlooStanhB & \aTanhlooMtanhB & \aTanhlooLtanhB & \aTanhpairStanhB & \pRelutanhB & \aRelulooStanhB & \aRelulooMtanhB & \aRelulooLtanhB & \aRelupairStanhB \\ \hline
07e2 & \levpairTOne/\levpairTTwo/\levpairTThree/\levpairTFour & \pTanhpairT & \aTanhlooSpairT & \aTanhlooMpairT & \aTanhlooLpairT & \aTanhpairSpairT & \pRelupairT & \aRelulooSpairT & \aRelulooMpairT & \aRelulooLpairT & \aRelupairSpairT \\ \hline
18e7 & \levreluAOne/\levreluATwo/\levreluAThree/\levreluAFour & \pTanhreluA & \aTanhlooSreluA & \aTanhlooMreluA & \aTanhlooLreluA & \aTanhpairSreluA & \pRelureluA & \aRelulooSreluA & \aRelulooMreluA & \aRelulooLreluA & \aRelupairSreluA \\ \hline
1ee1 & \levreluBOne/\levreluBTwo/\levreluBThree/\levreluBFour & \pTanhreluB & \aTanhlooSreluB & \aTanhlooMreluB & \aTanhlooLreluB & \aTanhpairSreluB & \pRelureluB & \aRelulooSreluB & \aRelulooMreluB & \aRelulooLreluB & \aRelupairSreluB \\ \hline
parity (6996) & \levparityOne/\levparityTwo/\levparityThree/\levparityFour & \pTanhparity & \aTanhlooSparity & \aTanhlooMparity & \aTanhlooLparity & \aTanhpairSparity & \pReluparity & \aRelulooSparity & \aRelulooMparity & \aRelulooLparity & \aRelupairSparity \\ \hline
\end{tabular}}
\end{table}

Where one activation fails, the other often does a little better but seldom well. Weighted by the size of the types, ReLU networks of width 16 beat tanh networks on \switchBetterTanh\% of the functions on which the latter score below one half, but reach one half themselves on only \switchHalfTanh\% of them; the mean rises from \switchOwnTanh\% to \switchOtherTanh\%. In the other direction the shares are \switchBetterRelu\% and \switchHalfRelu\%, and the mean rises from \switchOwnRelu\% to \switchOtherRelu\%. No type is below 20\% for both activations at width 16. At width 256 six types are, parity among them.

The contrast between the activations fades as more rows are hidden. Table~\ref{tab:designs} compares the three designs. With half of the rows hidden, no type falls below 20\% and no type separates the activations by more than \dHalfLargest{} points. ``Sorted'' and 18e7 keep the direction of their difference, but both stay below one half with either activation, also at width 256 (\dHalfWideTanhsorted\% and \dHalfWideRelusorted\% for ``sorted'', \dHalfWideTanhreluA\% and \dHalfWideRelureluA\% for 18e7). Over types the accuracies of the two activations correlate at \corrHalf{} there, against \corrOne{} with one hidden row, so with half of the table missing the function decides almost everything. The sharp contrasts of Table~\ref{tab:functions} are thus a property of nearly complete tables. Parity is at \dHalfTanhparity\% and \dHalfReluparity\% with half of the rows hidden; \citet{franco2001measure}, who stopped training on validation rows, had it at 50\%.

\begin{table}[!htbp]
\centering
\caption{Three designs on four inputs at width 16: one hidden row, one hidden row of each class, and half of the rows hidden. Accuracies on hidden rows in percent. ``Repaired'' is the share of the functions below one half on which the other activation reaches one half, weighted by type size.}
\label{tab:designs}
\footnotesize
\resizebox{0.62\textwidth}{!}{%
\begin{tabular}{|l|c|c|c|c|c|c|}
\hline
 & \multicolumn{2}{c|}{\textbf{One row}} & \multicolumn{2}{c|}{\textbf{One per class}} & \multicolumn{2}{c|}{\textbf{Half}} \\ \hline
 & \textbf{tanh} & \textbf{ReLU} & \textbf{tanh} & \textbf{ReLU} & \textbf{tanh} & \textbf{ReLU} \\ \hline
sorted & \dOneTanhsorted & \dOneRelusorted & \dPairTanhsorted & \dPairRelusorted & \dHalfTanhsorted & \dHalfRelusorted \\ \hline
18e7 & \dOneTanhreluA & \dOneRelureluA & \dPairTanhreluA & \dPairRelureluA & \dHalfTanhreluA & \dHalfRelureluA \\ \hline
parity & \dOneTanhparity & \dOneReluparity & \dPairTanhparity & \dPairReluparity & \dHalfTanhparity & \dHalfReluparity \\ \hline
Lowest type & \dOneTanhLowest & \dOneReluLowest & \dPairTanhLowest & \dPairReluLowest & \dHalfTanhLowest & \dHalfReluLowest \\ \hline
Types below 20\% & \dOneTanhBelow & \dOneReluBelow & \dPairTanhBelow & \dPairReluBelow & \dHalfTanhBelow & \dHalfReluBelow \\ \hline
Repaired (\%) & \dOneTanhRepair & \dOneReluRepair & \dPairTanhRepair & \dPairReluRepair & \dHalfTanhRepair & \dHalfReluRepair \\ \hline
Types that differ by & \multicolumn{2}{c|}{} & \multicolumn{2}{c|}{} & \multicolumn{2}{c|}{} \\
more than 20 points & \multicolumn{2}{c|}{\dOneDiffer} & \multicolumn{2}{c|}{\dPairDiffer} & \multicolumn{2}{c|}{\dHalfDiffer} \\ \hline
\end{tabular}}
\end{table}

\begin{figure}[!htbp]
\centering
\includegraphics[width=\textwidth]{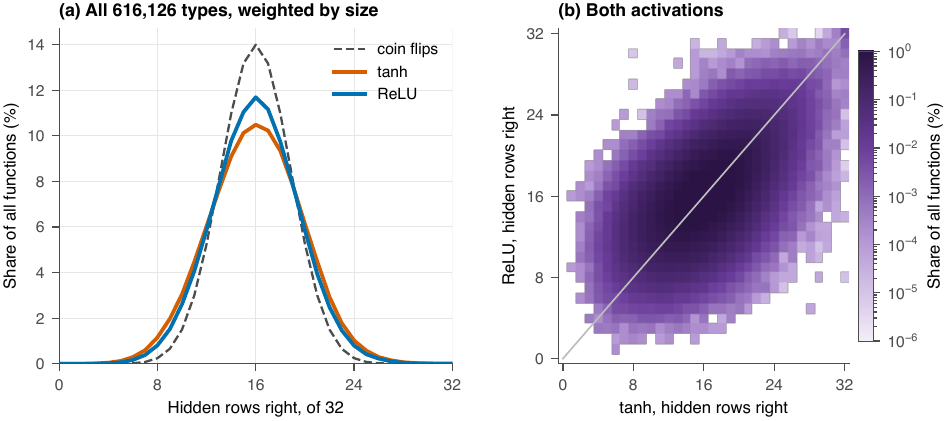}
\caption{Accuracy varies between functions by more than chance. (a) Number of hidden rows, out of 32, that the networks get right, over all five-input functions, against independent coin flips. (b) The same number for both activations at once; the grey line marks equal numbers. Width 16, one random start per hidden row.}
\label{fig:census5}
\end{figure}

On five inputs all \typesFive{} types were tested, with one network per hidden row. If the answers were coin flips, the number of right rows out of 32 would have a standard deviation of \spreadCoin{}. It is \spreadTanh{} for tanh and \spreadRelu{} for ReLU (Figure~\ref{fig:census5}a), so accuracy is partly a property of the function. No type is wrong on every row; \alwaysRightTanh{} types are right on every row for tanh and \alwaysRightRelu{} for ReLU. The two activations give the same answer on \actsAgree\% of the hidden rows, and their numbers of right rows have a correlation of \spreadCorr{} (Figure~\ref{fig:census5}b). Chance lowers this value, since each number rests on a single random start per row. On the 1{,}500 sampled types with eight starts per row the correlation is \actCorrS{} at width 16 and \actCorrL{} at width 256, about 1\% of the types differ by more than 20 points at width 16, and the largest difference is \actLargestS{} points. Of the types on which tanh networks score below one half, ReLU networks do so as well on \actBothS\%. On four inputs the largest differences, about 70 points in opposite directions, are at ``sorted'' and 18e7.

\subsection{The two rules at width 16}\label{sec:results:rules}
Table~\ref{tab:rules} compares all rules on five inputs. The rule with trained costs agrees with \ruleTanh\% of the tanh answers and \ruleRelu\% of the ReLU answers over the whole census. On the sample the price rule, which needs no training, reaches \priceTanh\% and \priceRelu\%, against \trainedTanh\% and \trainedRelu\% for trained costs, and is \voteBehindTanh{} (tanh) and \voteBehindRelu{} points (ReLU) ahead of the neighbour vote. Of the rules that use neither a network nor a kernel the low-degree fit is the strongest, and the price rule leads it by \fitLeadTanh{} points for tanh (95\% interval \fitLeadCiTanh) and \fitLeadRelu{} for ReLU (\fitLeadCiRelu). A linear fit suits tanh and a fit with pairs suits ReLU, as one would expect if pairs are cheap for ReLU; over the whole census the agreement drops from \fitCensusTanh\% and \fitCensusRelu\% to \fitWrongTanh\% and \fitWrongRelu\% when the degrees are exchanged. The trained cost is specific to the activation: over the whole census the trained costs of the other activation agree with only \otherTanh\% and \otherRelu\% of the answers. The rule is also most reliable where it is most decided. On the quarter of the rows with the largest price gap it agrees with \priceTopTanh\% (tanh) and \priceTopRelu\% (ReLU) of the answers, and on the tenth with the smallest gap it is close to guessing (Figure~\ref{fig:price}c).

\begin{table}[!htbp]
\centering
\caption{Agreement of each rule with the answers of networks of width 16 on five inputs, in percent. The upper part covers the whole census, the middle part the 1{,}500 sampled types, with 95\% intervals for the price rule, and the lower part the types for which the direct rule was computed (\directTypesTanh{} for tanh, \directTypesRelu{} for ReLU). The low-degree fit has degree 1 for tanh and 2 for ReLU.}
\label{tab:rules}
\footnotesize
\begin{tabularx}{0.62\textwidth}{|X|p{1.75cm}|p{1.75cm}|}
\hline
\textbf{Rule} & \textbf{tanh} & \textbf{ReLU} \\ \hline
Trained cost & \ruleTanh & \ruleRelu \\ \hline
Trained cost of the other activation & \otherTanh & \otherRelu \\ \hline
Neighbour vote & \nearTanh & \nearRelu \\ \hline
Low-level rule & \mindegTanh & \mindegRelu \\ \hline
Low-degree fit & \fitCensusTanh & \fitCensusRelu \\ \hline\hline
Price rule & \priceTanh{} (\priceTanhCi) & \priceRelu{} (\priceReluCi) \\ \hline
Trained cost, same types & \trainedTanh & \trainedRelu \\ \hline
Neighbour vote, same types & \nearSampleTanh & \nearSampleRelu \\ \hline
Low-degree fit, same types & \fitSampleTanh & \fitSampleRelu \\ \hline
Kernel rule & \marginOwnTanh & \marginOwnRelu \\ \hline
Usual ReLU tangent kernel, margin 1 & \marginStdTanh & \marginStdRelu \\ \hline
Best of five kernels, interpolating (tanh: Gaussian, $\eta=0.5$; ReLU: usual tangent kernel) & \bestKernelTanh & \bestKernelRelu \\ \hline\hline
Price rule, same types as next row & \directPriceTanh & \directPriceRelu \\ \hline
Direct rule & \directTanh & \directRelu \\ \hline
\end{tabularx}
\end{table}

For tanh the price rule is clearly ahead of every kernel we tried. For ReLU it is not. The best interpolating kernel trails it by \priceLeadReluAbs{} points, which is what claim 5 asked for, but the usual tangent kernel comes within a few tenths of a point once it is given the same margin and free constant, and the network's own kernel within about one point. The direct rule gives the same answer as the price rule on \directAgreeRelu\% of the rows for ReLU and \directAgreeTanh\% for tanh and agrees slightly less often with the networks (difference \directCiRelu{} and \directCiTanh{} points). The price rule is thus close to the max-margin classifier of \citet{chizat2020implicit}. At width 16 the price describes tanh networks better than the kernel does. For ReLU both descriptions fit about 85\% of the answers: the price rule is about one point ahead of the network's own kernel and level with the usual tangent kernel, too little to prefer one account.

\subsection{Why a table is cheap}\label{sec:results:why}
\begin{figure}[!htbp]
\centering
\includegraphics[width=\textwidth]{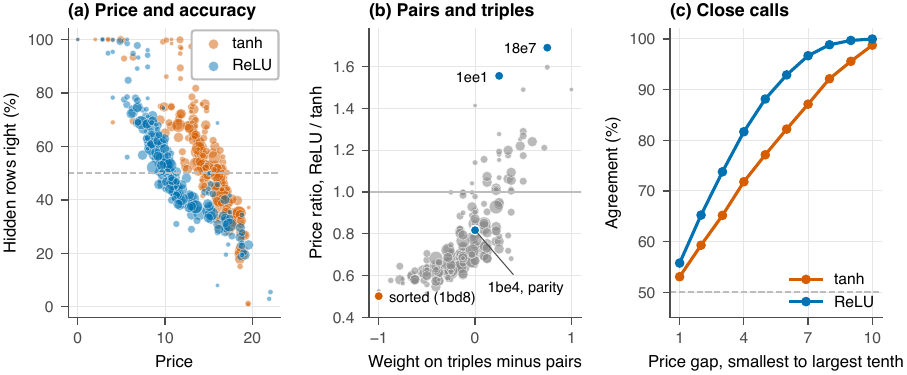}
\caption{Networks go wrong on functions that are expensive for their activation, and triples are expensive for ReLU. (a) Price and accuracy on hidden rows of all four-input types at width 16; the area of a dot grows with the size of the type. (b) Price for ReLU divided by price for tanh, against the weight on triples minus the weight on pairs; colours as in Figure~\ref{fig:main}a; in this panel the dots of 1be4 (orange) and parity (blue) coincide. (c) Agreement of the price rule on 1{,}500 five-input types at width 16, by tenths of the distance between the two log prices.}
\label{fig:price}
\end{figure}

Networks go wrong on the functions that are expensive for their activation (Figure~\ref{fig:price}a). Over the \typesFour{} four-input types the rank correlation between price and accuracy at width 16 is \rhoFourTanh{} for tanh and \rhoFourRelu{} for ReLU, and over the 1{,}500 five-input types it lies between \rhoFiveMin{} and \rhoFiveMax{} for both activations at all three widths. Part of this follows from the rule itself, because an expensive table tends to have cheaper rivals. But not all of it does: on four inputs the correlation stays at \rhoHeldTanh{} and \rhoHeldRelu{} when the share of rows that the rule expects to be right is held fixed. Table~\ref{tab:order} compares it with the share of like neighbours, the measure of \citet{franco2001measure}. With one hidden row the price orders the functions much better at width 16; at width 256 the two are about equal on four inputs, and the price stays ahead on five. With half of the rows hidden the like neighbours do as well or better, so that design is no separate evidence for the price.

\begin{table}[!htbp]
\centering
\caption{What orders the accuracies of the types: rank correlation of accuracy with the price of a function and with its share of like neighbours, that is, of neighbouring rows with the same output. A better predictor is further from zero.}
\label{tab:order}
\footnotesize\setlength{\tabcolsep}{4pt}
\begin{tabularx}{0.62\textwidth}{|l|Y|Y|Y|Y|}
\hline
 & \multicolumn{2}{c|}{\textbf{tanh}} & \multicolumn{2}{c|}{\textbf{ReLU}} \\ \hline
\textbf{Inputs, hidden, width} & \textbf{Price} & \textbf{Like} & \textbf{Price} & \textbf{Like} \\ \hline
4, one row, 16 & \rhoFourTanh & \likeFourTanhS & \rhoFourRelu & \likeFourReluS \\ \hline
4, one row, 256 & \rhoFourWideTanh & \rhoFourWideLikeTanh & \rhoFourWideRelu & \rhoFourWideLikeRelu \\ \hline
5, one row, 16 & \rhoFiveTanhS & \likeFiveTanhS & \rhoFiveReluS & \likeFiveReluS \\ \hline
5, one row, 256 & \rhoFiveTanhL & \rhoLikeTanhL & \rhoFiveReluL & \rhoLikeReluL \\ \hline
4, half, 16 & \rhoHalfTanh & \rhoHalfLikeTanh & \rhoHalfRelu & \rhoHalfLikeRelu \\ \hline
4, half, 256 & \rhoHalfWideTanh & \rhoHalfLikeWideTanh & \rhoHalfWideRelu & \rhoHalfLikeWideRelu \\ \hline
\end{tabularx}
\end{table}

The price is close to what training finds, too. Its rank correlation with the trained cost is \spearTanh{} and \spearRelu, and on four inputs the price rule agrees with the networks on \priceFourTanh\% and \priceFourRelu\% of the rows, against \ruleFourTanh\% and \ruleFourRelu\% for trained costs (two prices closer than 0.2\% of the largest price count as a tie and score one half). Over the hidden rows the gap between the two trained costs has a rank correlation of \gapRhoTanh{} with the share of right answers for both activations, and on five inputs, with one start per row, of \gapRhoFiveTanh{} (tanh) and \gapRhoFiveRelu{} (ReLU).

As to what makes a table cheap, the argument of Section~\ref{sec:method:sorted} predicts for ReLU that weight on pairs is cheap and weight on triples expensive. The prices bear this out. A linear fit of the log price on the weights of the four levels gives coefficients of \levCoefReluTwo{} for pairs, \levCoefReluThree{} for triples and \levCoefReluFour{} for the product of all four inputs, and explains \levRtwoRelu\% of the variance. The product of all four does not change under negation either and is still expensive, so symmetry is only part of the reason. For tanh the same three coefficients are \levCoefTanhTwo{}, \levCoefTanhThree{} and \levCoefTanhFour{}: every interaction costs about the same, and the fit explains \levRtwoTanh\%. As a result, the ratio of the two prices rises with the weight on triples minus the weight on pairs, with a rank correlation of \ratioFour{} on four inputs (Figure~\ref{fig:price}b) and \ratioFive{} on five. The difference in accuracy between the two activations follows the same quantity less closely (\levelsAccuracy{} on four inputs at width 16).

An expensive table is likely to have cheaper rivals, and then the price rule expects the network to go wrong. ``Sorted'' consists of pairs only and has a ReLU price of \pRelusorted{} against \pTanhsorted{} for tanh. 18e7 has \levreluAThree\% of its weight on triples; it and 1ee1 are the two most expensive types of all for ReLU, while parity, ``sorted'' and 1be4 are the three most expensive for tanh. Table~\ref{tab:named} sets both rules against the networks on these functions, row by row.

\begin{table}[!htbp]
\centering
\caption{The two rules on named four-input functions. For each rule, the number of hidden rows, out of 16, on which it expects a right answer (the kernel rule gives the same number at all three widths); for the networks, the share of right answers in percent at widths 16 and 256.}
\label{tab:named}
\footnotesize
\resizebox{\textwidth}{!}{%
\begin{tabular}{|l|c|c|c|c|c|c|c|c|}
\hline
 & \multicolumn{4}{c|}{\textbf{tanh}} & \multicolumn{4}{c|}{\textbf{ReLU}} \\ \hline
\textbf{Function} & \textbf{Price rule} & \textbf{Kernel rule} & \textbf{Network, width 16} & \textbf{Width 256} & \textbf{Price rule} & \textbf{Kernel rule} & \textbf{Network, width 16} & \textbf{Width 256} \\ \hline
sorted & \byPriceTanhsorted & \byKernTanhsorted & \aTanhlooSsorted & \aTanhlooLsorted & \byPriceRelusorted & \byKernRelusorted & \aRelulooSsorted & \aRelulooLsorted \\ \hline
1be4 & \byPriceTanhtanhB & \byKernTanhtanhB & \aTanhlooStanhB & \aTanhlooLtanhB & \byPriceRelutanhB & \byKernRelutanhB & \aRelulooStanhB & \aRelulooLtanhB \\ \hline
18e7 & \byPriceTanhreluA & \byKernTanhreluA & \aTanhlooSreluA & \aTanhlooLreluA & \byPriceRelureluA & \byKernRelureluA & \aRelulooSreluA & \aRelulooLreluA \\ \hline
1ee1 & \byPriceTanhreluB & \byKernTanhreluB & \aTanhlooSreluB & \aTanhlooLreluB & \byPriceRelureluB & \byKernRelureluB & \aRelulooSreluB & \aRelulooLreluB \\ \hline
parity & \byPriceTanhparity & \byKernTanhparity & \aTanhlooSparity & \aTanhlooLparity & \byPriceReluparity & \byKernReluparity & \aRelulooSparity & \aRelulooLparity \\ \hline
\end{tabular}}
\end{table}

``Sorted'' separates the two accounts for tanh. All its weight is on level 2, where the eigenvalue of the tanh kernel lies above the harmonic mean $H$, so by Theorem~\ref{thm:allornothing} kernel regression is right on every row, and the kernel rule expects the same. The price rule expects every row to be wrong. The networks side with the price: \aTanhlooSsorted\% right at width 16 and still only \aTanhlooLsorted\% at 256. The price rule has clear failures too. For parity with ReLU it expects 16 right answers and the kernel rule none, and the networks end at \aRelulooSparity\% at width 16 and \aRelulooLparity\% at 256. For 1ee1 with tanh it again expects 16, but the networks reach \aTanhlooSreluB\% and, at width 256, \aTanhlooLreluB\%. On parity with tanh both rules expect only wrong answers, while networks of width 16 are right on \aTanhlooSparity\% of the rows; wider ones follow the rules.

\subsection{Width}\label{sec:results:width}
\begin{figure}[!htbp]
\centering
\includegraphics[width=\textwidth]{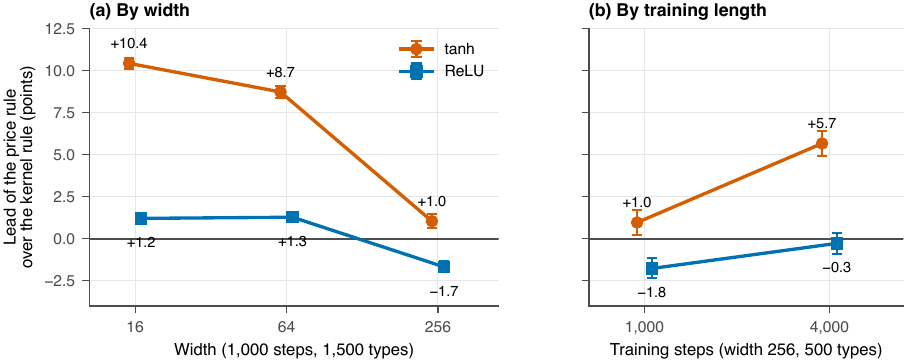}
\caption{Width favours the kernel rule and longer training favours the price rule. Lead of the price rule over the kernel rule, in points of agreement, with 95\% intervals. (a) By width. (b) At width 256, after 1{,}000 and after 4{,}000 steps from the same starting weights.}
\label{fig:width}
\end{figure}

Table~\ref{tab:width} repeats the comparison for three widths with eight new starts per row. The lead of the price rule over the kernel rule shrinks from \wLeadTanhS{} to \wLeadTanhL{} points for tanh and turns from \wLeadReluS{} into \wLeadReluL{} for ReLU (Figure~\ref{fig:width}a). Both changes point the way theory suggests. The widths are compared at one learning rate and 1{,}000 steps, at which, on four inputs, wider networks have reached a lower loss. For ReLU the whole change lies between widths 64 and 256. The size of the change differs: we had expected the kernel rule to be ahead at width 256 for both activations, and for tanh it is not, so claim 8 fails there.

On all four-input functions the order at width 256 is different (Table~\ref{tab:four}). The kernel rule overtakes the price rule for both activations, and for tanh it also beats the vote. That is what we had based the claim on. A linear fit, though, is level with the price rule for tanh at width 64 and ahead of all three rules at width 256.

\begin{table}[!htbp]
\centering
\caption{The same comparison on all four-input functions, one hidden row and 1{,}000 steps: agreement with the networks in percent, weighted by type size, and 95\% interval of the lead of the price rule over the kernel rule in points. Ties count one half. ``Fit'' is the low-degree fit. This table is descriptive.}
\label{tab:four}
\footnotesize\setlength{\tabcolsep}{2.4pt}
\begin{tabularx}{0.62\textwidth}{|l|Y|Y|Y|Y|c|}
\hline
\textbf{Network, width} & \textbf{Price} & \textbf{Kernel} & \textbf{Vote} & \textbf{Fit} & \textbf{Lead of price} \\ \hline
tanh, 16 & \qPriceTanhS & \qKernTanhS & \qVoteTanhS & \qFitTanhS & \qLeadTanhS \\ \hline
tanh, 64 & \qPriceTanhM & \qKernTanhM & \qVoteTanhM & \qFitTanhM & \qLeadTanhM \\ \hline
tanh, 256 & \qPriceTanhL & \qKernTanhL & \qVoteTanhL & \qFitTanhL & \qLeadTanhL \\ \hline
ReLU, 16 & \qPriceReluS & \qKernReluS & \qVoteReluS & \qFitReluS & \qLeadReluS \\ \hline
ReLU, 64 & \qPriceReluM & \qKernReluM & \qVoteReluM & \qFitReluM & \qLeadReluM \\ \hline
ReLU, 256 & \qPriceReluL & \qKernReluL & \qVoteReluL & \qFitReluL & \qLeadReluL \\ \hline
\end{tabularx}
\end{table}

Table~\ref{tab:clear} shows where this comes from. Call a hidden row clear if the vote is not tied (four inputs) or at least four of the five neighbours agree (five inputs). On clear rows the kernel rule gives the same answer as the vote almost without exception, and wide networks give that answer too. On the other rows the price rule is ahead for tanh, at every width and for both sizes. For tanh, then, the kernel rule is ahead of the price rule only where it repeats the neighbour vote. Clear rows make up \clearFour\% of the hidden rows with four inputs and \clearFive\% with five, which accounts for most of the difference between the two sizes. For ReLU the kernel adds something of its own: at width 256 it is ahead on the unclear rows with four inputs and level with five.

\begin{table}[!htbp]
\centering
\caption{Agreement of the price rule and the kernel rule with the networks, in percent, on hidden rows where the vote of the neighbours is clear (four inputs: not tied; five inputs: at least four of five agree) and on the other rows.}
\label{tab:clear}
\footnotesize\setlength{\tabcolsep}{4pt}
\begin{tabularx}{0.62\textwidth}{|l|Y|Y|Y|Y|}
\hline
 & \multicolumn{2}{c|}{\textbf{Clear rows}} & \multicolumn{2}{c|}{\textbf{Other rows}} \\ \hline
\textbf{Network, inputs, width} & \textbf{Price} & \textbf{Kernel} & \textbf{Price} & \textbf{Kernel} \\ \hline
tanh, 4, 16 & \cpFourTanhS & \ckFourTanhS & \opFourTanhS & \okFourTanhS \\ \hline
tanh, 4, 256 & \cpFourTanhL & \ckFourTanhL & \opFourTanhL & \okFourTanhL \\ \hline
tanh, 5, 16 & \cpFiveTanhS & \ckFiveTanhS & \opFiveTanhS & \okFiveTanhS \\ \hline
tanh, 5, 256 & \cpFiveTanhL & \ckFiveTanhL & \opFiveTanhL & \okFiveTanhL \\ \hline
ReLU, 4, 16 & \cpFourReluS & \ckFourReluS & \opFourReluS & \okFourReluS \\ \hline
ReLU, 4, 256 & \cpFourReluL & \ckFourReluL & \opFourReluL & \okFourReluL \\ \hline
ReLU, 5, 16 & \cpFiveReluS & \ckFiveReluS & \opFiveReluS & \okFiveReluS \\ \hline
ReLU, 5, 256 & \cpFiveReluL & \ckFiveReluL & \opFiveReluL & \okFiveReluL \\ \hline
\end{tabularx}
\end{table}

Two details limit the comparison at width 256. The small lead of the price rule for tanh on five inputs depends on how the kernel weighs the two layers: with the kernel of width 16 in place of the network's own it is \swapPoint{} points (95\% interval \swapLead). And the order depends on training time on four inputs as well: in a small check on 100 four-input types with one start, the price rule was ahead again for tanh after 4{,}000 steps (\checkPriceTanh\% against \checkKernTanh\% for the tangent kernel with equal layer weights).

The starting scale moves the balance as well, in the direction \citet{woodworth2020kernel} describe. On four inputs at width 16, starting weights three times as large put the kernel rule ahead (\qBigKernTanh\% against \qBigPriceTanh\% for tanh, \qBigKernRelu\% against \qBigPriceRelu\% for ReLU), and weights of 0.3 times the size widen the lead of the price rule (\qSmallPriceTanh\% against \qSmallKernTanh\% and \qSmallPriceRelu\% against \qSmallKernRelu\%).

On five inputs, two rules that know nothing of the network do better than both for wide tanh networks. The vote of the five neighbouring rows agrees with \wVoteTanhL\% of the answers at width 256, \voteOverPrice{} points more than the price rule (95\% interval \voteOverPriceCi) and \voteOverKern{} more than the kernel rule (\voteOverKernCi), and the Gaussian kernel with $\eta=0.5$ with \wRbfTanhL\%; with $\eta=0.1$ the Gaussian kernel is far worse (\wRbfWideTanhL\%). After 1{,}000 steps, then, the vote is the best single description of these networks among the rules in Table~\ref{tab:width}, row by row. On four inputs, though, it has nothing to say about ``sorted'', where every row has two neighbours of each label and the vote is tied. And over the five-input types the price still orders the accuracies better (rank correlation \rhoFiveTanhL{} against \rhoLikeTanhL{} for the share of like neighbours). For ReLU the vote stays behind both rules at every width.

\begin{table}[!htbp]
\centering
\caption{Agreement with the networks by width, in percent, for 1{,}500 five-input types, eight starts and 1{,}000 steps. Values at width 16 differ slightly from Table~\ref{tab:rules} because the starting weights are new. The lead is the price rule minus the kernel rule in points, with its 95\% interval. The rules in the lower part are shown for comparison and were not part of the claims, except the first kernel (claim 7); the ceiling is the estimated agreement of the best fixed answer for each hidden row.}
\label{tab:width}
\footnotesize
\resizebox{\textwidth}{!}{%
\begin{tabular}{|l|c|c|c|c|c|c|}
\hline
 & \multicolumn{3}{c|}{\textbf{tanh}} & \multicolumn{3}{c|}{\textbf{ReLU}} \\ \hline
\textbf{Rule} & \textbf{Width 16} & \textbf{64} & \textbf{256} & \textbf{Width 16} & \textbf{64} & \textbf{256} \\ \hline
Price rule & \wPriceTanhS & \wPriceTanhM & \wPriceTanhL & \wPriceReluS & \wPriceReluM & \wPriceReluL \\ \hline
Kernel rule (own kernel, margin 1) & \wKernTanhS & \wKernTanhM & \wKernTanhL & \wKernReluS & \wKernReluM & \wKernReluL \\ \hline
Lead of the price rule & \wLeadTanhS & \wLeadTanhM & \wLeadTanhL & \wLeadReluS & \wLeadReluM & \wLeadReluL \\ \hline
\quad 95\% interval & \wLeadCiTanhS & \wLeadCiTanhM & \wLeadCiTanhL & \wLeadCiReluS & \wLeadCiReluM & \wLeadCiReluL \\ \hline\hline
Neighbour vote & \wVoteTanhS & \wVoteTanhM & \wVoteTanhL & \wVoteReluS & \wVoteReluM & \wVoteReluL \\ \hline
Low-degree fit (degree 1 for tanh, 2 for ReLU) & \wFitTanhS & \wFitTanhM & \wFitTanhL & \wFitReluS & \wFitReluM & \wFitReluL \\ \hline
Tangent kernel, equal layer weights, interpolating & \wOldTanhS & \wOldTanhM & \wOldTanhL & \wOldReluS & \wOldReluM & \wOldReluL \\ \hline
Usual ReLU tangent kernel, margin 1 & \wStdTanhS & \wStdTanhM & \wStdTanhL & \wStdReluS & \wStdReluM & \wStdReluL \\ \hline
Gaussian kernel ($\eta=0.5$), interpolating & \wRbfTanhS & \wRbfTanhM & \wRbfTanhL & \wRbfReluS & \wRbfReluM & \wRbfReluL \\ \hline\hline
Ceiling & \wCeilTanhS & \wCeilTanhM & \wCeilTanhL & \wCeilReluS & \wCeilReluM & \wCeilReluL \\ \hline
\end{tabular}}
\end{table}

The vote, the low-degree fits and every interpolating kernel used here weigh a visible row only by its distance from the hidden one. To see how far such a rule can go, we fitted its five weights to the networks' own answers on the first sample and scored it on the 300 new types. This best rule by distance agrees with \nDistTanhS\%, \nDistTanhM\% and \nDistTanhL\% of the tanh answers and \nDistReluS\%, \nDistReluM\% and \nDistReluL\% of the ReLU answers at the three widths. The price rule, which is fitted to nothing, is ahead of it at width 16 (\nDistCiTanhS{} points for tanh, \nDistCiReluS{} for ReLU), by less at width 64 (\nDistCiTanhM{} and \nDistCiReluM), and behind it at width 256 (\nDistCiTanhL{} and \nDistCiReluL).

Neither the price nor the kernel describes wide networks well. The ceiling rises with width, to \wCeilTanhL\% and \wCeilReluL\%, because wide networks depend less on their random start. The better of the two rules stays \gapCeilTanh{} and \gapCeilRelu{} points below it. How the errors are distributed shows where the rest might come from. The two rules give the same answer on \sameTanhL\% of the hidden rows for tanh and \sameReluL\% for ReLU, and there they agree with networks of width 256 in \sameRightTanhL\% and \sameRightReluL\% of cases. On the other rows the price rule agrees in \diffPriceTanhL\% and \diffPriceReluL\%, so neither rule can replace the other. Whether the sizes of the two cost differences add information is tested in Section~\ref{sec:results:mix}.

\subsection{Training length}\label{sec:results:time}
Width alone does not decide which rule fits. Table~\ref{tab:time} and Figure~\ref{fig:width}b compare networks of width 256 after 1{,}000 and 4{,}000 steps, started from the same weights. With more training the lead of the price rule grows by \tChangeTanh{} points for tanh (\tChangeCiTanh) and \tChangeRelu{} for ReLU (\tChangeCiRelu), so claim 9 holds. For ReLU this brings the two rules level and no further. Few answers are involved. Only \tFlipTanh\% of the tanh answers and \tFlipRelu\% of the ReLU answers changed during the extra 3{,}000 steps, long after the visible rows had been fitted, and most of the changes went to the side of the price rule. The vote of the neighbours loses ground at the same time, from \voteShortTanh\% to \voteLongTanh\% for tanh, where the price rule rises above it, and from \voteShortRelu\% to \voteLongRelu\% for ReLU.

\begin{table}[!htbp]
\centering
\caption{Agreement with networks of width 256, in percent, after 1{,}000 and 4{,}000 steps, for 500 five-input types and eight starts. The lead is given in points with its 95\% interval.}
\label{tab:time}
\footnotesize\setlength{\tabcolsep}{4pt}
\begin{tabularx}{0.62\textwidth}{|l|c|c|c|Y|}
\hline
\textbf{Network, steps} & \textbf{Price} & \textbf{Kernel} & \textbf{Ceiling} & \textbf{Lead} \\ \hline
tanh, 1{,}000 & \tShortPriceTanh & \tShortKernTanh & \tShortCeilTanh & \tShortLeadTanh{} (\tShortLeadCiTanh) \\ \hline
tanh, 4{,}000 & \tLongPriceTanh & \tLongKernTanh & \tLongCeilTanh & \tLongLeadTanh{} (\tLongLeadCiTanh) \\ \hline
ReLU, 1{,}000 & \tShortPriceRelu & \tShortKernRelu & \tShortCeilRelu & \tShortLeadRelu{} (\tShortLeadCiRelu) \\ \hline
ReLU, 4{,}000 & \tLongPriceRelu & \tLongKernRelu & \tLongCeilRelu & \tLongLeadRelu{} (\tLongLeadCiRelu) \\ \hline
\end{tabularx}
\end{table}

\subsection{The mix on new functions}\label{sec:results:mix}
\begin{figure}[!htbp]
\centering
\includegraphics[width=\textwidth]{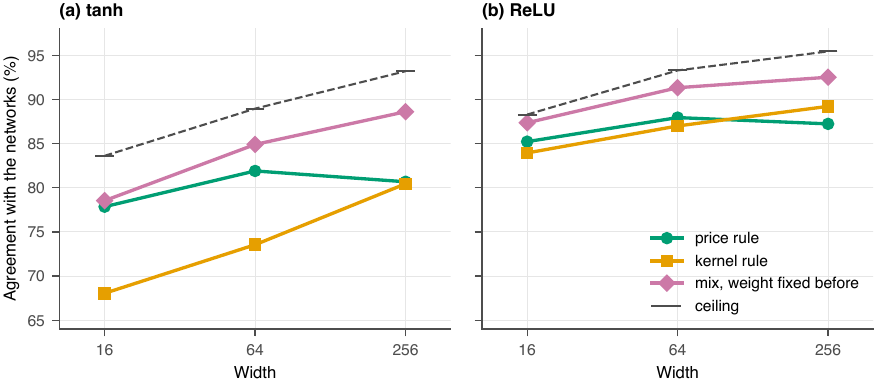}
\caption{A mix of both costs, with its weight fixed on other functions, predicts the networks better than either cost alone. Agreement on 300 new five-input types; the ceiling is the estimated agreement of the best fixed answer per hidden row.}
\label{fig:mix}
\end{figure}

The mix \eqref{eq:mix} was tuned on the first sample, so its score there proves little. On the 300 new types, with all weights fixed beforehand, it beats both single rules at every width and for both activations (Table~\ref{tab:mix}, Figure~\ref{fig:mix}). Claim 10 asked for this at widths 64 and 256, and all eight intervals lie above zero. The gain is largest for tanh at width 256, where neither rule was good: the mix agrees with \nMixTanhL\% of the tanh answers against \nPriceTanhL\% for the price rule and \nKernTanhL\% for the kernel rule. The scores on the two samples differ by less than half a point, and choosing $v$ again on the new types moves it by at most 0.05.

\begin{table}[!htbp]
\centering
\caption{The mix with weights fixed in advance, on 300 five-input types that played no part in fixing them. Agreement with the networks in percent; intervals are 95\% intervals of the difference between the mix and a single rule, in points. The last two columns give the weight $v$ of the kernel and the scale $\rho$ in \eqref{eq:mix}.}
\label{tab:mix}
\footnotesize
\resizebox{\textwidth}{!}{%
\begin{tabular}{|l|c|c|c|c|c|c|c|c|}
\hline
\textbf{Network, width} & \textbf{Price} & \textbf{Kernel} & \textbf{Mix} & \textbf{Ceiling} & \textbf{Mix minus price} & \textbf{Mix minus kernel} & \textbf{$v$} & \textbf{$\rho$} \\ \hline
tanh, 16 & \nPriceTanhS & \nKernTanhS & \nMixTanhS & \nCeilTanhS & \nVsPriceTanhS & \nVsKernTanhS & \wVTanhS & \kappaTanhS \\ \hline
tanh, 64 & \nPriceTanhM & \nKernTanhM & \nMixTanhM & \nCeilTanhM & \nVsPriceTanhM & \nVsKernTanhM & \wVTanhM & \kappaTanhM \\ \hline
tanh, 256 & \nPriceTanhL & \nKernTanhL & \nMixTanhL & \nCeilTanhL & \nVsPriceTanhL & \nVsKernTanhL & \wVTanhL & \kappaTanhL \\ \hline
ReLU, 16 & \nPriceReluS & \nKernReluS & \nMixReluS & \nCeilReluS & \nVsPriceReluS & \nVsKernReluS & \wVReluS & \kappaReluS \\ \hline
ReLU, 64 & \nPriceReluM & \nKernReluM & \nMixReluM & \nCeilReluM & \nVsPriceReluM & \nVsKernReluM & \wVReluM & \kappaReluM \\ \hline
ReLU, 256 & \nPriceReluL & \nKernReluL & \nMixReluL & \nCeilReluL & \nVsPriceReluL & \nVsKernReluL & \wVReluL & \kappaReluL \\ \hline
\end{tabular}}
\end{table}

The weight on the kernel rises with width, from \wVTanhS{} to \wVTanhL{} for tanh and from \wVReluS{} to \wVReluL{} for ReLU. On the 500 types of Section~\ref{sec:results:time} the best weight at width 256 falls between 1{,}000 and 4{,}000 steps from \vShortTanh{} to \vLongTanh{} for tanh (95\% interval of the change \vChangeTanh) and from \vShortRelu{} to \vLongRelu{} for ReLU, where the interval, \vChangeRelu, includes no change.

One could read this weight as a position between the two limits. To test that reading, we replaced the network's own kernel in \eqref{eq:mix} by three other partners for the price, again fixed on the 1{,}500 types and tested on the 300 new ones (Table~\ref{tab:partners}). For ReLU the own kernel is the best of the four partners at every width, though the usual tangent kernel comes close. For tanh it is not. The vote of the neighbours does slightly better at all three widths, at widths 16 and 64 even the usual tangent kernel, which belongs to ReLU networks, does, and at width 16 the low-degree fit is the best of all. The weight of the vote rises with width as well, from \nVoteVTanhS{} to \nVoteVTanhL{} for tanh, although the vote is no limit of training at all. A rising weight is therefore no evidence that networks approach a kernel, and for tanh the mix is a good predictor without telling which theory holds. A distance to the ceiling remains with every partner, for the own kernel \mixGapTanh{} points (tanh) and \mixGapRelu{} points (ReLU) at width 256.

\begin{table}[!htbp]
\centering
\caption{Other partners for the price in the mix, on the 300 new types, in percent of agreement. Weights and scales were fixed on the 1{,}500 types of the first sample in each case. The interval belongs to the difference between the first and the second mix, in points. ``Usual kernel'' is the usual ReLU tangent kernel and ``Fit'' the low-degree fit. This comparison was not planned.}
\label{tab:partners}
\footnotesize
\setlength{\tabcolsep}{2.5pt}
\begin{tabularx}{0.62\textwidth}{|l|Y|Y|Y|Y|c|}
\hline
\textbf{Network,} & \textbf{Own} & & \textbf{Usual} & & \textbf{Own minus} \\
\textbf{width} & \textbf{kernel} & \textbf{Vote} & \textbf{kernel} & \textbf{Fit} & \textbf{vote} \\ \hline
tanh, 16 & \nMixTanhS & \nVoteMixTanhS & \nStdMixTanhS & \nFitMixTanhS & \nVoteDiffTanhS \\ \hline
tanh, 64 & \nMixTanhM & \nVoteMixTanhM & \nStdMixTanhM & \nFitMixTanhM & \nVoteDiffTanhM \\ \hline
tanh, 256 & \nMixTanhL & \nVoteMixTanhL & \nStdMixTanhL & \nFitMixTanhL & \nVoteDiffTanhL \\ \hline
ReLU, 16 & \nMixReluS & \nVoteMixReluS & \nStdMixReluS & \nFitMixReluS & \nVoteDiffReluS \\ \hline
ReLU, 64 & \nMixReluM & \nVoteMixReluM & \nStdMixReluM & \nFitMixReluM & \nVoteDiffReluM \\ \hline
ReLU, 256 & \nMixReluL & \nVoteMixReluL & \nStdMixReluL & \nFitMixReluL & \nVoteDiffReluL \\ \hline
\end{tabularx}
\end{table}

\subsection{Real tables}\label{sec:results:real}
Real tables are far kinder to networks than random functions. Claim 3 compared them with all functions. With one hidden row the mean accuracy over the \realSets{} data sets is \accTanhOneRate\% (tanh) and \accReluOneRate\% (ReLU) when a combination of features is labelled by whether its class rate is above that of its data set, and \accTanhOneMaj\% and \accReluOneMaj\% with majority labels. It is above one half in every data set. Of all four-input functions, \belowHalfShareTanhS\% are hard for tanh and \belowHalfShareReluS\% for ReLU, and in every data set the share of hard tables is smaller than that. All planned tests of this claim, for both labellings and with one hidden row or one per class, give $p\le\claimThreeP$ (signed-rank tests in SciPy, with Holm's correction over the 32 tests of this claim). With majority labels and one row per class only 23 data sets have usable tables, and hard tables are rarer in 22 (tanh) and 21 (ReLU) of them.

\begin{figure}[!htbp]
\centering
\includegraphics[width=\textwidth]{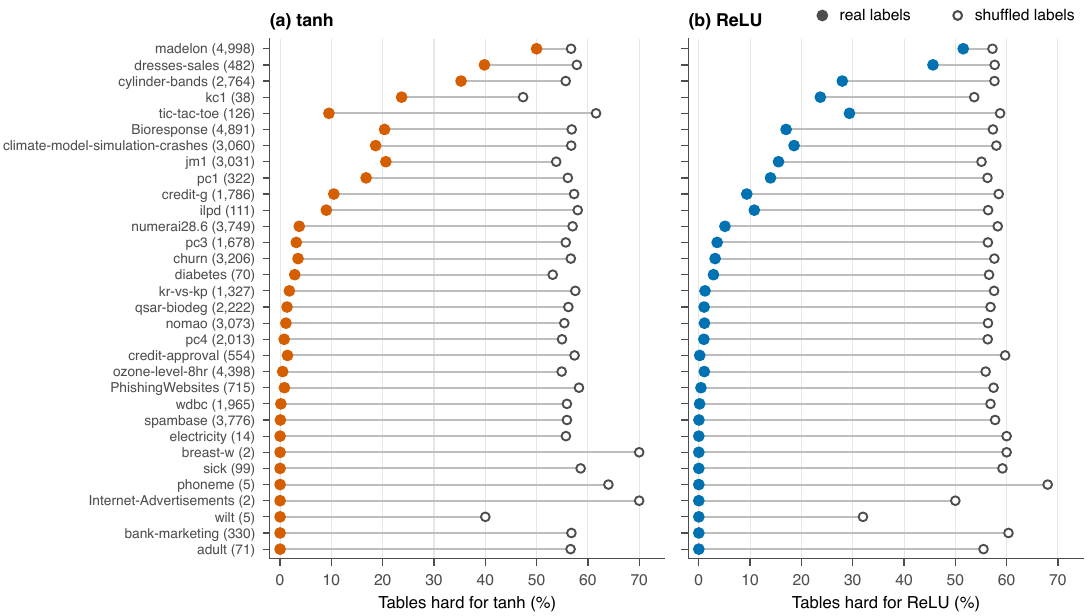}
\caption{In every data set, hard tables are rarer with real labels than with shuffled ones. Share of four-input tables whose type has a census accuracy below one half, for tables labelled by whether the class rate is above that of the data set and one hidden row. The number of tables is given in brackets.}
\label{fig:real}
\end{figure}

Shuffled labels are the stricter reference. With rate labels, on average over the data sets \realTanhOneRate\% of the tables are hard for tanh networks and \realReluOneRate\% for ReLU networks (\pooledTanh\% and \pooledRelu\% of all tables pooled), against \shufTanhOneRate\% and \shufReluOneRate\% after shuffling the labels, and the share falls in every one of the \realSets{} data sets (Table~\ref{tab:real}, Figure~\ref{fig:real}). The spread between data sets is wide. In madelon, an artificial benchmark in which most features are noise, half of the tables are hard, close to shuffled labels. In more than half of the data sets it is under 3\%.

\begin{table}[!htbp]
\centering
\caption{Share of real four-input tables, in percent, whose type has a census accuracy below one half, averaged over data sets, with real and with shuffled labels. ``Rarer'' counts the data sets in which real labels give the smaller share. In the third row \tiesRealTanh{} (tanh) and \tiesRealRelu{} (ReLU) data sets are ties. In the last row only 18 data sets have tables with two rows of each class, which this design needs, under both real and shuffled labels. $p$ is from the exact one-sided Wilcoxon signed-rank test over data sets, without the tied ones, after Holm's correction for the eight tests. Accuracies are those of width 16.}
\label{tab:real}
\footnotesize
\resizebox{\textwidth}{!}{%
\begin{tabular}{|l|l|c|c|c|c|c|c|c|c|}
\hline
 & & \multicolumn{4}{c|}{\textbf{tanh}} & \multicolumn{4}{c|}{\textbf{ReLU}} \\ \hline
\textbf{Label of a combination} & \textbf{Hidden} & \textbf{Real} & \textbf{Shuffled} & \textbf{Rarer} & \textbf{$p$} & \textbf{Real} & \textbf{Shuffled} & \textbf{Rarer} & \textbf{$p$} \\ \hline
Rate above the data set's & One row & \realTanhOneRate & \shufTanhOneRate & \rarerTanhOneRate & \pvTanhOneRate & \realReluOneRate & \shufReluOneRate & \rarerReluOneRate & \pvReluOneRate \\ \hline
Rate above the data set's & One per class & \realTanhPairRate & \shufTanhPairRate & \rarerTanhPairRate & \pvTanhPairRate & \realReluPairRate & \shufReluPairRate & \rarerReluPairRate & \pvReluPairRate \\ \hline
Majority class & One row & \realTanhOneMaj & \shufTanhOneMaj & \rarerTanhOneMaj & \pvTanhOneMaj & \realReluOneMaj & \shufReluOneMaj & \rarerReluOneMaj & \pvReluOneMaj \\ \hline
Majority class & One per class & \realTanhPairMaj & \shufTanhPairMaj & \rarerTanhPairMaj & \pvTanhPairMaj & \realReluPairMaj & \shufReluPairMaj & \rarerReluPairMaj & \pvReluPairMaj \\ \hline
\end{tabular}}
\end{table}

The labelling we had planned as the main one, majority class with one hidden row, shows no clear difference from shuffled labels ($p=\pvTanhOneMaj$): \realTanhOneMaj\% against \shufTanhOneMaj\% hard tables for tanh, with a mean accuracy that is even higher after shuffling (\shufAccTanhOneMaj\% against \accTanhOneMaj\%). Many of these tables carry a single label (\constantMaj{} of \realTables{}) or nearly so, and such tables are easy for any learner. With one row of each class hidden, which removes this effect, real labels are again far better than shuffled ones. The functions of Table~\ref{tab:functions} are uncommon in practice but not absent. ``Sorted'' occurs \sortedRate{} times and 18e7 \eSevenRate{} times among the \realTables{} tables with rate labels, while full parity never occurs, and \typesSeenRate{} of the \typesFour{} types are seen at least once.

\subsection{Discussion}\label{sec:results:discussion}
Two theories describe where training goes, one for endless training and one for networks that hardly move. The census shows how far each carries for small networks. For ReLU at width 16 both carry about equally far, and the simple rule ``the cheaper table wins'' already names 85\% of the answers when a perfect fixed rule would name about \wCeilReluS\%. For tanh the price is much the better guide at small width, and it gains again when training goes on. We did not expect this, since the theorems on margins rest on homogeneity or something close to it \citep{cai2025implicit}, which tanh lacks, and the price is only a lower bound for tanh networks. A theorem on the limit of training for bounded activations would close the gap between what we see and what is proved.

Studies of simpler models describe a passage from a kernel to a margin solution as training goes on, and towards the kernel as networks get wider \citep{woodworth2020kernel,moroshko2020implicit,lyu2024dichotomy}. For ReLU our results fit that picture. The lead of the price rule turns negative with width and climbs back to about zero with longer training, and a mix with one weight per width closes about half of the distance between the better rule and the ceiling at width 256. That the network's own kernel is the best partner we tried does not prove that it describes training. For tanh the direction of the changes is the same, and on four inputs the kernel rule takes the lead at width 256 as well. On five inputs it does not. The two sizes agree once the rows are split: where the neighbouring rows give a clear answer, wide tanh networks give it too and the kernel rule repeats it; elsewhere the price rule is the better guide. A vote of the neighbours therefore does better than either rule on five inputs after 1{,}000 steps, and it loses ground when training continues. The vote can be read in terms of levels, since
\[
\sum_{i=1}^{n}f(r\oplus e_i)=\sum_T(n-2|T|)\,\hat f(T)\,\chi_T(r),
\]
where $r\oplus e_i$ is the row that differs from $r$ in input $i$. It favours low levels and works against high ones. Wide tanh networks on five inputs agree with it more than with any other rule of Table~\ref{tab:width}, the linear fit included. We do not know why the rule built on their own tangent kernel predicts them so much worse where the neighbours disagree.

The comparison also depends on details that are easy to miss. Against kernels used in the ordinary way, as exact interpolators, the price rule looks \priceLeadReluAbs{} points better for ReLU. Once kernel and network are given the same margin and the same free constant, that lead disappears against the usual tangent kernel and shrinks to about one point against the network's own. A study that compares trained networks with their tangent kernel should therefore make the two problems as alike as possible, or it will credit feature learning with a difference that comes from the loss.

For practice, accuracy below one half on held-out rows can be a property of the function and the activation, with nothing wrong in the code. Trying a second activation sometimes helps when a table is nearly complete. With one or two hidden rows it repairs ``sorted'' and 18e7, but over all functions that networks of width 16 mostly get wrong it lifts only about one in five above one half, and with wide networks some functions, parity among them, defeat both. With half of the rows hidden it repairs neither of the two named functions and about one failing function in ten. If a certain kind of function is suspected, its prices suggest which activation to expect trouble from (Table~\ref{tab:types} in Appendix~\ref{app:more} lists them for all four-input types, with the accuracies); we did not test this as a way to choose one. With an unknown label the price tells only which answer the network will give, not whether it is right. The real tables suggest why such failures seldom come up. With rate labels, single inputs carry \levRealOne\% of the weight of a table on average and triples \levRealThree\%, against \levAllOne\% each over all functions. Where labels are close to noise, as in madelon, that advantage is gone.

\section{Conclusion}\label{sec:conclusion}
We trained tanh and ReLU networks with one hidden layer on one function of every type, which together stand for all Boolean functions of four and five inputs, and recorded what they answer on hidden rows. The average is one half by necessity. Which functions fall below it depends on the function and, in part, on the activation: networks mostly fail on functions that take much weight to fit. With one hidden row, tanh networks fail on ``sorted'' and ReLU networks on 18e7, a function made mostly of triples, and on these two the other activation is right on about three quarters of the rows. Over all functions a change of activation seldom helps that much, and with half of the rows hidden no function of four inputs differs by more than \dHalfLargest{} points between the activations. For ReLU, pairs of inputs are cheap and triples expensive, and the price of ``sorted'' is exactly $4\sqrt6$.

At 16 units the price rule, which picks the completion of the table that needs less weight (for tanh, by a lower bound on it), predicts \priceTanh\% of the tanh answers and \priceRelu\% of the ReLU answers on a sample of five-input functions, against \fitSampleTanh\% and \fitSampleRelu\% for a least-squares fit of low degree, the best rule we tried that uses neither a network nor a kernel. At width 16 it is ahead even of the best rule by distance, which was fitted to the networks' own answers. More width moves the answers towards the kernel rule, and longer training moves them back. For tanh the kernel rule overtakes the price rule only where the neighbouring rows agree, and there it repeats their vote, which on five inputs beats both rules for wide networks after 1{,}000 steps. A mix of price and kernel, fixed on other functions, predicts \nMixTanhL\% (tanh) and \nMixReluL\% (ReLU) of the answers of wide networks on new functions.

In \realSets{} real data sets, functions that networks mostly get wrong were uncommon. They were rarer than with shuffled labels when combinations were labelled by class rate, but not clearly so under the majority labelling we had planned as the main one.

\subsection{Limitations and future work}\label{sec:conclusion:limits}
The networks are small and the tables complete, with four or five binary inputs and one hidden row in the main design. The strong contrasts between activations are limited to that case; with half of the rows hidden we recorded accuracies on four inputs only and did not test the rules, because the two-table argument does not apply as it stands. A larger number of inputs cannot be enumerated. Most runs use Adam with one learning rate. On four inputs the pattern over functions was much the same with gradient descent, other learning rates and other starting scales, and changed more with width and depth (Table~\ref{tab:other}), but with five inputs wide networks and long training were tested on samples only, training length was varied at width 256 only, and the rules were not tested beyond 4{,}000 steps.

The two rules have gaps of their own. For tanh the price is a lower bound, and for parity it lies well below the cost of any network we found. Both theories describe plain gradient steps, whereas the networks were trained with Adam. For homogeneous networks, Adam without momentum leads to the same margin problem \citep{wang2021implicit}; for linear models Adam maximises a margin in another norm \citep{zhang2024implicit}. On four inputs at width 16 the price rule also leads for gradient descent with momentum (\qSgdPriceTanh\% against \qSgdKernTanh\% for tanh, \qSgdPriceRelu\% against \qSgdKernRelu\% for ReLU); wider networks were not trained that way. The kernel rule leaves out the output of the network before training, which is not zero here. A better rule might model the optimiser itself. The simplest candidate, the solution of the linearised network whose largest weight change is smallest, does worse than the kernel rule on four inputs (\adamRuleTanhL\% and \adamRuleReluL\% at width 256). A third candidate, the prior over functions at random weights \citep{valle2018deep,mingard2025deep}, was not computed. Because the neighbour vote is a slightly better partner for the price than the kernel with tanh, the weight in the mix cannot be read as a position between two theories. Prices are numerical apart from ``sorted'' with ReLU. Their errors are below one percent on the \solvedTables{} of \checkedTables{} tables that the wider search settled (Table~\ref{tab:accuracy}) and matter only for near ties; the two log prices differ by less than 0.005 on \tiesTanh\% of the hidden rows for tanh and \tiesRelu\% for ReLU. The price rule was compared with networks that were already trained when claims 4 and 5 were written; the later claims were fixed before any such comparison. In the real tables, 0/1 features whose median is 1 were dropped, and four data sets contribute at most five tables each. Some data sets are related, for instance the five on software defects (pc1, pc3, pc4, kc1 and jm1), so the tests treat them as more independent than they are. The next steps we see are a margin theorem for tanh, an account of why wide tanh networks side with neighbouring rows more than their tangent kernel does, exact prices for more functions, and the same comparison on tables with more than one hidden row.

\appendix
\setcounter{figure}{0}
\renewcommand{\thefigure}{A\arabic{figure}}
\setcounter{table}{0}
\renewcommand{\thetable}{A\arabic{table}}
\section{Proofs}\label{app:proofs}
This appendix proves the statements of the main text and two that were only mentioned there. We write $\hat f(T)=N^{-1}\sum_xf(x)\chi_T(x)$, which inverts \eqref{eq:fourier} because the products are orthogonal, $\sum_x\chi_T(x)\chi_U(x)=N\,[T=U]$.

\begin{proof}[Theorem~\ref{thm:nfl}]
The functions $f$ and $f^r$ agree on every row except $r$, so the learner receives the same input for both and its prediction has the same distribution. Exactly one of $f(r)$ and $f^r(r)$ equals any given value, so the two probabilities of being right add up to 1. The map $f\mapsto f^r$ pairs up all functions, and each pair averages $1/2$. If a fixed set of rows is hidden, the learner does not see $f(r)$ for any $r$ in it, and the same pairing applies to each of them.
\end{proof}

\begin{corollary}\label{cor:types}
Let $\pi$ be a permutation of the rows that renames or negates inputs. Suppose that for every such $\pi$, every $f$ and every $r$ the prediction for $f\circ\pi$ at $r$ has the law of the prediction for $f$ at $\pi(r)$, and that the prediction for $-f$ has the law of the negated prediction for $f$. Then the accuracy averaged over all rows is the same for all functions of one type, and its average over types, weighted by their sizes, is exactly $1/2$.
\end{corollary}
\begin{proof}
The learner is right on $f\circ\pi$ at $r$ with the probability that it is right on $f$ at $\pi(r)$. Summing over $r$, and using that $\pi$ permutes the rows, gives the same total for both functions. Negating the output negates prediction and label alike. The accuracy is therefore constant on a type, the weighted average over types equals the average over all functions, and Theorem~\ref{thm:nfl} applies to each row.
\end{proof}

\noindent For the kernels let $K_\lambda=K+\lambda I$. Kernel ridge regression on all rows except $r$ finds $\alpha$ with $\alpha_r=0$ and $\sum_yK_\lambda(x,y)\alpha_y=f(x)$ for all $x\ne r$, and predicts $p_r=\sum_yK(r,y)\alpha_y$. Such an $\alpha$ exists, because $K_\lambda$ restricted to the other rows is positive definite.

\begin{lemma}\label{lem:eig}
Every $\chi_T$ is an eigenvector of $K_\lambda$ with a positive eigenvalue that depends only on $|T|$.
\end{lemma}
\begin{proof}
Write $xz$ for the entrywise product. Since $\langle x,y\rangle$ depends only on $xy$, we have $K(x,y)=k(xy)$ for some function $k$. With $y=xz$ and $\chi_T(xz)=\chi_T(x)\chi_T(z)$,
\[
\sum_yK(x,y)\chi_T(y)=\Bigl(\sum_zk(z)\chi_T(z)\Bigr)\chi_T(x).
\]
The value $k(z)=\kappa(\sum_iz_i)$ does not change when the entries of $z$ are permuted, so the bracket depends on $T$ only through $|T|$. Adding $\lambda I$ adds $\lambda$ to each eigenvalue, and positivity follows from positive definiteness.
\end{proof}

\begin{lemma}\label{lem:diag}
All diagonal entries of $K_\lambda^{-1}$ equal $M=\frac1N\sum_{k=0}^n\binom nk\frac1{\mu_k}=\frac1H$.
\end{lemma}
\begin{proof}
The vectors $N^{-1/2}\chi_T$ are an orthonormal basis of eigenvectors, so $K_\lambda^{-1}(x,x)=N^{-1}\sum_T\mu_{|T|}^{-1}\chi_T(x)^2$, and $\chi_T(x)^2=1$.
\end{proof}

\begin{lemma}\label{lem:loo}
$p_r=f(r)-(K_\lambda^{-1}f)(r)/M$.
\end{lemma}
\begin{proof}
Let $g=K_\lambda\alpha$. Then $g(x)=f(x)$ for $x\ne r$, and $g(r)=p_r$ because $\alpha_r=0$. Hence $g=f-(f(r)-p_r)e_r$ with $e_r$ the indicator of $r$. Applying $K_\lambda^{-1}$ and reading off entry $r$ gives $0=(K_\lambda^{-1}f)(r)-(f(r)-p_r)M$.
\end{proof}

\begin{proof}[Theorem~\ref{thm:allornothing}]
By Lemma~\ref{lem:eig}, $K_\lambda^{-1}f=f/\mu_d$. Insert this in Lemma~\ref{lem:loo}, multiply by $f(r)$ and use $f(r)^2=1$ and $1/M=H$ (Lemma~\ref{lem:diag}).
\end{proof}

\begin{proof}[Theorem~\ref{thm:always}]
The harmonic mean of positive numbers that are not all equal lies strictly between the smallest and the largest. Apply Theorem~\ref{thm:allornothing} to $\chi_T$ with $|T|$ a level of smallest eigenvalue, and to one of largest. If all eigenvalues equal $\mu$, then $K_\lambda=\mu I$ and Lemma~\ref{lem:loo} gives $p_r=f(r)-f(r)=0$.
\end{proof}

\begin{theorem}\label{thm:margin}
For every Boolean function $f$,
\[
\frac1N\sum_rf(r)\,p_r=1-H\sum_T\frac{\hat f(T)^2}{\mu_{|T|}}.
\]
\end{theorem}
\begin{proof}
Multiply Lemma~\ref{lem:loo} by $f(r)$ and average over $r$. This gives $1-\frac HN f^{\top}K_\lambda^{-1}f$, and $f^{\top}K_\lambda^{-1}f=N\sum_T\hat f(T)^2/\mu_{|T|}$ by Lemma~\ref{lem:eig} and orthogonality.
\end{proof}

\begin{proof}[Proposition~\ref{prop:amgm}]
The first claim is $a^2+\|\theta\|^2\ge2|a|\|\theta\|$. If $\varphi(tz)=t\varphi(z)$ for $t>0$, replacing $(a,\theta)$ by $(a/t,t\theta)$ does not change the network. Units with $a=0$ or $\theta=0$ can be dropped, the latter because $\varphi(0)=0$. For the others $t=(|a|/\|\theta\|)^{1/2}$ makes $|a/t|=\|t\theta\|$ and turns the inequality into an equality.
\end{proof}

\begin{proof}[Proposition~\ref{prop:invariant}]
Renaming or negating inputs acts on the $w_j$ by a signed permutation, which keeps $\|\theta_j\|$. Negating the output is matched by $(a_j,c)\mapsto(-a_j,-c)$. Both maps are invertible.
\end{proof}

\begin{proof}[Proposition~\ref{prop:dual}]
For a network $g$ that separates $f$ with margin 1, $\sum_xu(x)\le\sum_xu(x)f(x)g(x)$. The constant $c$ drops out because $\sum_xu(x)f(x)=0$, and what remains is $\sum_ja_j\sum_xu(x)f(x)\varphi(\langle w_j,x\rangle+b_j)\le2\sum_j|a_j|\|\theta_j\|$.
\end{proof}

\begin{proof}[Proposition~\ref{prop:sorted}]
\emph{Upper bound.} Identity \eqref{eq:sorted} is a check of 16 rows. Its right-hand side is a network with four units, $|a_j|=\frac12$, $\|w_j\|=\sqrt6$ and $b_j=0$, so the sum in \eqref{eq:price} is $2\cdot4\cdot\frac12\sqrt6=4\sqrt6$ and the price is at most that.

\emph{Lower bound.} Use Proposition~\ref{prop:dual} with $u(x)=\sqrt6/4$ on all rows, so that $\sum_xu(x)=4\sqrt6$; the function is 1 on eight rows and $-1$ on eight, so $\sum_xu(x)s(x)=0$. Let $h_x=\langle w,x\rangle+b$ and $y=(w,b)$. Because $\sum_xs(x)x=0$ and $2\varphi(h)=h+|h|$, it remains to show
\[
\Bigl|\sum_{s(x)=1}|h_x|-\sum_{s(x)=-1}|h_x|\Bigr|\le\frac{16}{\sqrt6}\,\|y\|.
\]
In one direction write $|h_x|=\sigma_xh_x$ with $\sigma_x=\pm1$ on the rows with $s(x)=1$, and use $-|h_x|\le-t_xh_x$ on the others, for any $t_x\in[-1,1]$. The left side is then at most $\langle z,y\rangle$ with $z=\sum_{s=1}\sigma_x(x,1)-\sum_{s=-1}t_x(x,1)$. For each of the $2^8$ patterns $\sigma$ there are $t_x\in\{0,\pm\frac13,\pm\frac23,\pm1\}$ with $\|z\|^2\le\frac{128}3=(16/\sqrt6)^2$. The other direction exchanges the two groups of rows and needs another $2^8$ patterns. All 512 choices were found by computer and are checked one by one in the formal proof. The statement on the cost follows from Proposition~\ref{prop:amgm}.
\end{proof}

\FloatBarrier
\section{Formal statements in Lean}\label{app:lean}
\begin{figure}[!htbp]
\centering
\includegraphics[width=\textwidth]{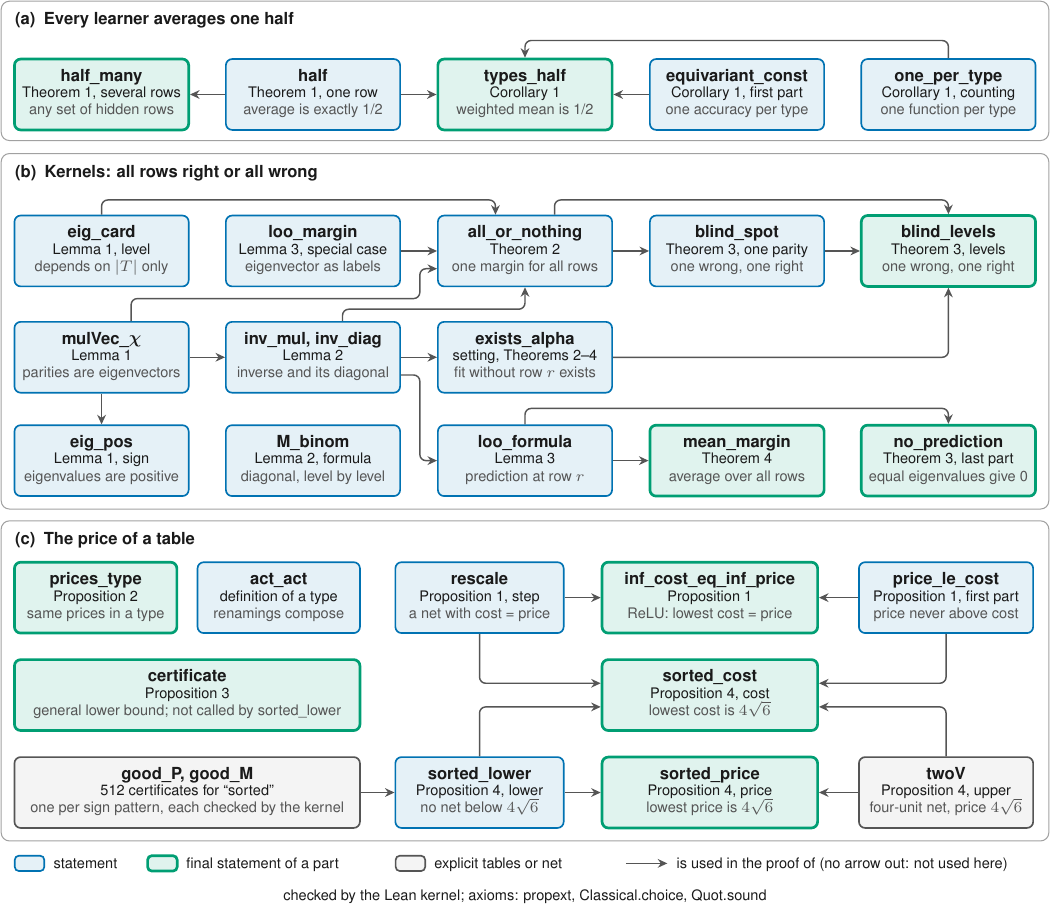}
\caption{Structure of the formal proofs. An arrow from one box to another means that the second proof uses the first statement.}
\label{fig:lean}
\end{figure}

The statements of Appendix~\ref{app:proofs} were also proved in Lean~4 with Mathlib. The proofs use no axioms beyond the three standard ones of Lean and contain no gaps. Figure~\ref{fig:lean} shows how they depend on each other, and Figures~\ref{fig:leanA} and~\ref{fig:leanB} give the definitions and main statements in the form in which Lean checks them, with proofs left out. Table~\ref{tab:lean} links the names to this paper.

A few statements differ in form from the text. A row is a vector of integer units $\pm1$, and a function is real-valued with $f(x)^2=1$. Theorem~\ref{thm:nfl} is stated for one row and for a fixed set of rows. In Lean \texttt{price} is the sum in \eqref{eq:price} for one network; our price is the infimum of the set \texttt{prices}. The infimum of an empty set is 0 in Lean, whereas our price is infinite if no network separates the table; Proposition~\ref{prop:dual} is therefore stated for each network, and for ``sorted'' Lean proves that the minimum is attained. The lower bound for ``sorted'' is proved directly from the 512 patterns and does not pass through Proposition~\ref{prop:dual}. Lean says nothing about training, the lists of types or the numerical prices.

\begin{figure}[!htbp]
\begin{lstlisting}
def accuracy (r : ι) (a : ({x // x ≠ r} → Bool) → ℝ) (f : ι → Bool) : ℝ :=
  if f r then a (fun x => f x) else 1 - a (fun x => f x)

theorem half (r : ι) (a : ({x // x ≠ r} → Bool) → ℝ) :
    (∑ f : ι → Bool, accuracy r a f) / (Fintype.card (ι → Bool) : ℝ) = 1 / 2 := …

abbrev Q (n : ℕ) := Fin n → ℤˣ

def χ (T : Finset (Fin n)) (x : Q n) : ℝ := ∏ i ∈ T, v (x i)

def kernel (κ : ℝ → ℝ) : Matrix (Q n) (Q n) ℝ := fun x y => κ (∑ i, v (x i) * v (y i))

def eig (κ : ℝ → ℝ) (lam : ℝ) (T : Finset (Fin n)) : ℝ := ∑ z : Q n, κ (∑ i, v (z i)) * χ T z + lam

def M (κ : ℝ → ℝ) (lam : ℝ) (n : ℕ) : ℝ := (∑ T : Finset (Fin n), (eig κ lam T)⁻¹) / 2 ^ n

theorem all_or_nothing (κ : ℝ → ℝ) (lam : ℝ) (hpos : ∀ T : Finset (Fin n), 0 < eig κ lam T) (d : ℕ)
      (c : Finset (Fin n) → ℝ)
    (hc : ∀ T, T.card ≠ d → c T = 0) (f : Q n → ℝ) (hf : f = ∑ T, c T • χ T) (hsq : ∀ x, f x * f x = 1)
    (D : Finset (Fin n)) (hD : D.card = d) (r : Q n) (α : Q n → ℝ) (hr : α r = 0)
    (hα : ∀ x, x ≠ r → (kernel κ + lam • (1 : Matrix (Q n) (Q n) ℝ)).mulVec α x = f x) :
    f r * (kernel κ).mulVec α r = 1 - (M κ lam n)⁻¹ / eig κ lam D := …

def coef (f : Q n → ℝ) (T : Finset (Fin n)) : ℝ := (∑ x, f x * χ T x) / 2 ^ n

theorem mean_margin (κ : ℝ → ℝ) (lam : ℝ) (hpos : ∀ T : Finset (Fin n), 0 < eig κ lam T) (f : Q n → ℝ)
    (hsq : ∀ x, f x * f x = 1) (α : Q n → Q n → ℝ) (hr : ∀ r, α r r = 0)
    (hα : ∀ r x, x ≠ r → (kernel κ + lam • (1 : Matrix (Q n) (Q n) ℝ)).mulVec (α r) x = f x) :
    (∑ r, f r * (kernel κ).mulVec (α r) r) / 2 ^ n = 1 - (M κ lam n)⁻¹ * ∑ T, coef f T ^ 2 / eig κ lam T := …
\end{lstlisting}
\caption{Lean definitions and statements for Theorems~\ref{thm:nfl}, \ref{thm:allornothing} and~\ref{thm:margin}. A learner is given by the probability with which it answers ``true''; \texttt{v} turns a unit into a real number, and the hypotheses \texttt{hr} and \texttt{h$\alpha$} say that $\alpha$ solves the regression without row $r$. Proofs are replaced by dots.}
\label{fig:leanA}
\end{figure}

\begin{figure}[!htbp]
\begin{lstlisting}
structure Net (n m : ℕ) where
  a : Fin m → ℝ
  w : Fin m → Fin n → ℝ
  b : Fin m → ℝ
  c : ℝ

def pre (N : Net n m) (j : Fin m) (x : Q n) : ℝ := ∑ i, N.w j i * v (x i) + N.b j

def out (φ : ℝ → ℝ) (N : Net n m) (x : Q n) : ℝ := N.c + ∑ j, N.a j * φ (N.pre j x)

def price (N : Net n m) : ℝ := ∑ j, 2 * |N.a j| * N.len j

def cost (N : Net n m) : ℝ := ∑ j, (N.a j ^ 2 + N.sq j)

def Sep (φ : ℝ → ℝ) (f : Q n → ℝ) (N : Net n m) : Prop := ∀ x, 1 ≤ f x * N.out φ x

def prices (φ : ℝ → ℝ) (f : Q n → ℝ) : Set ℝ := {p | ∃ m, ∃ N : Net n m, N.Sep φ f ∧ N.price = p}

def costs (φ : ℝ → ℝ) (f : Q n → ℝ) : Set ℝ := {p | ∃ m, ∃ N : Net n m, N.Sep φ f ∧ N.cost = p}

theorem inf_cost_eq_inf_price (φ : ℝ → ℝ) (hφ : ∀ t z, 0 < t → φ (t * z) = t * φ z) (f : Q n → ℝ) :
    sInf (costs φ f) = sInf (prices φ f) := …

theorem certificate (φ : ℝ → ℝ) (f u : Q n → ℝ) (hu : ∀ x, 0 ≤ u x) (h0 : ∑ x, u x * f x = 0)
    (h1 : ∀ (w : Fin n → ℝ) (b : ℝ), |∑ x, u x * f x * φ (∑ i, w i * v (x i) + b)|
      ≤ 2 * √(∑ i, w i ^ 2 + b ^ 2))
    (N : Net n m) (hN : N.Sep φ f) : ∑ x, u x ≤ N.price := …

def sorted4 (x : Q 4) : ℝ :=
  if ((x 0 : ℤ) ≤ x 1 ∧ (x 1 : ℤ) ≤ x 2 ∧ (x 2 : ℤ) ≤ x 3)
      ∨ ((x 0 : ℤ) ≥ x 1 ∧ (x 1 : ℤ) ≥ x 2 ∧ (x 2 : ℤ) ≥ x 3) then 1 else -1

def relu (t : ℝ) : ℝ := max t 0

theorem sorted_price : IsLeast (prices relu sorted4) (4 * √6) := …

theorem sorted_cost : IsLeast (costs relu sorted4) (4 * √6) := …

#print axioms sorted_price  -- 'Census.sorted_price' depends on axioms: [propext, Classical.choice, Quot.sound]
\end{lstlisting}
\caption{Lean definitions and statements for Propositions~\ref{prop:amgm}, \ref{prop:dual} and~\ref{prop:sorted}. \texttt{N.sq j} and \texttt{N.len j} are the squared length and the length of $(w_j,b_j)$. \texttt{IsLeast} says that $4\sqrt6$ is attained and that nothing smaller is. The last line is Lean's report on the axioms used.}
\label{fig:leanB}
\end{figure}

\begin{table}[!htbp]
\centering
\caption{Names of the formal statements.}
\label{tab:lean}
\footnotesize
\begin{tabularx}{0.62\textwidth}{|l|Y|}
\hline
\textbf{Statement} & \textbf{Name in Lean} \\ \hline
Theorem~\ref{thm:nfl} & \texttt{half}, \texttt{half\_many} \\ \hline
Corollary~\ref{cor:types} & \texttt{equivariant\_const}, \texttt{one\_per\_type}, \texttt{types\_half} \\ \hline
Lemmas~\ref{lem:eig} to~\ref{lem:loo} & \texttt{mulVec\_$\chi$}, \texttt{eig\_card}, \texttt{eig\_pos}, \texttt{inv\_mul}, \texttt{inv\_diag}, \texttt{M\_binom}, \texttt{exists\_alpha}, \texttt{loo\_formula} \\ \hline
Theorem~\ref{thm:allornothing} & \texttt{all\_or\_nothing}, \texttt{right\_everywhere\_iff} \\ \hline
Theorem~\ref{thm:always} & \texttt{blind\_spot}, \texttt{blind\_levels}, \texttt{no\_prediction} \\ \hline
Theorem~\ref{thm:margin} & \texttt{mean\_margin} \\ \hline
Proposition~\ref{prop:amgm} & \texttt{price\_le\_cost}, \texttt{rescale}, \texttt{inf\_cost\_eq\_inf\_price} \\ \hline
Proposition~\ref{prop:invariant} & \texttt{prices\_type} \\ \hline
Proposition~\ref{prop:dual} & \texttt{certificate} \\ \hline
Proposition~\ref{prop:sorted} & \texttt{sorted\_identity}, \texttt{sorted\_price}, \texttt{sorted\_cost}, \texttt{gamma\_sorted}, \texttt{gamma\_sorted\_cost} \\ \hline
\end{tabularx}
\end{table}

\FloatBarrier
\section{Further results}\label{app:more}
This appendix gives the census for other learners and other training settings, the accuracy of the prices, and the results for every four-input type.

Table~\ref{tab:learners} repeats the four-input census for eleven classical learners. Each start shows the learner a random member of the type, so that ties cannot favour one member. The learners come from scikit-learn with default settings, except that naive Bayes is the Bernoulli version and the linear and quadratic support vector machines use $C=1000$ and the quadratic one an offset of 1. There are 24 starts, 5 for the forest and 3 for boosting. The averages lie between 50.0\% and 50.4\%, and every learner has between one and fifteen types that it always gets wrong. ``Sorted'' again separates them. Linear models, naive Bayes, gradient boosting and the Gaussian support vector machine with $C=1$ never get a hidden row right, while the quadratic one and the Gaussian one with $C=1000$ always do.

\begin{table}[!htbp]
\centering
\caption{Classical learners on all \typesFour{} four-input types with one hidden row: mean accuracy over all functions in percent, number of types always wrong and always right, and accuracy on ``sorted''. SVM stands for support vector machine.}
\label{tab:learners}
\footnotesize
\setlength{\tabcolsep}{4pt}
\begin{tabularx}{0.62\textwidth}{|l|Y|Y|Y|Y|}
\hline
\textbf{Learner} & \textbf{Mean} & \textbf{Always wrong} & \textbf{Always right} & \textbf{Sorted} \\ \hline
Decision tree & \cltreeMean & \cltreeWrong & \cltreeRight & \cltreeSorted \\ \hline
Random forest & \clforestMean & \clforestWrong & \clforestRight & \clforestSorted \\ \hline
Gradient boosting & \clboostingMean & \clboostingWrong & \clboostingRight & \clboostingSorted \\ \hline
Nearest neighbour & \clOnennMean & \clOnennWrong & \clOnennRight & \clOnennSorted \\ \hline
Three nearest neighbours & \clThreennMean & \clThreennWrong & \clThreennRight & \clThreennSorted \\ \hline
SVM, Gaussian, $C=1000$ & \clsvmrbfCOneZeroZeroZeroMean & \clsvmrbfCOneZeroZeroZeroWrong & \clsvmrbfCOneZeroZeroZeroRight & \clsvmrbfCOneZeroZeroZeroSorted \\ \hline
SVM, Gaussian, $C=1$ & \clsvmrbfCOneMean & \clsvmrbfCOneWrong & \clsvmrbfCOneRight & \clsvmrbfCOneSorted \\ \hline
SVM, linear & \clsvmlinearMean & \clsvmlinearWrong & \clsvmlinearRight & \clsvmlinearSorted \\ \hline
SVM, quadratic & \clsvmpolyTwoMean & \clsvmpolyTwoWrong & \clsvmpolyTwoRight & \clsvmpolyTwoSorted \\ \hline
Logistic regression & \cllogisticMean & \cllogisticWrong & \cllogisticRight & \cllogisticSorted \\ \hline
Naive Bayes & \clnaivebayesMean & \clnaivebayesWrong & \clnaivebayesRight & \clnaivebayesSorted \\ \hline
\end{tabularx}
\end{table}

Table~\ref{tab:other} covers all settings of the networks. Cells with ``n/a'' belong to activations with no second setting. No network with square units fitted parity or one other type, so these two are left out of its count. At width 16 with one hidden layer the accuracies per type correlate with those of the main setting at 0.88 or more, whatever the learning rate, starting scale or optimiser. Width and depth change more. Other activations have weak spots of their own. Their trained costs predict them about as well: the trained-cost rule agrees with \otherActLow\% (sine) to \otherActHigh\% (softplus) of the answers of the seven other activations. Networks with sine units get ``sorted'', 18e7 and parity almost always right and fail on other functions, and networks with sigmoid units resemble those with tanh. One mean, for the absolute value, lies 3.8 standard errors below one half; repeating this setting with 150 new starts gave 49.99\% with a standard error of 0.04, so we take it as chance.

The rank tests between activations that we had planned say little, because every activation averages one half over all functions. A Friedman test over the nine activations at width 16, on the 220 types for which every activation has fitted networks, finds that their ranks over types differ ($p=\friedmanP$), and Nemenyi's critical difference separates \nemenyiPairs{} of the 36 pairs. Between tanh and ReLU a Wilcoxon signed-rank test over unweighted types gives $p=\activationWilcoxon$, while the mean difference weighted by type size has a 95\% interval of \activationDiffCi{} points.

\begin{table}[!htbp]
\centering
\caption{Other settings on four inputs with one hidden row, in percent unless noted: share of networks that fit their visible rows, mean accuracy over all fitted networks weighted by the number of functions, number of types with accuracy below 20\%, accuracy on three functions, and correlation over types with the main setting (same activation, width 16, learning rate 0.01, Adam). Networks of one hidden layer have width 16 unless noted; those with two or three hidden layers were trained for 2{,}000 steps at learning rate 0.003, and gradient descent used momentum 0.9 and learning rate 0.05 for 3{,}000 steps. Fifty starts per row, 20 at width 256.}
\label{tab:other}
\footnotesize
\setlength{\tabcolsep}{4pt}
\begin{tabular}{|l|c|c|c|c|c|c|c|}
\hline
\textbf{Setting} & \textbf{Fitted} & \textbf{Mean} & \textbf{Types below 20\%} & \textbf{sorted} & \textbf{18e7} & \textbf{parity} & \textbf{Correlation} \\ \hline
tanh, width 4 & 75.39 & 50.07 & 3 & 8.0 & 84.4 & 5.7 & 0.94 \\ \hline
tanh, width 8 & 99.02 & 49.98 & 2 & 3.4 & 74.4 & 27.9 & 0.99 \\ \hline
tanh, width 16 & 99.99 & 49.95 & 5 & 0.9 & 73.0 & 37.1 & 1.00 \\ \hline
tanh, width 64 & 100.00 & 50.08 & 8 & 0.9 & 68.9 & 8.2 & 0.93 \\ \hline
tanh, width 256 & 100.00 & 49.96 & 14 & 6.9 & 69.1 & 0.0 & 0.77 \\ \hline
tanh, starting weights $\times0.3$ & 99.46 & 50.00 & 9 & 0.8 & 84.7 & 1.6 & 0.94 \\ \hline
tanh, starting weights $\times3$ & 99.99 & 50.11 & 2 & 16.0 & 52.9 & 39.0 & 0.88 \\ \hline
tanh, learning rate 0.003 & 99.99 & 50.03 & 5 & 1.5 & 65.2 & 28.4 & 0.98 \\ \hline
tanh, learning rate 0.03 & 100.00 & 49.90 & 5 & 0.8 & 80.1 & 37.9 & 1.00 \\ \hline
tanh, gradient descent with momentum & 100.00 & 49.97 & 4 & 8.0 & 82.6 & 25.8 & 0.97 \\ \hline
tanh, 2 hidden layers of width 16 & 100.00 & 49.92 & 5 & 16.4 & 58.2 & 8.0 & 0.89 \\ \hline
tanh, 2 hidden layers of width 64 & 100.00 & 50.11 & 9 & 13.2 & 38.6 & 0.0 & 0.76 \\ \hline
tanh, 3 hidden layers of width 16 & 100.00 & 50.10 & 5 & 25.2 & 41.4 & 2.0 & 0.78 \\ \hline
tanh, 3 hidden layers of width 64 & 100.00 & 49.96 & 8 & 18.9 & 29.1 & 0.0 & 0.71 \\ \hline
ReLU, width 4 & 68.25 & 50.01 & 12 & 35.9 & 16.7 & 5.4 & 0.92 \\ \hline
ReLU, width 8 & 97.30 & 50.07 & 3 & 60.7 & 10.1 & 7.1 & 0.99 \\ \hline
ReLU, width 16 & 99.97 & 50.02 & 7 & 74.3 & 3.0 & 8.0 & 1.00 \\ \hline
ReLU, width 64 & 100.00 & 49.99 & 9 & 92.2 & 0.2 & 5.9 & 0.97 \\ \hline
ReLU, width 256 & 100.00 & 50.12 & 9 & 98.1 & 0.0 & 0.0 & 0.89 \\ \hline
ReLU, starting weights $\times0.3$ & 99.69 & 50.06 & 7 & 55.9 & 4.2 & 5.6 & 0.98 \\ \hline
ReLU, starting weights $\times3$ & 99.95 & 49.91 & 4 & 57.1 & 15.5 & 5.5 & 0.92 \\ \hline
ReLU, learning rate 0.003 & 99.98 & 49.99 & 5 & 66.6 & 4.0 & 6.1 & 0.99 \\ \hline
ReLU, learning rate 0.03 & 99.97 & 49.96 & 7 & 77.7 & 3.4 & 8.4 & 1.00 \\ \hline
ReLU, gradient descent with momentum & 99.59 & 49.95 & 7 & 49.0 & 4.8 & 5.6 & 0.96 \\ \hline
ReLU, 2 hidden layers of width 16 & 99.99 & 50.02 & 6 & 49.4 & 16.2 & 1.8 & 0.95 \\ \hline
ReLU, 2 hidden layers of width 64 & 100.00 & 49.87 & 8 & 70.4 & 10.6 & 0.0 & 0.88 \\ \hline
ReLU, 3 hidden layers of width 16 & 100.00 & 49.97 & 5 & 41.1 & 21.2 & 1.9 & 0.90 \\ \hline
ReLU, 3 hidden layers of width 64 & 100.00 & 50.08 & 8 & 51.0 & 15.9 & 0.0 & 0.85 \\ \hline
absolute value & 99.99 & 49.69 & 4 & 89.5 & 5.0 & 17.5 & n/a \\ \hline
erf & 99.99 & 49.91 & 5 & 0.8 & 71.1 & 43.0 & n/a \\ \hline
GELU & 100.00 & 49.99 & 5 & 70.6 & 3.8 & 4.1 & n/a \\ \hline
sigmoid & 99.74 & 49.92 & 8 & 0.1 & 79.3 & 8.6 & n/a \\ \hline
sine & 100.00 & 49.96 & 11 & 99.1 & 99.9 & 99.2 & n/a \\ \hline
softplus & 100.00 & 49.96 & 10 & 96.5 & 1.2 & 0.0 & n/a \\ \hline
square & 88.18 & 49.91 & 39 & 99.1 & 0.0 & none fitted & n/a \\ \hline
\end{tabular}
\end{table}

Table~\ref{tab:accuracy} compares the prices used in the paper with prices from a search that starts from 2{,}000 random units in each round and takes more than three times as many ascent steps. We regard a table as solved if no unit found breaks the constraint by more than 0.2\%. On the solved tables the largest difference is below one percent. On the \unsettledTables{} of \checkedTables{} tables that were not solved, the wider search still found units that break the constraint, by up to \unsettledTanh\% for tanh and \unsettledRelu\% for ReLU, so there the price is known only to within that margin.

\begin{table}[!htbp]
\centering
\caption{Accuracy of the prices: difference to the price from a wider search, in percent, on tables that the wider search solved. ``90\%'' is the value that 90\% of the tables stay below.}
\label{tab:accuracy}
\footnotesize\setlength{\tabcolsep}{4pt}
\begin{tabularx}{0.62\textwidth}{|l|Y|Y|Y|Y|Y|}
\hline
\textbf{Network, inputs} & \textbf{Tables} & \textbf{Solved} & \textbf{Med.} & \textbf{90\%} & \textbf{Max.} \\ \hline
tanh, 4 & \accTanhFourTab & \accTanhFourOk & \accTanhFourMed & \accTanhFourNinety & \accTanhFourMax \\ \hline
tanh, 5 & \accTanhFiveTab & \accTanhFiveOk & \accTanhFiveMed & \accTanhFiveNinety & \accTanhFiveMax \\ \hline
ReLU, 4 & \accReluFourTab & \accReluFourOk & \accReluFourMed & \accReluFourNinety & \accReluFourMax \\ \hline
ReLU, 5 & \accReluFiveTab & \accReluFiveOk & \accReluFiveMed & \accReluFiveNinety & \accReluFiveMax \\ \hline
\end{tabularx}
\end{table}

Table~\ref{tab:types} lists all \typesFour{} types of four-input functions with their level weights, prices and accuracies. To look up a function, write its truth table in hexadecimal and take the lowest code that renaming inputs, negating inputs or negating the output can give; the program \texttt{canonical} in the repository does this. ``Sorted'' is 1bd8 and parity 6996.

\FloatBarrier
\begin{landscape}
\fontsize{7}{7.6}\selectfont
\setlength{\tabcolsep}{3.9pt}\setlength{\extrarowheight}{1pt}
\setlength{\LTcapwidth}{\linewidth}
\input{table_types}
\end{landscape}
\section*{Data and code availability}
The real tables were built from the OpenML-CC18 collection (\url{https://www.openml.org/s/99}), which is public. The recorded answers of the networks and the scripts of the full runs are not part of the repository; repeating the census gives new random starts. Both samples can be redrawn from the list of types with NumPy's \texttt{default\_rng(seed).choice} and probabilities proportional to type size: seed 20261227 with replacement for the 1{,}500 types, and seed 20261228 without replacement, after setting the types already drawn to probability zero, for the 300 new ones. Table~\ref{tab:types} gives the accuracies of all \typesFour{} four-input types. The code is publicly available at \url{https://github.com/researchbackup27-sudo/boolean-census} under the MIT license. It contains a reference implementation of the methods, a program that lists all function types, a demonstration script that runs the methods end to end, and the formal proofs.

\section*{Declaration of competing interest}
The authors declare that they have no known competing financial interests or personal relationships that could have appeared to influence the work reported in this paper.

\section*{Author contributions}
\textbf{Miit Daga:} Conceptualization, Methodology, Software, Validation, Formal analysis, Investigation, Data curation, Visualization, Writing -- original draft. \textbf{Swarna Priya Ramu:} Conceptualization, Validation, Writing -- review \& editing, Supervision, Project administration.

\small\setlength{\bibsep}{4pt}
\bibliographystyle{model1-num-names}
\bibliography{references}

\end{document}

%% file: numbers_auto.tex
\newcommand{\typesFour}{222}
\newcommand{\typesFive}{616{,}126}
\newcommand{\funcsFour}{65{,}536}
\newcommand{\funcsFive}{4{,}294{,}967{,}296}
\newcommand{\netsFive}{39.4}
\newcommand{\ruleTanh}{78.9}

\newcommand{\fitTanh}{99.99}
\newcommand{\meanTanh}{49.99}
\newcommand{\alwaysRightTanh}{245}

\newcommand{\ruleFourTanh}{86.4}
\newcommand{\meanFourTanh}{49.95}
\newcommand{\fitFourTanh}{99.99}
\newcommand{\otherTanh}{71.7}
\newcommand{\mindegTanh}{52.8}

\newcommand{\nearTanh}{71.6}
\newcommand{\nearSampleTanh}{71.7}
\newcommand{\marginStdTanh}{69.7}
\newcommand{\marginOwnTanh}{67.8}
\newcommand{\priceTanh}{78.3}
\newcommand{\priceTanhCi}{77.9 to 78.7}
\newcommand{\trainedTanh}{78.9}
\newcommand{\bestKernelTanh}{71.2}

\newcommand{\priceLeadTanhCi}{+6.6 to +7.6}
\newcommand{\priceTopTanh}{96.2}

\newcommand{\directTypesTanh}{100}

\newcommand{\directTanh}{76.1}
\newcommand{\directPriceTanh}{77.1}
\newcommand{\directAgreeTanh}{95.8}
\newcommand{\directCiTanh}{+0.44 to +1.81}
\newcommand{\ruleRelu}{85.1}

\newcommand{\fitRelu}{99.89}
\newcommand{\meanRelu}{50.00}
\newcommand{\alwaysRightRelu}{140}

\newcommand{\ruleFourRelu}{87.9}
\newcommand{\meanFourRelu}{50.02}
\newcommand{\fitFourRelu}{99.97}
\newcommand{\otherRelu}{67.6}
\newcommand{\mindegRelu}{55.5}

\newcommand{\nearRelu}{80.6}
\newcommand{\nearSampleRelu}{80.5}
\newcommand{\marginStdRelu}{85.0}
\newcommand{\marginOwnRelu}{84.2}
\newcommand{\priceRelu}{85.2}
\newcommand{\priceReluCi}{84.9 to 85.6}
\newcommand{\trainedRelu}{85.1}
\newcommand{\bestKernelRelu}{83.0}

\newcommand{\priceLeadReluAbs}{2.2}
\newcommand{\priceLeadReluCi}{+1.8 to +2.6}
\newcommand{\priceTopRelu}{99.8}

\newcommand{\directTypesRelu}{250}

\newcommand{\directRelu}{84.6}
\newcommand{\directPriceRelu}{85.4}
\newcommand{\directAgreeRelu}{97.1}
\newcommand{\directCiRelu}{+0.45 to +1.19}
\newcommand{\actsAgree}{70.9}
\newcommand{\levsortedOne}{0}
\newcommand{\levsortedTwo}{100}
\newcommand{\levsortedThree}{0}
\newcommand{\levsortedFour}{0}
\newcommand{\levtanhBOne}{0}
\newcommand{\levtanhBTwo}{50}
\newcommand{\levtanhBThree}{50}
\newcommand{\levtanhBFour}{0}
\newcommand{\levpairTOne}{6}
\newcommand{\levpairTTwo}{84}
\newcommand{\levpairTThree}{6}
\newcommand{\levpairTFour}{2}
\newcommand{\levreluAOne}{25}
\newcommand{\levreluATwo}{0}
\newcommand{\levreluAThree}{75}
\newcommand{\levreluAFour}{0}
\newcommand{\levreluBOne}{0}
\newcommand{\levreluBTwo}{25}
\newcommand{\levreluBThree}{50}
\newcommand{\levreluBFour}{25}
\newcommand{\levparityOne}{0}
\newcommand{\levparityTwo}{0}
\newcommand{\levparityThree}{0}
\newcommand{\levparityFour}{100}
\newcommand{\pTanhsorted}{19.51}

\newcommand{\pTanhtanhB}{19.51}

\newcommand{\pTanhpairT}{18.71}

\newcommand{\pTanhreluA}{12.97}

\newcommand{\pTanhreluB}{14.19}

\newcommand{\pTanhparity}{19.58}

\newcommand{\aTanhlooSsorted}{0.9}
\newcommand{\aTanhlooStanhB}{1.2}
\newcommand{\aTanhlooSpairT}{20.8}
\newcommand{\aTanhlooSreluA}{73.0}
\newcommand{\aTanhlooSreluB}{47.2}
\newcommand{\aTanhlooSparity}{37.1}
\newcommand{\belowTanhS}{5}
\newcommand{\belowHalfShareTanhS}{51.6}
\newcommand{\aTanhlooMsorted}{0.9}
\newcommand{\aTanhlooMtanhB}{0.8}
\newcommand{\aTanhlooMpairT}{29.6}
\newcommand{\aTanhlooMreluA}{68.9}
\newcommand{\aTanhlooMreluB}{22.5}
\newcommand{\aTanhlooMparity}{8.2}

\newcommand{\aTanhlooLsorted}{6.9}
\newcommand{\aTanhlooLtanhB}{1.6}
\newcommand{\aTanhlooLpairT}{35.0}
\newcommand{\aTanhlooLreluA}{69.1}
\newcommand{\aTanhlooLreluB}{16.2}
\newcommand{\aTanhlooLparity}{0.0}

\newcommand{\aTanhpairSsorted}{6.6}
\newcommand{\aTanhpairStanhB}{7.5}
\newcommand{\aTanhpairSpairT}{19.6}
\newcommand{\aTanhpairSreluA}{72.8}
\newcommand{\aTanhpairSreluB}{46.1}
\newcommand{\aTanhpairSparity}{38.4}

\newcommand{\pRelusorted}{9.80}

\newcommand{\pRelutanhB}{16.00}

\newcommand{\pRelupairT}{10.86}

\newcommand{\pRelureluA}{21.92}

\newcommand{\pRelureluB}{22.07}

\newcommand{\pReluparity}{16.00}

\newcommand{\aRelulooSsorted}{74.3}
\newcommand{\aRelulooStanhB}{45.8}
\newcommand{\aRelulooSpairT}{47.1}
\newcommand{\aRelulooSreluA}{3.0}
\newcommand{\aRelulooSreluB}{5.5}
\newcommand{\aRelulooSparity}{8.0}
\newcommand{\belowReluS}{7}
\newcommand{\belowHalfShareReluS}{51.9}
\newcommand{\aRelulooMsorted}{92.2}
\newcommand{\aRelulooMtanhB}{49.8}
\newcommand{\aRelulooMpairT}{51.1}
\newcommand{\aRelulooMreluA}{0.2}
\newcommand{\aRelulooMreluB}{0.0}
\newcommand{\aRelulooMparity}{5.9}

\newcommand{\aRelulooLsorted}{98.1}
\newcommand{\aRelulooLtanhB}{50.0}
\newcommand{\aRelulooLpairT}{59.7}
\newcommand{\aRelulooLreluA}{0.0}
\newcommand{\aRelulooLreluB}{0.3}
\newcommand{\aRelulooLparity}{0.0}

\newcommand{\aRelupairSsorted}{61.5}
\newcommand{\aRelupairStanhB}{44.5}
\newcommand{\aRelupairSpairT}{47.9}
\newcommand{\aRelupairSreluA}{18.4}
\newcommand{\aRelupairSreluB}{15.7}
\newcommand{\aRelupairSparity}{15.4}

\newcommand{\spearTanh}{0.988}
\newcommand{\priceFourTanh}{85.2}
\newcommand{\levRtwoTanh}{58}

\newcommand{\levCoefTanhTwo}{1.33}
\newcommand{\levCoefTanhThree}{1.31}
\newcommand{\levCoefTanhFour}{1.31}
\newcommand{\spearRelu}{0.994}
\newcommand{\priceFourRelu}{87.6}
\newcommand{\levRtwoRelu}{79}

\newcommand{\levCoefReluTwo}{0.82}
\newcommand{\levCoefReluThree}{2.02}
\newcommand{\levCoefReluFour}{1.60}
\newcommand{\ratioFour}{0.83}
\newcommand{\ratioFive}{0.82}
\newcommand{\wPriceTanhS}{78.2}
\newcommand{\wKernTanhS}{67.8}
\newcommand{\wLeadTanhS}{+10.4}
\newcommand{\wLeadCiTanhS}{+10.1 to +10.8}
\newcommand{\wCeilTanhS}{83.9}

\newcommand{\wVTanhS}{0.225}
\newcommand{\wOldTanhS}{65.7}
\newcommand{\wStdTanhS}{69.5}
\newcommand{\wRbfTanhS}{71.3}
\newcommand{\wPriceTanhM}{82.0}
\newcommand{\wKernTanhM}{73.2}
\newcommand{\wLeadTanhM}{+8.7}
\newcommand{\wLeadCiTanhM}{+8.4 to +9.1}
\newcommand{\wCeilTanhM}{89.8}

\newcommand{\wVTanhM}{0.300}
\newcommand{\wOldTanhM}{71.4}
\newcommand{\wStdTanhM}{74.4}
\newcommand{\wRbfTanhM}{77.6}
\newcommand{\wPriceTanhL}{80.7}
\newcommand{\wKernTanhL}{79.7}
\newcommand{\wLeadTanhL}{+1.0}
\newcommand{\wLeadCiTanhL}{+0.6 to +1.5}
\newcommand{\wCeilTanhL}{92.6}

\newcommand{\wVTanhL}{0.500}
\newcommand{\wOldTanhL}{78.1}
\newcommand{\wStdTanhL}{76.7}
\newcommand{\wRbfTanhL}{83.8}
\newcommand{\dTwoTanh}{$-$10.3 to $-$9.6}
\newcommand{\dThreeTanh}{$-$9.8 to $-$9.0}
\newcommand{\tShortPriceTanh}{80.9}
\newcommand{\tShortKernTanh}{79.9}
\newcommand{\tShortLeadTanh}{+1.0}
\newcommand{\tShortLeadCiTanh}{+0.2 to +1.7}
\newcommand{\tShortCeilTanh}{92.8}
\newcommand{\tLongPriceTanh}{83.0}
\newcommand{\tLongKernTanh}{77.3}
\newcommand{\tLongLeadTanh}{+5.7}
\newcommand{\tLongLeadCiTanh}{+4.9 to +6.4}
\newcommand{\tLongCeilTanh}{93.3}
\newcommand{\tChangeTanh}{+4.7}
\newcommand{\tChangeCiTanh}{+4.4 to +5.0}
\newcommand{\tFlipTanh}{3.3}
\newcommand{\wPriceReluS}{85.3}
\newcommand{\wKernReluS}{84.1}
\newcommand{\wLeadReluS}{+1.2}
\newcommand{\wLeadCiReluS}{+1.0 to +1.5}
\newcommand{\wCeilReluS}{88.4}

\newcommand{\wVReluS}{0.400}
\newcommand{\wOldReluS}{82.1}
\newcommand{\wStdReluS}{85.0}
\newcommand{\wRbfReluS}{80.0}
\newcommand{\wPriceReluM}{88.3}
\newcommand{\wKernReluM}{87.0}
\newcommand{\wLeadReluM}{+1.3}
\newcommand{\wLeadCiReluM}{+1.0 to +1.6}
\newcommand{\wCeilReluM}{93.4}

\newcommand{\wVReluM}{0.450}
\newcommand{\wOldReluM}{85.1}
\newcommand{\wStdReluM}{88.2}
\newcommand{\wRbfReluM}{82.5}
\newcommand{\wPriceReluL}{87.7}
\newcommand{\wKernReluL}{89.4}
\newcommand{\wLeadReluL}{$-$1.7}
\newcommand{\wLeadCiReluL}{$-$2.0 to $-$1.3}
\newcommand{\wCeilReluL}{95.2}

\newcommand{\wVReluL}{0.550}
\newcommand{\wOldReluL}{87.7}
\newcommand{\wStdReluL}{89.6}
\newcommand{\wRbfReluL}{85.1}
\newcommand{\dTwoRelu}{$-$3.4 to $-$2.9}
\newcommand{\dThreeRelu}{$-$3.2 to $-$2.6}
\newcommand{\tShortPriceRelu}{87.6}
\newcommand{\tShortKernRelu}{89.4}
\newcommand{\tShortLeadRelu}{$-$1.8}
\newcommand{\tShortLeadCiRelu}{$-$2.4 to $-$1.2}
\newcommand{\tShortCeilRelu}{95.2}
\newcommand{\tLongPriceRelu}{88.1}
\newcommand{\tLongKernRelu}{88.4}
\newcommand{\tLongLeadRelu}{$-$0.3}
\newcommand{\tLongLeadCiRelu}{$-$0.9 to +0.4}
\newcommand{\tLongCeilRelu}{94.9}
\newcommand{\tChangeRelu}{+1.5}
\newcommand{\tChangeCiRelu}{+1.3 to +1.7}
\newcommand{\tFlipRelu}{1.8}
\newcommand{\gapCeilTanh}{11.9}
\newcommand{\gapCeilRelu}{5.8}

\newcommand{\mixOutcome}{Holds (all 8 intervals above zero)}
\newcommand{\nPriceTanhS}{77.9}
\newcommand{\nKernTanhS}{68.1}
\newcommand{\nMixTanhS}{78.5}
\newcommand{\nVsPriceTanhS}{+0.4 to +1.0}
\newcommand{\nVsKernTanhS}{+9.8 to +11.1}

\newcommand{\nPriceTanhM}{81.9}
\newcommand{\nKernTanhM}{73.6}
\newcommand{\nMixTanhM}{84.9}
\newcommand{\nVsPriceTanhM}{+2.5 to +3.5}
\newcommand{\nVsKernTanhM}{+10.7 to +12.1}

\newcommand{\nPriceTanhL}{80.7}
\newcommand{\nKernTanhL}{80.5}
\newcommand{\nMixTanhL}{88.6}
\newcommand{\nVsPriceTanhL}{+7.3 to +8.6}
\newcommand{\nVsKernTanhL}{+7.5 to +8.8}

\newcommand{\nPriceReluS}{85.2}
\newcommand{\nKernReluS}{83.9}
\newcommand{\nMixReluS}{87.4}
\newcommand{\nVsPriceReluS}{+1.8 to +2.5}
\newcommand{\nVsKernReluS}{+3.0 to +3.8}

\newcommand{\nPriceReluM}{87.9}
\newcommand{\nKernReluM}{87.0}
\newcommand{\nMixReluM}{91.3}
\newcommand{\nVsPriceReluM}{+2.9 to +3.8}
\newcommand{\nVsKernReluM}{+3.8 to +4.9}

\newcommand{\nPriceReluL}{87.2}
\newcommand{\nKernReluL}{89.2}
\newcommand{\nMixReluL}{92.5}
\newcommand{\nVsPriceReluL}{+4.7 to +5.9}
\newcommand{\nVsKernReluL}{+2.7 to +3.9}

\newcommand{\nCeilTanhS}{83.6}
\newcommand{\nCeilTanhM}{89.0}
\newcommand{\nCeilTanhL}{93.2}
\newcommand{\nCeilReluS}{88.3}
\newcommand{\nCeilReluM}{93.3}
\newcommand{\nCeilReluL}{95.4}
\newcommand{\mixGapTanh}{4.6}
\newcommand{\mixGapRelu}{2.9}

\newcommand{\spreadTanh}{3.75}
\newcommand{\spreadRelu}{3.47}
\newcommand{\spreadCoin}{2.83}
\newcommand{\spreadCorr}{0.54}

\newcommand{\sameTanhL}{67}
\newcommand{\sameRightTanhL}{95}
\newcommand{\diffPriceTanhL}{52}

\newcommand{\sameReluL}{82}
\newcommand{\sameRightReluL}{97}
\newcommand{\diffPriceReluL}{45}

\newcommand{\typesSeenRate}{216}
\newcommand{\constantMaj}{18{,}625}
\newcommand{\sortedRate}{4}
\newcommand{\eSevenRate}{6}
\newcommand{\vLongTanh}{0.375}
\newcommand{\vLongRelu}{0.500}
\newcommand{\vShortTanh}{0.500}
\newcommand{\vChangeTanh}{$-$0.125 to $-$0.050}
\newcommand{\vShortRelu}{0.550}
\newcommand{\vChangeRelu}{$-$0.125 to 0}

\newcommand{\wRbfWideTanhL}{64.8}

\newcommand{\realTanhOneMaj}{3.8}
\newcommand{\shufTanhOneMaj}{5.6}
\newcommand{\rarerTanhOneMaj}{11 of 32}
\newcommand{\pvTanhOneMaj}{0.33}
\newcommand{\accTanhOneMaj}{85.7}
\newcommand{\realTanhOneRate}{8.6}
\newcommand{\shufTanhOneRate}{56.8}
\newcommand{\rarerTanhOneRate}{32 of 32}
\newcommand{\pvTanhOneRate}{$2\times10^{-9}$}
\newcommand{\accTanhOneRate}{74.1}
\newcommand{\realTanhPairMaj}{16.1}
\newcommand{\shufTanhPairMaj}{53.1}
\newcommand{\rarerTanhPairMaj}{16 of 18}
\newcommand{\pvTanhPairMaj}{$1\times10^{-4}$}

\newcommand{\realTanhPairRate}{9.6}
\newcommand{\shufTanhPairRate}{56.1}
\newcommand{\rarerTanhPairRate}{32 of 32}
\newcommand{\pvTanhPairRate}{$2\times10^{-9}$}

\newcommand{\realReluOneMaj}{3.7}
\newcommand{\shufReluOneMaj}{4.9}
\newcommand{\rarerReluOneMaj}{7 of 32}
\newcommand{\pvReluOneMaj}{0.33}
\newcommand{\accReluOneMaj}{85.8}
\newcommand{\realReluOneRate}{8.9}
\newcommand{\shufReluOneRate}{56.7}
\newcommand{\rarerReluOneRate}{32 of 32}
\newcommand{\pvReluOneRate}{$2\times10^{-9}$}
\newcommand{\accReluOneRate}{73.6}
\newcommand{\realReluPairMaj}{18.0}
\newcommand{\shufReluPairMaj}{58.1}
\newcommand{\rarerReluPairMaj}{15 of 18}
\newcommand{\pvReluPairMaj}{$3\times10^{-4}$}

\newcommand{\realReluPairRate}{10.6}
\newcommand{\shufReluPairRate}{51.2}
\newcommand{\rarerReluPairRate}{32 of 32}
\newcommand{\pvReluPairRate}{$2\times10^{-9}$}

\newcommand{\realSets}{32}
\newcommand{\realTables}{50{,}883}
\newcommand{\cltreeMean}{50.1}
\newcommand{\cltreeWrong}{1}
\newcommand{\cltreeRight}{10}
\newcommand{\cltreeSorted}{23.7}
\newcommand{\clforestMean}{50.0}
\newcommand{\clforestWrong}{2}
\newcommand{\clforestRight}{3}
\newcommand{\clforestSorted}{23.8}
\newcommand{\clboostingMean}{50.0}
\newcommand{\clboostingWrong}{4}
\newcommand{\clboostingRight}{18}
\newcommand{\clboostingSorted}{0.0}
\newcommand{\clOnennMean}{50.4}
\newcommand{\clOnennWrong}{1}
\newcommand{\clOnennRight}{1}
\newcommand{\clOnennSorted}{50.8}
\newcommand{\clThreennMean}{50.1}
\newcommand{\clThreennWrong}{2}
\newcommand{\clThreennRight}{2}
\newcommand{\clThreennSorted}{51.3}
\newcommand{\clsvmrbfCOneZeroZeroZeroMean}{50.0}
\newcommand{\clsvmrbfCOneZeroZeroZeroWrong}{2}
\newcommand{\clsvmrbfCOneZeroZeroZeroRight}{7}
\newcommand{\clsvmrbfCOneZeroZeroZeroSorted}{100.0}
\newcommand{\clsvmrbfCOneMean}{50.0}
\newcommand{\clsvmrbfCOneWrong}{10}
\newcommand{\clsvmrbfCOneRight}{2}
\newcommand{\clsvmrbfCOneSorted}{0.0}
\newcommand{\clsvmlinearMean}{50.0}
\newcommand{\clsvmlinearWrong}{8}
\newcommand{\clsvmlinearRight}{8}
\newcommand{\clsvmlinearSorted}{0.0}
\newcommand{\clsvmpolyTwoMean}{50.0}
\newcommand{\clsvmpolyTwoWrong}{2}
\newcommand{\clsvmpolyTwoRight}{20}
\newcommand{\clsvmpolyTwoSorted}{100.0}
\newcommand{\cllogisticMean}{50.0}
\newcommand{\cllogisticWrong}{15}
\newcommand{\cllogisticRight}{4}
\newcommand{\cllogisticSorted}{0.0}
\newcommand{\clnaivebayesMean}{50.0}
\newcommand{\clnaivebayesWrong}{12}
\newcommand{\clnaivebayesRight}{3}
\newcommand{\clnaivebayesSorted}{0.0}
\newcommand{\accTanhFourTab}{221}
\newcommand{\accTanhFourOk}{214}
\newcommand{\accTanhFourMed}{0.03}
\newcommand{\accTanhFourNinety}{0.08}
\newcommand{\accTanhFourMax}{0.33}
\newcommand{\accTanhFiveTab}{200}
\newcommand{\accTanhFiveOk}{189}
\newcommand{\accTanhFiveMed}{0.09}
\newcommand{\accTanhFiveNinety}{0.26}
\newcommand{\accTanhFiveMax}{0.48}
\newcommand{\accReluFourTab}{221}
\newcommand{\accReluFourOk}{202}
\newcommand{\accReluFourMed}{0.03}
\newcommand{\accReluFourNinety}{0.09}
\newcommand{\accReluFourMax}{0.26}
\newcommand{\accReluFiveTab}{300}
\newcommand{\accReluFiveOk}{300}
\newcommand{\accReluFiveMed}{0.11}
\newcommand{\accReluFiveNinety}{0.21}
\newcommand{\accReluFiveMax}{0.72}

\newcommand{\realparityCost}{25.65}

\newcommand{\wVoteTanhS}{71.8}

\newcommand{\nVoteMixTanhS}{79.0}
\newcommand{\nStdMixTanhS}{79.4}
\newcommand{\nVoteDiffTanhS}{$-$0.7 to $-$0.3}
\newcommand{\kappaTanhS}{0.670}
\newcommand{\nVoteVTanhS}{0.225}
\newcommand{\wVoteTanhM}{78.2}

\newcommand{\nVoteMixTanhM}{85.8}
\newcommand{\nStdMixTanhM}{85.7}
\newcommand{\nVoteDiffTanhM}{$-$1.1 to $-$0.6}
\newcommand{\kappaTanhM}{0.610}

\newcommand{\wVoteTanhL}{84.3}

\newcommand{\nVoteMixTanhL}{89.2}
\newcommand{\nStdMixTanhL}{87.1}
\newcommand{\nVoteDiffTanhL}{$-$1.0 to $-$0.3}
\newcommand{\kappaTanhL}{0.582}
\newcommand{\nVoteVTanhL}{0.475}
\newcommand{\voteBehindTanh}{6.6}
\newcommand{\voteShortTanh}{84.6}
\newcommand{\voteLongTanh}{82.0}
\newcommand{\switchBetterTanh}{64}
\newcommand{\switchHalfTanh}{22}
\newcommand{\switchOwnTanh}{38}
\newcommand{\switchOtherTanh}{42}
\newcommand{\tiesTanh}{9}
\newcommand{\unsettledTanh}{6.4}
\newcommand{\shufAccTanhOneMaj}{88.3}

\newcommand{\tiesRealTanh}{15}
\newcommand{\byPriceTanhsorted}{0}
\newcommand{\byKernTanhsorted}{16}
\newcommand{\byPriceTanhtanhB}{0}
\newcommand{\byKernTanhtanhB}{8}
\newcommand{\byPriceTanhreluA}{16}
\newcommand{\byKernTanhreluA}{12}
\newcommand{\byPriceTanhreluB}{16}
\newcommand{\byKernTanhreluB}{4}
\newcommand{\byPriceTanhparity}{0}
\newcommand{\byKernTanhparity}{0}
\newcommand{\wVoteReluS}{80.5}

\newcommand{\nVoteMixReluS}{86.7}
\newcommand{\nStdMixReluS}{87.2}
\newcommand{\nVoteDiffReluS}{+0.5 to +0.9}
\newcommand{\kappaReluS}{1.457}

\newcommand{\wVoteReluM}{83.0}

\newcommand{\nVoteMixReluM}{90.3}
\newcommand{\nStdMixReluM}{91.1}
\newcommand{\nVoteDiffReluM}{+0.8 to +1.3}
\newcommand{\kappaReluM}{1.202}

\newcommand{\wVoteReluL}{85.5}

\newcommand{\nVoteMixReluL}{91.3}
\newcommand{\nStdMixReluL}{91.3}
\newcommand{\nVoteDiffReluL}{+0.9 to +1.6}
\newcommand{\kappaReluL}{1.073}

\newcommand{\voteBehindRelu}{4.7}
\newcommand{\voteShortRelu}{85.5}
\newcommand{\voteLongRelu}{84.5}
\newcommand{\switchBetterRelu}{59}
\newcommand{\switchHalfRelu}{23}
\newcommand{\switchOwnRelu}{38}
\newcommand{\switchOtherRelu}{41}
\newcommand{\tiesRelu}{5}
\newcommand{\unsettledRelu}{2.2}

\newcommand{\tiesRealRelu}{19}
\newcommand{\byPriceRelusorted}{16}
\newcommand{\byKernRelusorted}{16}
\newcommand{\byPriceRelutanhB}{8}
\newcommand{\byKernRelutanhB}{8}
\newcommand{\byPriceRelureluA}{0}
\newcommand{\byKernRelureluA}{0}
\newcommand{\byPriceRelureluB}{0}
\newcommand{\byKernRelureluB}{4}
\newcommand{\byPriceReluparity}{16}
\newcommand{\byKernReluparity}{0}

\newcommand{\levRealOne}{57}
\newcommand{\levRealThree}{12}

\newcommand{\levAllOne}{25}
\newcommand{\unsettledTables}{37}
\newcommand{\solvedTables}{905}
\newcommand{\checkedTables}{942}
\newcommand{\dOneTanhBelow}{5}
\newcommand{\dOneTanhLowest}{0.9}
\newcommand{\dOneTanhRepair}{22}
\newcommand{\dOneTanhsorted}{0.9}

\newcommand{\dOneTanhreluA}{73.0}

\newcommand{\dOneTanhparity}{37.1}
\newcommand{\dPairTanhBelow}{3}
\newcommand{\dPairTanhLowest}{6.6}
\newcommand{\dPairTanhRepair}{24}
\newcommand{\dPairTanhsorted}{6.6}

\newcommand{\dPairTanhreluA}{72.8}

\newcommand{\dPairTanhparity}{38.4}
\newcommand{\dHalfTanhBelow}{0}
\newcommand{\dHalfTanhLowest}{30.5}
\newcommand{\dHalfTanhRepair}{7}
\newcommand{\dHalfTanhsorted}{36.3}

\newcommand{\dHalfTanhreluA}{41.6}

\newcommand{\dHalfTanhparity}{32.0}
\newcommand{\dHalfWideTanhsorted}{39.3}
\newcommand{\dHalfWideTanhreluA}{39.5}
\newcommand{\rhoFourTanh}{$-$0.90}
\newcommand{\rhoHalfTanh}{$-$0.78}
\newcommand{\rhoFiveTanhS}{$-$0.91}

\newcommand{\rhoFiveTanhL}{$-$0.88}
\newcommand{\rhoLikeTanhL}{0.78}
\newcommand{\dOneReluBelow}{7}
\newcommand{\dOneReluLowest}{3.0}
\newcommand{\dOneReluRepair}{23}
\newcommand{\dOneRelusorted}{74.3}

\newcommand{\dOneRelureluA}{3.0}

\newcommand{\dOneReluparity}{8.0}
\newcommand{\dPairReluBelow}{3}
\newcommand{\dPairReluLowest}{15.4}
\newcommand{\dPairReluRepair}{18}
\newcommand{\dPairRelusorted}{61.5}

\newcommand{\dPairRelureluA}{18.4}

\newcommand{\dPairReluparity}{15.4}
\newcommand{\dHalfReluBelow}{0}
\newcommand{\dHalfReluLowest}{27.4}
\newcommand{\dHalfReluRepair}{11}
\newcommand{\dHalfRelusorted}{43.8}

\newcommand{\dHalfRelureluA}{35.1}

\newcommand{\dHalfReluparity}{27.4}
\newcommand{\dHalfWideRelusorted}{48.4}
\newcommand{\dHalfWideRelureluA}{33.8}
\newcommand{\rhoFourRelu}{$-$0.93}
\newcommand{\rhoHalfRelu}{$-$0.81}
\newcommand{\rhoFiveReluS}{$-$0.93}

\newcommand{\rhoFiveReluL}{$-$0.88}
\newcommand{\rhoLikeReluL}{0.83}
\newcommand{\dOneDiffer}{36}

\newcommand{\dPairDiffer}{25}

\newcommand{\dHalfDiffer}{0}
\newcommand{\dHalfLargest}{17.5}
\newcommand{\rhoFiveMin}{$-$0.88}
\newcommand{\rhoFiveMax}{$-$0.93}
\newcommand{\friedmanP}{6\times10^{-9}}
\newcommand{\nemenyiPairs}{9}
\newcommand{\activationWilcoxon}{0.04}
\newcommand{\activationDiffCi}{$-$1.6 to +1.5}
\newcommand{\splitCeilTanhS}{79.9}

\newcommand{\splitCeilTanhL}{91.3}
\newcommand{\splitCeilReluS}{86.0}

\newcommand{\splitCeilReluL}{94.4}
\newcommand{\qPriceTanhS}{85.2}
\newcommand{\qKernTanhS}{70.9}
\newcommand{\qVoteTanhS}{70.4}
\newcommand{\qLeadTanhS}{+12.6 to +16.1}
\newcommand{\qPriceTanhM}{83.3}
\newcommand{\qKernTanhM}{76.3}
\newcommand{\qVoteTanhM}{75.7}
\newcommand{\qLeadTanhM}{+5.0 to +9.0}
\newcommand{\qPriceTanhL}{78.2}
\newcommand{\qKernTanhL}{83.1}
\newcommand{\qVoteTanhL}{79.8}
\newcommand{\qLeadTanhL}{$-$7.2 to $-$2.6}
\newcommand{\qSmallPriceTanh}{87.7}
\newcommand{\qSmallKernTanh}{67.4}
\newcommand{\qBigPriceTanh}{74.5}
\newcommand{\qBigKernTanh}{77.6}
\newcommand{\qSgdPriceTanh}{83.0}
\newcommand{\qSgdKernTanh}{72.9}
\newcommand{\rhoHalfLikeTanh}{0.80}
\newcommand{\rhoHeldTanh}{$-$0.70}
\newcommand{\adamRuleTanhL}{79.4}
\newcommand{\gapRhoTanh}{0.92}
\newcommand{\penaltyLowTanh}{86.3}
\newcommand{\penaltyHighTanh}{85.4}
\newcommand{\qPriceReluS}{87.6}
\newcommand{\qKernReluS}{86.7}
\newcommand{\qVoteReluS}{77.5}
\newcommand{\qLeadReluS}{$-$0.3 to +1.9}
\newcommand{\qPriceReluM}{88.5}
\newcommand{\qKernReluM}{90.9}
\newcommand{\qVoteReluM}{79.0}
\newcommand{\qLeadReluM}{$-$3.7 to $-$1.3}
\newcommand{\qPriceReluL}{86.9}
\newcommand{\qKernReluL}{93.7}
\newcommand{\qVoteReluL}{80.3}
\newcommand{\qLeadReluL}{$-$8.1 to $-$5.5}
\newcommand{\qSmallPriceRelu}{89.1}
\newcommand{\qSmallKernRelu}{85.2}
\newcommand{\qBigPriceRelu}{80.6}
\newcommand{\qBigKernRelu}{83.9}
\newcommand{\qSgdPriceRelu}{86.4}
\newcommand{\qSgdKernRelu}{84.8}
\newcommand{\rhoHalfLikeRelu}{0.90}
\newcommand{\rhoHeldRelu}{$-$0.81}
\newcommand{\adamRuleReluL}{84.8}

\newcommand{\penaltyLowRelu}{88.7}
\newcommand{\penaltyHighRelu}{87.8}

\newcommand{\corrOne}{0.68}
\newcommand{\corrHalf}{0.96}
\newcommand{\squareFit}{88}

\newcommand{\rhoFourWideTanh}{$-$0.81}
\newcommand{\rhoFourWideLikeTanh}{0.79}
\newcommand{\gapRhoFiveTanh}{0.65}
\newcommand{\rhoHalfWideTanh}{$-$0.72}
\newcommand{\rhoHalfLikeWideTanh}{0.85}
\newcommand{\checkPriceTanh}{80.6}
\newcommand{\checkKernTanh}{78.0}

\newcommand{\rhoFourWideRelu}{$-$0.86}
\newcommand{\rhoFourWideLikeRelu}{0.85}
\newcommand{\gapRhoFiveRelu}{0.75}
\newcommand{\rhoHalfWideRelu}{$-$0.80}
\newcommand{\rhoHalfLikeWideRelu}{0.92}

\newcommand{\levelsAccuracy}{0.58}
\newcommand{\otherActLow}{77}
\newcommand{\otherActHigh}{88}
\newcommand{\claimThreeP}{1.1\times10^{-4}}
\newcommand{\cpFourTanhS}{85.7}
\newcommand{\ckFourTanhS}{82.7}
\newcommand{\opFourTanhS}{84.4}
\newcommand{\okFourTanhS}{51.4}
\newcommand{\cpFourTanhL}{78.0}
\newcommand{\ckFourTanhL}{97.7}
\newcommand{\opFourTanhL}{78.4}
\newcommand{\okFourTanhL}{58.9}
\newcommand{\cpFiveTanhS}{84.2}
\newcommand{\ckFiveTanhS}{86.1}
\newcommand{\opFiveTanhS}{74.7}
\newcommand{\okFiveTanhS}{56.8}
\newcommand{\cpFiveTanhL}{85.2}
\newcommand{\ckFiveTanhL}{98.6}
\newcommand{\opFiveTanhL}{78.0}
\newcommand{\okFiveTanhL}{68.3}
\newcommand{\pooledTanh}{12.9}
\newcommand{\wideTanhFour}{3}
\newcommand{\likeFourTanhS}{0.50}
\newcommand{\likeFiveTanhS}{0.61}
\newcommand{\cpFourReluS}{91.8}
\newcommand{\ckFourReluS}{94.2}
\newcommand{\opFourReluS}{80.6}
\newcommand{\okFourReluS}{74.4}
\newcommand{\cpFourReluL}{90.5}
\newcommand{\ckFourReluL}{98.7}
\newcommand{\opFourReluL}{80.9}
\newcommand{\okFourReluL}{85.3}
\newcommand{\cpFiveReluS}{94.1}
\newcommand{\ckFiveReluS}{96.0}
\newcommand{\opFiveReluS}{79.9}
\newcommand{\okFiveReluS}{76.9}
\newcommand{\cpFiveReluL}{94.5}
\newcommand{\ckFiveReluL}{99.1}
\newcommand{\opFiveReluL}{83.7}
\newcommand{\okFiveReluL}{83.6}
\newcommand{\pooledRelu}{12.2}
\newcommand{\wideReluFour}{14}
\newcommand{\likeFourReluS}{0.77}
\newcommand{\likeFiveReluS}{0.83}
\newcommand{\clearFour}{62.5}
\newcommand{\clearFive}{37.5}
\newcommand{\swapLead}{$-$0.1 to +0.7}
\newcommand{\swapPoint}{0.3}
\newcommand{\actCorrS}{0.69}
\newcommand{\actCorrL}{0.77}
\newcommand{\actLargestS}{34}
\newcommand{\actBothS}{74}
\newcommand{\fitCensusTanh}{75.0}
\newcommand{\fitSampleTanh}{74.7}
\newcommand{\fitLeadTanh}{3.6}
\newcommand{\fitLeadCiTanh}{+3.1 to +4.1}

\newcommand{\wFitTanhS}{74.8}
\newcommand{\nDistTanhS}{75.5}
\newcommand{\nDistCiTanhS}{+1.6 to +3.1}
\newcommand{\nFitMixTanhS}{79.9}
\newcommand{\qFitTanhS}{78.9}
\newcommand{\wFitTanhM}{78.2}
\newcommand{\nDistTanhM}{80.7}
\newcommand{\nDistCiTanhM}{+0.4 to +2.1}
\newcommand{\nFitMixTanhM}{84.8}
\newcommand{\qFitTanhM}{83.4}
\newcommand{\wFitTanhL}{78.2}
\newcommand{\nDistTanhL}{85.6}
\newcommand{\nDistCiTanhL}{$-$5.8 to $-$4.0}
\newcommand{\nFitMixTanhL}{83.9}
\newcommand{\qFitTanhL}{84.9}
\newcommand{\fitCensusRelu}{82.8}
\newcommand{\fitSampleRelu}{82.6}
\newcommand{\fitLeadRelu}{2.6}
\newcommand{\fitLeadCiRelu}{+2.2 to +3.0}

\newcommand{\wFitReluS}{82.6}
\newcommand{\nDistReluS}{83.8}
\newcommand{\nDistCiReluS}{+0.8 to +2.0}
\newcommand{\nFitMixReluS}{86.7}
\newcommand{\qFitReluS}{81.1}
\newcommand{\wFitReluM}{85.6}
\newcommand{\nDistReluM}{87.2}
\newcommand{\nDistCiReluM}{+0.0 to +1.4}
\newcommand{\nFitMixReluM}{90.5}
\newcommand{\qFitReluM}{84.5}
\newcommand{\wFitReluL}{86.7}
\newcommand{\nDistReluL}{88.9}
\newcommand{\nDistCiReluL}{$-$2.4 to $-$0.9}
\newcommand{\nFitMixReluL}{90.6}
\newcommand{\qFitReluL}{86.5}
\newcommand{\voteOverPrice}{3.6}
\newcommand{\voteOverPriceCi}{+3.2 to +4.0}
\newcommand{\voteOverKern}{4.6}
\newcommand{\voteOverKernCi}{+4.4 to +4.9}
\newcommand{\fitTies}{10}
\newcommand{\fitWrongRelu}{68.5}
\newcommand{\fitWrongTanh}{66.5}

%% file: table_types.tex
\begin{longtable}{|c|r|*{5}{r|}*{2}{r|}*{18}{r|}}
\caption{All 222 types of four-input functions, by code. ``Size'' is the number of functions of the type. Level 0 is the constant term, and the five weights add up to 100\% before rounding. The accuracies are for networks with one hidden layer after 1{,}000 steps, with one row, one row of each class or half of the rows hidden and 16, 64 or 256 units. ``n/a'' marks types with fewer than two rows of one class, for which one row of each class cannot be hidden.}\label{tab:types}\\
\hline
 & & \multicolumn{5}{c|}{\textbf{Weight of level (\%)}} & \multicolumn{2}{c|}{\textbf{Price}} & \multicolumn{9}{c|}{\textbf{tanh: hidden rows right (\%), by width}} & \multicolumn{9}{c|}{\textbf{ReLU: hidden rows right (\%), by width}} \\ \cline{3-27}
 & & & & & & & & & \multicolumn{3}{c|}{\textbf{One row}} & \multicolumn{3}{c|}{\textbf{One of each class}} & \multicolumn{3}{c|}{\textbf{Half of the rows}} & \multicolumn{3}{c|}{\textbf{One row}} & \multicolumn{3}{c|}{\textbf{One of each class}} & \multicolumn{3}{c|}{\textbf{Half of the rows}} \\ \cline{10-27}
\textbf{Code} & \textbf{Size} & \textbf{0} & \textbf{1} & \textbf{2} & \textbf{3} & \textbf{4} & \textbf{tanh} & \textbf{ReLU} & \textbf{16} & \textbf{64} & \textbf{256} & \textbf{16} & \textbf{64} & \textbf{256} & \textbf{16} & \textbf{64} & \textbf{256} & \textbf{16} & \textbf{64} & \textbf{256} & \textbf{16} & \textbf{64} & \textbf{256} & \textbf{16} & \textbf{64} & \textbf{256} \\ \hline
\endfirsthead
\multicolumn{27}{l}{\textbf{Table \thetable} (continued)}\\
\hline
 & & \multicolumn{5}{c|}{\textbf{Weight of level (\%)}} & \multicolumn{2}{c|}{\textbf{Price}} & \multicolumn{9}{c|}{\textbf{tanh: hidden rows right (\%), by width}} & \multicolumn{9}{c|}{\textbf{ReLU: hidden rows right (\%), by width}} \\ \cline{3-27}
 & & & & & & & & & \multicolumn{3}{c|}{\textbf{One row}} & \multicolumn{3}{c|}{\textbf{One of each class}} & \multicolumn{3}{c|}{\textbf{Half of the rows}} & \multicolumn{3}{c|}{\textbf{One row}} & \multicolumn{3}{c|}{\textbf{One of each class}} & \multicolumn{3}{c|}{\textbf{Half of the rows}} \\ \cline{10-27}
\textbf{Code} & \textbf{Size} & \textbf{0} & \textbf{1} & \textbf{2} & \textbf{3} & \textbf{4} & \textbf{tanh} & \textbf{ReLU} & \textbf{16} & \textbf{64} & \textbf{256} & \textbf{16} & \textbf{64} & \textbf{256} & \textbf{16} & \textbf{64} & \textbf{256} & \textbf{16} & \textbf{64} & \textbf{256} & \textbf{16} & \textbf{64} & \textbf{256} & \textbf{16} & \textbf{64} & \textbf{256} \\ \hline
\endhead
\texttt{0000} & 2 & 100.0 & 0.0 & 0.0 & 0.0 & 0.0 & 0.00 & 0.00 & 100.0 & 100.0 & 100.0 & n/a & n/a & n/a & 99.2 & 100.0 & 100.0 & 100.0 & 100.0 & 100.0 & n/a & n/a & n/a & 100.0 & 100.0 & 100.0 \\ \hline
\texttt{0001} & 32 & 76.6 & 6.2 & 9.4 & 6.2 & 1.6 & 4.01 & 4.00 & 69.0 & 68.8 & 68.8 & n/a & n/a & n/a & 83.2 & 86.3 & 87.2 & 78.2 & 77.1 & 75.6 & n/a & n/a & n/a & 87.1 & 88.1 & 88.6 \\ \hline
\texttt{0003} & 64 & 56.2 & 18.8 & 18.8 & 6.2 & 0.0 & 3.47 & 3.46 & 100.0 & 100.0 & 100.0 & 90.9 & 91.2 & 90.0 & 81.3 & 83.8 & 84.6 & 94.9 & 95.9 & 96.2 & 76.9 & 79.3 & 79.7 & 84.5 & 85.1 & 85.8 \\ \hline
\texttt{0006} & 96 & 56.2 & 12.5 & 12.5 & 12.5 & 6.2 & 9.46 & 7.45 & 75.0 & 75.0 & 75.0 & 34.4 & 34.4 & 34.4 & 71.4 & 72.4 & 73.2 & 73.6 & 74.8 & 75.0 & 38.9 & 38.6 & 37.8 & 74.4 & 75.2 & 75.9 \\ \hline
\texttt{0007} & 192 & 39.1 & 31.2 & 21.9 & 6.2 & 1.6 & 6.34 & 5.61 & 69.5 & 73.4 & 79.4 & 63.2 & 65.1 & 68.4 & 75.0 & 77.0 & 77.5 & 75.6 & 79.8 & 81.2 & 66.8 & 68.4 & 68.8 & 77.0 & 78.3 & 78.8 \\ \hline
\texttt{000f} & 48 & 25.0 & 50.0 & 25.0 & 0.0 & 0.0 & 2.83 & 2.83 & 100.0 & 100.0 & 100.0 & 100.0 & 100.0 & 100.0 & 84.3 & 86.6 & 88.4 & 100.0 & 100.0 & 100.0 & 99.9 & 100.0 & 100.0 & 84.9 & 86.6 & 88.2 \\ \hline
\texttt{0016} & 128 & 39.1 & 18.8 & 9.4 & 18.8 & 14.1 & 11.57 & 7.95 & 69.4 & 68.1 & 60.6 & 46.1 & 43.9 & 41.1 & 61.7 & 61.5 & 61.6 & 62.1 & 58.4 & 56.2 & 40.9 & 40.3 & 40.5 & 58.9 & 58.4 & 60.3 \\ \hline
\texttt{0017} & 128 & 25.0 & 43.8 & 18.8 & 6.2 & 6.2 & 5.30 & 5.29 & 92.9 & 85.5 & 69.4 & 79.3 & 71.6 & 55.8 & 75.3 & 76.2 & 76.4 & 77.5 & 69.5 & 60.9 & 65.8 & 57.4 & 55.2 & 74.5 & 74.6 & 74.1 \\ \hline
\texttt{0018} & 64 & 56.2 & 6.2 & 18.8 & 18.8 & 0.0 & 11.98 & 7.85 & 55.2 & 65.5 & 75.0 & 31.4 & 31.2 & 31.2 & 69.7 & 71.7 & 72.6 & 73.9 & 81.2 & 85.3 & 37.8 & 37.8 & 36.9 & 73.5 & 74.4 & 75.0 \\ \hline
\texttt{0019} & 384 & 39.1 & 18.8 & 21.9 & 18.8 & 1.6 & 11.46 & 8.12 & 68.0 & 66.2 & 70.0 & 50.7 & 48.9 & 45.8 & 64.4 & 65.2 & 65.8 & 65.5 & 64.4 & 67.8 & 47.8 & 45.2 & 43.8 & 65.1 & 66.8 & 67.9 \\ \hline
\texttt{001b} & 384 & 25.0 & 37.5 & 25.0 & 12.5 & 0.0 & 9.43 & 6.92 & 69.9 & 74.0 & 75.0 & 56.1 & 60.8 & 65.3 & 69.1 & 68.9 & 69.3 & 74.8 & 75.0 & 75.0 & 62.7 & 65.1 & 65.6 & 70.6 & 72.0 & 72.4 \\ \hline
\texttt{001e} & 384 & 25.0 & 31.2 & 18.8 & 18.8 & 6.2 & 12.27 & 8.66 & 53.9 & 54.6 & 59.4 & 44.2 & 48.4 & 60.0 & 64.7 & 65.6 & 66.3 & 56.8 & 57.4 & 60.9 & 55.7 & 62.5 & 65.6 & 64.6 & 64.4 & 65.5 \\ \hline
\texttt{001f} & 384 & 14.1 & 56.2 & 21.9 & 6.2 & 1.6 & 7.76 & 6.33 & 68.9 & 69.6 & 74.4 & 71.9 & 72.3 & 73.0 & 74.6 & 73.4 & 73.0 & 72.6 & 76.1 & 79.7 & 73.3 & 75.1 & 78.1 & 74.3 & 73.2 & 72.6 \\ \hline
\texttt{003c} & 96 & 25.0 & 25.0 & 25.0 & 25.0 & 0.0 & 9.74 & 6.32 & 99.1 & 98.8 & 59.1 & 96.6 & 93.6 & 72.5 & 58.1 & 59.8 & 59.5 & 94.8 & 90.5 & 69.1 & 89.6 & 85.6 & 71.2 & 59.5 & 60.4 & 60.6 \\ \hline
\texttt{003d} & 384 & 14.1 & 43.8 & 21.9 & 18.8 & 1.6 & 10.72 & 7.73 & 67.4 & 66.0 & 69.7 & 63.9 & 65.7 & 66.4 & 60.0 & 60.1 & 60.8 & 68.5 & 69.0 & 69.1 & 68.2 & 68.4 & 68.9 & 58.6 & 58.4 & 58.1 \\ \hline
\texttt{003f} & 192 & 6.2 & 68.8 & 18.8 & 6.2 & 0.0 & 4.91 & 4.83 & 100.0 & 100.0 & 99.1 & 99.8 & 99.7 & 99.7 & 81.5 & 82.5 & 82.8 & 99.2 & 99.9 & 100.0 & 98.5 & 99.7 & 99.8 & 80.6 & 83.0 & 84.0 \\ \hline
\texttt{0069} & 32 & 25.0 & 25.0 & 0.0 & 25.0 & 25.0 & 11.72 & 14.97 & 71.2 & 55.6 & 50.0 & 61.4 & 45.2 & 37.8 & 60.2 & 59.7 & 59.0 & 49.7 & 50.0 & 50.0 & 38.9 & 37.8 & 37.5 & 56.9 & 56.6 & 56.6 \\ \hline
\texttt{006b} & 128 & 14.1 & 43.8 & 9.4 & 18.8 & 14.1 & 12.62 & 10.17 & 63.1 & 65.9 & 62.2 & 62.6 & 64.4 & 57.5 & 61.0 & 61.5 & 61.8 & 49.6 & 49.9 & 50.0 & 41.0 & 39.1 & 38.4 & 59.8 & 60.8 & 61.4 \\ \hline
\texttt{006f} & 192 & 6.2 & 62.5 & 12.5 & 12.5 & 6.2 & 10.71 & 8.00 & 75.0 & 75.0 & 75.0 & 74.8 & 75.4 & 76.1 & 62.2 & 62.4 & 63.0 & 60.9 & 57.0 & 62.2 & 68.0 & 67.6 & 71.9 & 62.2 & 63.7 & 64.6 \\ \hline
\texttt{007e} & 64 & 6.2 & 56.2 & 18.8 & 18.8 & 0.0 & 10.30 & 7.89 & 52.8 & 68.0 & 78.8 & 49.1 & 63.2 & 72.2 & 64.0 & 65.0 & 65.2 & 63.5 & 76.6 & 86.2 & 56.9 & 68.3 & 76.9 & 64.8 & 67.4 & 67.9 \\ \hline
\texttt{007f} & 128 & 1.6 & 81.2 & 9.4 & 6.2 & 1.6 & 6.93 & 6.16 & 68.9 & 71.6 & 75.3 & 69.6 & 71.8 & 72.8 & 77.4 & 78.4 & 79.0 & 74.2 & 75.0 & 75.0 & 71.4 & 72.0 & 71.9 & 76.1 & 78.0 & 78.5 \\ \hline
\texttt{00ff} & 8 & 0.0 & 100.0 & 0.0 & 0.0 & 0.0 & 2.00 & 2.83 & 100.0 & 100.0 & 100.0 & 100.0 & 100.0 & 100.0 & 93.2 & 96.5 & 98.2 & 100.0 & 100.0 & 100.0 & 100.0 & 100.0 & 100.0 & 91.3 & 94.7 & 97.0 \\ \hline
\texttt{0116} & 32 & 25.0 & 25.0 & 0.0 & 25.0 & 25.0 & 13.67 & 11.31 & 62.4 & 61.9 & 49.7 & 45.4 & 44.5 & 40.8 & 54.8 & 54.2 & 54.2 & 40.1 & 33.9 & 31.6 & 40.4 & 37.1 & 34.8 & 52.9 & 53.7 & 54.4 \\ \hline
\texttt{0117} & 32 & 14.1 & 56.2 & 9.4 & 6.2 & 14.1 & 4.01 & 4.00 & 99.9 & 100.0 & 100.0 & 100.0 & 100.0 & 100.0 & 70.7 & 68.4 & 66.8 & 95.4 & 94.4 & 92.5 & 94.8 & 91.0 & 82.8 & 67.3 & 63.5 & 61.3 \\ \hline
\texttt{0118} & 192 & 39.1 & 6.2 & 21.9 & 31.2 & 1.6 & 13.62 & 9.36 & 63.2 & 64.9 & 71.9 & 30.9 & 37.2 & 41.4 & 56.9 & 57.9 & 58.8 & 58.9 & 61.3 & 66.6 & 40.0 & 45.9 & 48.8 & 58.5 & 58.3 & 58.4 \\ \hline
\texttt{0119} & 192 & 25.0 & 25.0 & 25.0 & 25.0 & 0.0 & 11.54 & 8.01 & 70.2 & 68.6 & 68.1 & 43.0 & 39.9 & 40.6 & 57.2 & 57.6 & 57.5 & 58.8 & 57.5 & 60.6 & 36.8 & 35.5 & 39.1 & 57.4 & 57.2 & 58.2 \\ \hline
\texttt{011a} & 384 & 25.0 & 18.8 & 18.8 & 31.2 & 6.2 & 13.22 & 9.42 & 70.2 & 72.4 & 62.2 & 56.9 & 56.4 & 53.4 & 55.7 & 55.3 & 53.8 & 60.4 & 56.5 & 52.5 & 49.4 & 46.9 & 47.0 & 55.6 & 55.0 & 55.6 \\ \hline
\texttt{011b} & 384 & 14.1 & 43.8 & 21.9 & 18.8 & 1.6 & 9.89 & 6.82 & 74.8 & 70.4 & 62.8 & 70.4 & 65.0 & 58.9 & 63.9 & 62.2 & 61.2 & 68.9 & 65.2 & 62.8 & 63.1 & 59.9 & 58.6 & 63.0 & 61.7 & 61.6 \\ \hline
\texttt{011e} & 192 & 14.1 & 31.2 & 9.4 & 31.2 & 14.1 & 13.92 & 11.29 & 59.3 & 58.2 & 44.1 & 39.6 & 38.0 & 41.1 & 61.5 & 60.0 & 59.5 & 48.4 & 44.5 & 37.8 & 41.1 & 40.2 & 41.4 & 59.0 & 57.0 & 57.2 \\ \hline
\texttt{011f} & 192 & 6.2 & 62.5 & 12.5 & 12.5 & 6.2 & 6.34 & 5.77 & 93.4 & 90.6 & 81.2 & 87.1 & 86.1 & 78.1 & 73.7 & 72.3 & 71.8 & 84.8 & 82.0 & 80.0 & 82.4 & 78.9 & 72.8 & 70.6 & 68.6 & 68.2 \\ \hline
\texttt{012c} & 384 & 25.0 & 12.5 & 25.0 & 37.5 & 0.0 & 14.89 & 11.21 & 49.8 & 51.6 & 60.0 & 43.8 & 43.8 & 46.7 & 58.7 & 60.0 & 60.7 & 45.1 & 46.8 & 49.7 & 43.6 & 42.4 & 45.2 & 57.0 & 58.9 & 59.6 \\ \hline
\texttt{012d} & 768 & 14.1 & 31.2 & 21.9 & 31.2 & 1.6 & 13.72 & 10.09 & 57.9 & 58.9 & 62.2 & 44.2 & 47.9 & 50.0 & 56.6 & 57.8 & 57.8 & 51.4 & 50.6 & 55.3 & 45.6 & 46.9 & 48.9 & 56.8 & 57.0 & 56.6 \\ \hline
\texttt{012f} & 384 & 6.2 & 56.2 & 18.8 & 18.8 & 0.0 & 10.00 & 7.42 & 65.0 & 67.0 & 74.7 & 78.1 & 82.2 & 92.2 & 62.6 & 62.4 & 62.5 & 56.8 & 53.9 & 55.0 & 66.2 & 64.4 & 67.2 & 61.5 & 60.5 & 60.8 \\ \hline
\texttt{013c} & 384 & 14.1 & 18.8 & 21.9 & 43.8 & 1.6 & 13.81 & 10.54 & 62.1 & 63.2 & 57.8 & 50.8 & 49.0 & 35.6 & 57.8 & 58.4 & 57.6 & 48.5 & 41.9 & 42.8 & 40.4 & 33.9 & 26.1 & 55.4 & 55.5 & 56.9 \\ \hline
\texttt{013d} & 384 & 6.2 & 43.8 & 18.8 & 31.2 & 0.0 & 11.72 & 8.00 & 71.9 & 70.6 & 69.1 & 59.2 & 57.1 & 53.3 & 58.9 & 58.5 & 58.4 & 62.6 & 58.2 & 56.6 & 57.2 & 55.2 & 53.4 & 56.9 & 55.7 & 55.4 \\ \hline
\texttt{013e} & 384 & 6.2 & 37.5 & 12.5 & 37.5 & 6.2 & 14.86 & 11.35 & 51.8 & 49.9 & 57.2 & 45.4 & 45.0 & 50.0 & 53.0 & 52.2 & 51.9 & 41.6 & 40.0 & 43.4 & 41.0 & 41.2 & 43.0 & 51.2 & 50.1 & 49.6 \\ \hline
\texttt{013f} & 384 & 1.6 & 68.8 & 9.4 & 18.8 & 1.6 & 8.25 & 6.11 & 69.0 & 70.0 & 75.6 & 75.2 & 76.2 & 79.7 & 70.5 & 69.8 & 69.2 & 72.2 & 71.0 & 67.2 & 77.9 & 77.9 & 79.8 & 67.9 & 67.0 & 66.2 \\ \hline
\texttt{0168} & 128 & 25.0 & 6.2 & 18.8 & 43.8 & 6.2 & 14.34 & 11.31 & 57.6 & 60.6 & 53.1 & 38.7 & 39.1 & 40.0 & 46.4 & 45.4 & 44.2 & 40.4 & 36.6 & 34.7 & 32.1 & 33.8 & 36.7 & 44.4 & 42.6 & 43.0 \\ \hline
\texttt{0169} & 128 & 14.1 & 18.8 & 9.4 & 43.8 & 14.1 & 12.96 & 15.22 & 74.8 & 58.9 & 52.2 & 68.1 & 56.4 & 53.1 & 50.2 & 49.9 & 49.4 & 45.9 & 44.6 & 43.8 & 46.6 & 44.2 & 42.8 & 47.4 & 47.2 & 47.2 \\ \hline
\texttt{016a} & 384 & 14.1 & 18.8 & 21.9 & 43.8 & 1.6 & 14.38 & 12.01 & 51.5 & 45.4 & 46.6 & 42.9 & 41.8 & 41.7 & 52.7 & 52.1 & 52.9 & 38.6 & 38.8 & 41.6 & 39.4 & 41.8 & 45.0 & 50.8 & 50.5 & 51.4 \\ \hline
\texttt{016b} & 384 & 6.2 & 37.5 & 12.5 & 37.5 & 6.2 & 13.23 & 12.44 & 64.1 & 57.8 & 55.9 & 60.1 & 58.6 & 55.8 & 52.6 & 52.6 & 53.7 & 48.1 & 49.6 & 50.0 & 48.3 & 50.6 & 50.0 & 49.2 & 47.2 & 47.0 \\ \hline
\texttt{016e} & 384 & 6.2 & 31.2 & 18.8 & 43.8 & 0.0 & 13.26 & 9.66 & 64.8 & 59.9 & 56.6 & 58.5 & 54.4 & 53.6 & 50.5 & 50.4 & 49.5 & 45.8 & 44.2 & 43.4 & 49.1 & 48.8 & 49.7 & 45.9 & 44.8 & 44.1 \\ \hline
\texttt{016f} & 384 & 1.6 & 56.2 & 9.4 & 31.2 & 1.6 & 11.54 & 9.39 & 63.4 & 62.9 & 62.5 & 56.4 & 54.4 & 53.1 & 62.3 & 63.0 & 63.2 & 50.6 & 50.0 & 50.0 & 42.1 & 41.2 & 41.7 & 56.2 & 57.2 & 57.9 \\ \hline
\texttt{017e} & 128 & 1.6 & 43.8 & 9.4 & 43.8 & 1.6 & 14.25 & 11.29 & 50.6 & 46.5 & 45.9 & 53.9 & 54.4 & 56.1 & 64.4 & 63.1 & 62.5 & 31.0 & 30.2 & 30.6 & 41.6 & 40.6 & 41.2 & 57.4 & 55.5 & 54.0 \\ \hline
\texttt{017f} & 64 & 0.0 & 75.0 & 0.0 & 25.0 & 0.0 & 5.30 & 5.66 & 99.6 & 88.9 & 77.5 & 87.2 & 82.4 & 74.4 & 71.5 & 71.1 & 70.9 & 56.0 & 50.1 & 50.0 & 59.2 & 55.9 & 55.9 & 66.1 & 65.2 & 65.5 \\ \hline
\texttt{0180} & 16 & 56.2 & 0.0 & 37.5 & 0.0 & 6.2 & 14.25 & 8.00 & 44.5 & 45.5 & 46.6 & 40.8 & 40.6 & 40.6 & 64.0 & 66.7 & 67.6 & 78.0 & 87.1 & 87.5 & 44.4 & 44.7 & 43.4 & 70.3 & 71.9 & 72.8 \\ \hline
\texttt{0181} & 128 & 39.1 & 6.2 & 46.9 & 6.2 & 1.6 & 13.66 & 7.73 & 58.5 & 68.5 & 80.3 & 58.5 & 61.8 & 58.4 & 58.7 & 61.4 & 62.2 & 68.6 & 76.9 & 81.6 & 52.2 & 51.4 & 50.5 & 65.6 & 69.9 & 71.6 \\ \hline
\texttt{0182} & 96 & 39.1 & 6.2 & 34.4 & 6.2 & 14.1 & 16.25 & 9.74 & 51.0 & 56.2 & 56.2 & 42.4 & 42.5 & 42.8 & 54.6 & 55.8 & 55.9 & 57.4 & 56.4 & 56.2 & 47.8 & 49.8 & 50.0 & 59.1 & 59.9 & 61.6 \\ \hline
\texttt{0183} & 384 & 25.0 & 18.8 & 43.8 & 6.2 & 6.2 & 14.86 & 8.58 & 49.4 & 54.1 & 62.2 & 56.2 & 57.2 & 59.4 & 54.9 & 54.9 & 55.0 & 61.0 & 63.6 & 64.1 & 60.0 & 61.7 & 60.5 & 56.4 & 56.6 & 57.2 \\ \hline
\texttt{0186} & 192 & 25.0 & 12.5 & 25.0 & 12.5 & 25.0 & 15.74 & 10.45 & 53.4 & 56.4 & 45.0 & 38.6 & 34.2 & 29.2 & 55.4 & 55.4 & 54.5 & 52.8 & 53.8 & 45.6 & 31.9 & 29.0 & 28.1 & 54.6 & 54.3 & 53.5 \\ \hline
\texttt{0187} & 384 & 14.1 & 31.2 & 34.4 & 6.2 & 14.1 & 13.96 & 8.52 & 58.8 & 58.0 & 45.3 & 58.5 & 57.2 & 51.1 & 57.2 & 57.8 & 58.5 & 63.6 & 60.8 & 56.9 & 61.3 & 59.3 & 54.1 & 57.7 & 57.3 & 57.8 \\ \hline
\texttt{0189} & 192 & 25.0 & 12.5 & 50.0 & 12.5 & 0.0 & 13.07 & 7.77 & 78.5 & 74.2 & 66.6 & 49.8 & 51.3 & 53.8 & 53.6 & 54.6 & 55.4 & 71.4 & 65.0 & 62.5 & 50.0 & 48.5 & 48.3 & 60.0 & 60.8 & 60.9 \\ \hline
\texttt{018b} & 384 & 14.1 & 31.2 & 46.9 & 6.2 & 1.6 & 13.68 & 7.49 & 54.4 & 60.5 & 68.4 & 54.6 & 60.3 & 68.3 & 65.1 & 64.7 & 64.1 & 66.5 & 68.8 & 69.7 & 63.2 & 67.4 & 69.1 & 66.8 & 68.4 & 68.4 \\ \hline
\texttt{018f} & 192 & 6.2 & 50.0 & 37.5 & 0.0 & 6.2 & 12.26 & 7.22 & 52.0 & 56.4 & 61.3 & 63.4 & 64.3 & 65.9 & 63.0 & 62.5 & 61.7 & 70.0 & 75.5 & 73.1 & 70.8 & 73.6 & 72.7 & 62.4 & 62.6 & 62.9 \\ \hline
\texttt{0196} & 128 & 14.1 & 18.8 & 9.4 & 18.8 & 39.1 & 16.18 & 15.26 & 50.4 & 44.0 & 31.6 & 43.9 & 37.1 & 29.8 & 44.0 & 43.7 & 43.2 & 38.1 & 36.8 & 30.3 & 32.4 & 30.3 & 26.6 & 43.4 & 43.4 & 43.5 \\ \hline
\texttt{0197} & 128 & 6.2 & 43.8 & 18.8 & 6.2 & 25.0 & 14.55 & 9.10 & 65.5 & 65.5 & 59.4 & 73.0 & 71.8 & 65.8 & 62.4 & 62.0 & 61.3 & 60.2 & 58.4 & 56.6 & 72.1 & 69.3 & 67.7 & 60.1 & 58.4 & 58.1 \\ \hline
\texttt{0198} & 384 & 25.0 & 6.2 & 43.8 & 18.8 & 6.2 & 16.91 & 11.21 & 42.9 & 46.1 & 48.1 & 41.2 & 43.1 & 44.1 & 50.8 & 50.0 & 50.5 & 46.0 & 45.4 & 45.0 & 42.9 & 44.2 & 43.9 & 52.2 & 51.8 & 51.6 \\ \hline
\texttt{0199} & 384 & 14.1 & 18.8 & 46.9 & 18.8 & 1.6 & 13.83 & 8.96 & 57.1 & 56.2 & 49.7 & 59.1 & 56.9 & 53.0 & 51.9 & 52.6 & 51.6 & 55.5 & 56.0 & 52.8 & 61.3 & 62.1 & 58.6 & 54.1 & 54.1 & 53.6 \\ \hline
\texttt{019a} & 768 & 14.1 & 18.8 & 34.4 & 18.8 & 14.1 & 16.37 & 11.32 & 48.1 & 52.6 & 52.2 & 45.8 & 44.6 & 40.9 & 48.1 & 47.9 & 48.3 & 43.0 & 40.4 & 43.1 & 33.1 & 29.9 & 30.5 & 47.6 & 47.7 & 48.6 \\ \hline
\texttt{019b} & 768 & 6.2 & 37.5 & 37.5 & 12.5 & 6.2 & 12.97 & 8.38 & 67.1 & 68.4 & 62.2 & 69.6 & 69.6 & 65.5 & 53.7 & 53.1 & 54.0 & 59.2 & 60.4 & 61.3 & 64.1 & 65.1 & 65.6 & 52.6 & 52.9 & 53.0 \\ \hline
\texttt{019e} & 384 & 6.2 & 31.2 & 18.8 & 18.8 & 25.0 & 16.51 & 13.09 & 48.2 & 48.6 & 38.8 & 46.7 & 43.9 & 37.5 & 51.2 & 52.4 & 53.0 & 38.8 & 37.0 & 39.4 & 35.5 & 33.9 & 31.6 & 50.1 & 50.9 & 52.1 \\ \hline
\texttt{019f} & 384 & 1.6 & 56.2 & 21.9 & 6.2 & 14.1 & 12.59 & 7.81 & 67.8 & 68.8 & 65.9 & 66.4 & 63.6 & 59.7 & 63.1 & 62.8 & 62.8 & 68.4 & 70.1 & 73.1 & 63.0 & 61.7 & 59.5 & 62.9 & 61.8 & 61.8 \\ \hline
\texttt{01a8} & 192 & 25.0 & 12.5 & 50.0 & 12.5 & 0.0 & 14.34 & 9.21 & 47.8 & 55.1 & 63.4 & 29.6 & 34.8 & 44.8 & 57.1 & 57.2 & 56.9 & 67.9 & 73.0 & 75.0 & 50.9 & 57.4 & 60.9 & 59.2 & 60.1 & 60.1 \\ \hline
\texttt{01a9} & 384 & 14.1 & 18.8 & 46.9 & 18.8 & 1.6 & 14.35 & 8.64 & 55.6 & 58.2 & 59.1 & 45.7 & 47.2 & 51.7 & 49.8 & 51.4 & 52.2 & 64.0 & 59.1 & 56.9 & 62.9 & 64.8 & 64.1 & 51.0 & 50.9 & 51.5 \\ \hline
\texttt{01aa} & 192 & 14.1 & 31.2 & 46.9 & 6.2 & 1.6 & 13.45 & 8.29 & 63.9 & 65.9 & 75.9 & 76.1 & 78.4 & 83.8 & 59.4 & 59.7 & 59.9 & 70.2 & 72.2 & 79.7 & 82.1 & 86.2 & 92.3 & 61.5 & 63.5 & 65.0 \\ \hline
\texttt{01ab} & 384 & 6.2 & 43.8 & 43.8 & 6.2 & 0.0 & 11.85 & 6.81 & 72.2 & 71.1 & 68.8 & 71.0 & 70.6 & 69.1 & 66.5 & 66.2 & 66.0 & 74.5 & 77.9 & 76.6 & 77.7 & 83.4 & 84.8 & 65.9 & 66.5 & 66.4 \\ \hline
\texttt{01ac} & 768 & 14.1 & 18.8 & 46.9 & 18.8 & 1.6 & 16.25 & 10.20 & 39.6 & 47.5 & 50.6 & 36.8 & 42.4 & 48.6 & 53.5 & 53.6 & 54.3 & 55.2 & 55.5 & 57.2 & 51.2 & 53.1 & 54.1 & 54.3 & 55.5 & 57.0 \\ \hline
\texttt{01ad} & 768 & 6.2 & 31.2 & 43.8 & 18.8 & 0.0 & 14.92 & 9.16 & 45.0 & 48.4 & 54.4 & 60.7 & 63.3 & 71.1 & 50.6 & 51.0 & 52.0 & 57.8 & 60.2 & 62.5 & 70.2 & 72.6 & 75.9 & 52.7 & 53.0 & 53.8 \\ \hline
\texttt{01ae} & 768 & 6.2 & 37.5 & 37.5 & 12.5 & 6.2 & 14.72 & 9.58 & 52.5 & 50.5 & 54.4 & 47.7 & 48.1 & 52.0 & 61.6 & 61.6 & 61.2 & 61.4 & 61.6 & 62.5 & 53.6 & 53.5 & 56.1 & 61.6 & 63.0 & 62.4 \\ \hline
\texttt{01af} & 768 & 1.6 & 56.2 & 34.4 & 6.2 & 1.6 & 11.54 & 7.25 & 67.9 & 67.4 & 67.8 & 72.1 & 72.8 & 75.6 & 61.0 & 61.2 & 61.6 & 68.9 & 69.8 & 70.6 & 73.8 & 75.1 & 76.9 & 61.6 & 60.9 & 60.7 \\ \hline
\texttt{01bc} & 384 & 6.2 & 25.0 & 37.5 & 25.0 & 6.2 & 16.93 & 10.23 & 41.5 & 47.4 & 53.1 & 39.2 & 42.2 & 47.3 & 54.8 & 54.8 & 56.0 & 53.4 & 58.5 & 58.1 & 52.9 & 56.7 & 57.3 & 53.1 & 53.6 & 54.7 \\ \hline
\texttt{01bd} & 384 & 1.6 & 43.8 & 34.4 & 18.8 & 1.6 & 13.23 & 8.48 & 62.4 & 64.2 & 70.9 & 66.2 & 69.8 & 74.5 & 58.3 & 58.5 & 58.4 & 61.0 & 65.9 & 70.9 & 64.6 & 70.9 & 73.3 & 56.6 & 56.4 & 57.1 \\ \hline
\texttt{01be} & 384 & 1.6 & 43.8 & 21.9 & 18.8 & 14.1 & 16.38 & 11.29 & 48.6 & 53.5 & 52.2 & 53.6 & 58.4 & 57.0 & 55.3 & 56.5 & 57.4 & 50.5 & 50.2 & 46.9 & 51.5 & 50.4 & 48.6 & 57.1 & 57.0 & 56.9 \\ \hline
\texttt{01bf} & 192 & 0.0 & 68.8 & 18.8 & 6.2 & 6.2 & 10.71 & 6.61 & 74.8 & 75.0 & 75.0 & 70.8 & 72.6 & 73.0 & 71.2 & 71.4 & 71.2 & 78.1 & 79.6 & 76.6 & 76.8 & 76.8 & 76.9 & 71.0 & 70.2 & 70.1 \\ \hline
\texttt{01e8} & 128 & 14.1 & 18.8 & 46.9 & 18.8 & 1.6 & 14.32 & 9.16 & 53.9 & 62.7 & 61.3 & 48.6 & 50.1 & 48.4 & 51.9 & 52.0 & 52.2 & 53.5 & 56.2 & 62.5 & 44.4 & 45.3 & 45.2 & 51.5 & 50.5 & 50.2 \\ \hline
\texttt{01e9} & 128 & 6.2 & 25.0 & 37.5 & 25.0 & 6.2 & 13.96 & 9.50 & 56.8 & 55.2 & 55.3 & 61.6 & 59.7 & 57.8 & 50.8 & 50.2 & 49.7 & 47.2 & 44.6 & 43.8 & 45.1 & 39.5 & 38.6 & 50.0 & 49.6 & 49.9 \\ \hline
\texttt{01ea} & 384 & 6.2 & 31.2 & 43.8 & 18.8 & 0.0 & 14.67 & 9.95 & 48.8 & 56.8 & 60.3 & 54.8 & 58.4 & 62.0 & 51.8 & 51.8 & 52.2 & 55.8 & 61.4 & 68.4 & 55.2 & 57.9 & 61.1 & 52.0 & 51.7 & 52.2 \\ \hline
\texttt{01eb} & 384 & 1.6 & 43.8 & 34.4 & 18.8 & 1.6 & 13.52 & 9.32 & 64.2 & 68.4 & 69.4 & 63.0 & 65.8 & 65.6 & 49.7 & 49.4 & 49.3 & 58.0 & 58.9 & 58.8 & 58.9 & 59.2 & 58.4 & 49.5 & 50.9 & 50.4 \\ \hline
\texttt{01ee} & 384 & 1.6 & 43.8 & 34.4 & 18.8 & 1.6 & 14.25 & 9.28 & 59.9 & 69.0 & 74.4 & 66.1 & 71.2 & 75.5 & 50.2 & 49.8 & 48.8 & 61.0 & 61.4 & 60.9 & 67.8 & 67.5 & 67.7 & 52.6 & 54.5 & 54.9 \\ \hline
\texttt{01ef} & 192 & 0.0 & 62.5 & 25.0 & 12.5 & 0.0 & 11.98 & 7.86 & 58.0 & 69.2 & 71.2 & 69.1 & 76.1 & 79.5 & 60.2 & 61.4 & 62.7 & 63.1 & 62.5 & 62.5 & 75.0 & 75.0 & 75.0 & 62.1 & 63.3 & 63.8 \\ \hline
\texttt{01fe} & 64 & 0.0 & 56.2 & 18.8 & 18.8 & 6.2 & 14.31 & 10.96 & 41.6 & 46.1 & 49.4 & 56.3 & 59.9 & 62.7 & 65.5 & 65.6 & 65.8 & 50.7 & 49.8 & 50.0 & 63.0 & 62.7 & 62.5 & 65.9 & 66.4 & 66.2 \\ \hline
\texttt{033c} & 64 & 6.2 & 18.8 & 18.8 & 56.2 & 0.0 & 11.74 & 8.00 & 97.1 & 94.5 & 70.3 & 86.6 & 85.2 & 63.4 & 58.8 & 56.6 & 54.6 & 89.8 & 81.9 & 59.4 & 66.2 & 55.2 & 37.3 & 53.5 & 53.4 & 52.7 \\ \hline
\texttt{033d} & 128 & 1.6 & 43.8 & 9.4 & 43.8 & 1.6 & 13.44 & 9.66 & 67.7 & 71.4 & 74.7 & 62.0 & 63.6 & 66.2 & 51.7 & 51.1 & 50.7 & 61.9 & 64.5 & 63.4 & 59.4 & 59.4 & 60.9 & 48.5 & 47.2 & 47.0 \\ \hline
\texttt{033f} & 32 & 0.0 & 75.0 & 0.0 & 25.0 & 0.0 & 3.47 & 4.00 & 100.0 & 100.0 & 100.0 & 100.0 & 100.0 & 100.0 & 85.9 & 84.3 & 82.7 & 99.9 & 100.0 & 100.0 & 99.8 & 99.8 & 100.0 & 78.8 & 75.8 & 74.5 \\ \hline
\texttt{0356} & 96 & 6.2 & 25.0 & 37.5 & 25.0 & 6.2 & 15.50 & 9.66 & 50.7 & 48.6 & 39.1 & 39.2 & 38.5 & 28.3 & 45.8 & 46.8 & 46.8 & 59.8 & 59.5 & 49.4 & 53.4 & 52.9 & 45.6 & 46.5 & 46.8 & 46.7 \\ \hline
\texttt{0357} & 96 & 1.6 & 56.2 & 34.4 & 6.2 & 1.6 & 9.68 & 5.64 & 74.5 & 71.8 & 65.0 & 73.3 & 73.0 & 70.5 & 69.1 & 69.4 & 68.7 & 78.5 & 85.8 & 83.1 & 75.5 & 76.8 & 76.6 & 68.8 & 69.6 & 69.6 \\ \hline
\texttt{0358} & 384 & 14.1 & 6.2 & 46.9 & 31.2 & 1.6 & 18.46 & 13.04 & 34.6 & 34.8 & 37.2 & 31.6 & 30.0 & 32.5 & 41.1 & 41.7 & 43.7 & 34.4 & 33.6 & 34.1 & 33.8 & 33.2 & 33.6 & 42.8 & 44.1 & 45.3 \\ \hline
\texttt{0359} & 384 & 6.2 & 25.0 & 37.5 & 25.0 & 6.2 & 18.28 & 12.95 & 39.8 & 41.2 & 49.4 & 48.2 & 48.7 & 53.9 & 42.9 & 44.5 & 44.8 & 37.0 & 36.9 & 36.6 & 38.7 & 37.4 & 38.0 & 45.8 & 46.9 & 47.1 \\ \hline
\texttt{035a} & 768 & 6.2 & 18.8 & 43.8 & 31.2 & 0.0 & 16.11 & 10.33 & 41.0 & 43.1 & 45.0 & 41.2 & 39.9 & 38.4 & 49.2 & 47.5 & 47.2 & 53.8 & 53.8 & 52.2 & 41.9 & 41.2 & 39.8 & 46.2 & 46.7 & 46.7 \\ \hline
\texttt{035b} & 768 & 1.6 & 43.8 & 34.4 & 18.8 & 1.6 & 13.54 & 8.68 & 53.4 & 53.9 & 55.3 & 52.1 & 51.9 & 58.8 & 56.0 & 55.1 & 54.8 & 52.1 & 52.1 & 51.6 & 45.8 & 43.8 & 44.7 & 55.4 & 55.5 & 55.6 \\ \hline
\texttt{035e} & 384 & 1.6 & 31.2 & 34.4 & 31.2 & 1.6 & 16.42 & 10.89 & 39.0 & 40.0 & 44.7 & 42.7 & 40.5 & 41.2 & 53.6 & 54.3 & 54.6 & 48.3 & 46.0 & 44.4 & 49.1 & 47.6 & 47.0 & 54.4 & 56.1 & 56.8 \\ \hline
\texttt{035f} & 192 & 0.0 & 62.5 & 25.0 & 12.5 & 0.0 & 10.44 & 6.89 & 68.9 & 70.4 & 74.4 & 64.4 & 68.9 & 71.9 & 67.4 & 67.5 & 67.7 & 69.0 & 72.4 & 72.8 & 68.0 & 71.9 & 73.8 & 67.9 & 67.6 & 66.3 \\ \hline
\texttt{0368} & 384 & 14.1 & 6.2 & 34.4 & 31.2 & 14.1 & 16.64 & 13.08 & 44.9 & 43.8 & 39.4 & 45.8 & 39.1 & 37.5 & 37.9 & 38.0 & 38.0 & 41.1 & 40.5 & 44.4 & 39.9 & 38.9 & 37.7 & 40.2 & 41.3 & 41.8 \\ \hline
\texttt{0369} & 384 & 6.2 & 18.8 & 18.8 & 31.2 & 25.0 & 15.93 & 16.67 & 46.2 & 45.9 & 37.8 & 49.1 & 41.6 & 31.4 & 44.0 & 43.2 & 42.3 & 34.0 & 36.0 & 39.7 & 30.4 & 29.9 & 29.1 & 40.1 & 38.8 & 39.3 \\ \hline
\texttt{036a} & 384 & 6.2 & 25.0 & 37.5 & 25.0 & 6.2 & 15.86 & 9.66 & 50.0 & 45.8 & 39.1 & 50.3 & 48.5 & 42.3 & 47.2 & 47.6 & 48.0 & 49.5 & 50.9 & 50.0 & 53.6 & 54.1 & 52.2 & 46.4 & 46.4 & 46.2 \\ \hline
\texttt{036b} & 384 & 1.6 & 43.8 & 21.9 & 18.8 & 14.1 & 14.01 & 9.87 & 61.5 & 57.4 & 47.5 & 68.1 & 61.4 & 51.7 & 59.2 & 58.1 & 56.8 & 56.1 & 56.1 & 56.2 & 58.9 & 59.8 & 60.9 & 57.8 & 57.5 & 57.1 \\ \hline
\texttt{036c} & 768 & 6.2 & 12.5 & 37.5 & 37.5 & 6.2 & 17.00 & 13.12 & 33.9 & 40.6 & 42.2 & 43.1 & 50.6 & 51.1 & 42.3 & 40.8 & 39.6 & 40.6 & 40.1 & 40.0 & 49.2 & 50.1 & 49.7 & 40.7 & 40.3 & 40.5 \\ \hline
\texttt{036d} & 768 & 1.6 & 31.2 & 21.9 & 31.2 & 14.1 & 16.47 & 13.96 & 45.8 & 48.6 & 45.3 & 40.6 & 45.0 & 46.6 & 49.4 & 48.5 & 48.5 & 35.0 & 32.5 & 31.2 & 36.1 & 34.6 & 36.6 & 47.1 & 46.4 & 45.7 \\ \hline
\texttt{036e} & 768 & 1.6 & 31.2 & 34.4 & 31.2 & 1.6 & 14.36 & 9.63 & 52.8 & 57.4 & 54.4 & 42.6 & 42.4 & 42.7 & 51.2 & 50.3 & 50.5 & 55.4 & 53.9 & 52.5 & 35.4 & 32.8 & 33.4 & 47.3 & 46.3 & 46.2 \\ \hline
\texttt{036f} & 384 & 0.0 & 56.2 & 18.8 & 18.8 & 6.2 & 12.56 & 8.44 & 51.4 & 53.4 & 55.6 & 70.1 & 72.3 & 73.3 & 56.9 & 56.5 & 56.3 & 60.9 & 59.6 & 57.8 & 72.5 & 72.4 & 72.0 & 55.6 & 54.9 & 54.8 \\ \hline
\texttt{037c} & 384 & 1.6 & 18.8 & 34.4 & 43.8 & 1.6 & 15.60 & 10.83 & 51.5 & 44.4 & 43.8 & 55.1 & 53.8 & 48.9 & 50.4 & 49.9 & 49.4 & 43.4 & 43.8 & 42.8 & 50.1 & 47.8 & 44.4 & 46.8 & 46.0 & 46.2 \\ \hline
\texttt{037d} & 384 & 0.0 & 43.8 & 18.8 & 31.2 & 6.2 & 14.48 & 10.60 & 52.2 & 51.9 & 55.6 & 57.7 & 56.9 & 57.8 & 48.0 & 49.3 & 50.8 & 46.2 & 45.6 & 46.9 & 50.7 & 50.6 & 48.8 & 46.9 & 47.3 & 48.0 \\ \hline
\texttt{037e} & 384 & 0.0 & 37.5 & 25.0 & 37.5 & 0.0 & 15.06 & 10.27 & 53.0 & 53.8 & 53.4 & 57.8 & 61.3 & 59.7 & 52.3 & 52.4 & 52.2 & 46.8 & 46.1 & 50.0 & 51.4 & 52.8 & 51.7 & 51.5 & 51.3 & 50.3 \\ \hline
\texttt{03c0} & 32 & 25.0 & 0.0 & 75.0 & 0.0 & 0.0 & 11.86 & 6.93 & 96.8 & 95.1 & 75.0 & 83.0 & 71.5 & 49.5 & 52.8 & 53.5 & 53.5 & 93.2 & 89.4 & 78.1 & 79.9 & 73.5 & 57.2 & 61.0 & 64.5 & 65.1 \\ \hline
\texttt{03c1} & 384 & 14.1 & 6.2 & 71.9 & 6.2 & 1.6 & 15.40 & 9.15 & 57.5 & 57.2 & 55.3 & 53.1 & 51.2 & 54.1 & 48.4 & 46.8 & 43.9 & 62.3 & 59.1 & 58.4 & 57.8 & 55.7 & 55.9 & 52.5 & 51.8 & 51.2 \\ \hline
\texttt{03c3} & 192 & 6.2 & 18.8 & 68.8 & 6.2 & 0.0 & 11.71 & 6.82 & 99.9 & 96.2 & 87.2 & 96.4 & 96.0 & 92.2 & 49.1 & 46.6 & 44.3 & 97.8 & 94.1 & 86.2 & 95.6 & 96.1 & 91.9 & 52.2 & 50.8 & 48.9 \\ \hline
\texttt{03c5} & 384 & 6.2 & 18.8 & 68.8 & 6.2 & 0.0 & 15.80 & 9.17 & 41.6 & 49.6 & 60.6 & 49.8 & 55.3 & 66.2 & 47.0 & 47.2 & 47.7 & 56.4 & 60.0 & 62.2 & 64.1 & 66.6 & 71.2 & 50.1 & 52.6 & 52.8 \\ \hline
\texttt{03c6} & 384 & 6.2 & 12.5 & 62.5 & 12.5 & 6.2 & 16.94 & 10.50 & 34.6 & 45.2 & 52.8 & 35.4 & 39.8 & 45.5 & 43.2 & 44.2 & 45.3 & 51.4 & 56.5 & 58.4 & 47.7 & 52.0 & 56.1 & 46.0 & 46.6 & 46.3 \\ \hline
\texttt{03c7} & 768 & 1.6 & 31.2 & 59.4 & 6.2 & 1.6 & 13.82 & 8.55 & 59.2 & 62.3 & 61.6 & 55.6 & 59.1 & 56.7 & 52.8 & 53.2 & 53.5 & 67.9 & 71.4 & 73.8 & 65.7 & 70.1 & 71.9 & 56.1 & 57.2 & 57.0 \\ \hline
\texttt{03cf} & 96 & 0.0 & 50.0 & 50.0 & 0.0 & 0.0 & 10.14 & 5.66 & 99.8 & 99.8 & 81.2 & 99.8 & 99.9 & 93.0 & 59.7 & 61.5 & 60.9 & 98.5 & 99.8 & 99.4 & 99.7 & 99.9 & 100.0 & 63.2 & 64.2 & 63.9 \\ \hline
\texttt{03d4} & 384 & 6.2 & 12.5 & 62.5 & 12.5 & 6.2 & 14.58 & 8.85 & 75.9 & 64.2 & 54.4 & 73.0 & 58.4 & 46.1 & 44.8 & 45.1 & 44.7 & 63.7 & 62.6 & 61.3 & 55.7 & 51.5 & 47.2 & 45.1 & 45.2 & 44.3 \\ \hline
\texttt{03d5} & 384 & 1.6 & 31.2 & 59.4 & 6.2 & 1.6 & 14.01 & 8.56 & 54.4 & 63.7 & 66.9 & 58.4 & 62.2 & 62.8 & 45.5 & 46.3 & 46.5 & 71.5 & 78.4 & 80.6 & 65.3 & 68.8 & 67.3 & 48.3 & 48.3 & 47.3 \\ \hline
\texttt{03d6} & 384 & 1.6 & 18.8 & 46.9 & 18.8 & 14.1 & 16.42 & 11.24 & 40.1 & 39.2 & 38.4 & 50.2 & 49.9 & 46.7 & 48.2 & 50.0 & 49.1 & 42.0 & 45.2 & 46.6 & 59.9 & 62.2 & 61.7 & 47.4 & 46.9 & 47.4 \\ \hline
\texttt{03d7} & 384 & 0.0 & 43.8 & 43.8 & 6.2 & 6.2 & 12.76 & 7.93 & 66.9 & 71.2 & 71.9 & 58.9 & 60.7 & 61.7 & 58.1 & 58.7 & 58.8 & 68.4 & 71.6 & 73.4 & 63.4 & 65.6 & 65.9 & 61.0 & 62.6 & 62.3 \\ \hline
\texttt{03d8} & 384 & 6.2 & 6.2 & 68.8 & 18.8 & 0.0 & 18.55 & 11.68 & 31.6 & 31.1 & 29.7 & 28.3 & 31.2 & 31.7 & 46.0 & 47.1 & 47.0 & 38.0 & 41.4 & 41.2 & 36.7 & 36.8 & 39.4 & 47.5 & 48.6 & 48.7 \\ \hline
\texttt{03d9} & 768 & 1.6 & 18.8 & 59.4 & 18.8 & 1.6 & 18.46 & 11.38 & 35.0 & 37.5 & 37.8 & 44.1 & 46.2 & 53.3 & 45.4 & 46.3 & 47.0 & 41.6 & 46.0 & 53.4 & 53.2 & 55.7 & 58.0 & 48.5 & 50.1 & 50.0 \\ \hline
\texttt{03db} & 384 & 0.0 & 37.5 & 50.0 & 12.5 & 0.0 & 14.34 & 9.29 & 45.0 & 43.2 & 44.4 & 59.1 & 59.1 & 58.4 & 56.2 & 56.8 & 56.3 & 45.8 & 50.1 & 52.5 & 62.8 & 65.6 & 68.1 & 56.9 & 57.4 & 57.7 \\ \hline
\texttt{03dc} & 768 & 1.6 & 18.8 & 59.4 & 18.8 & 1.6 & 15.71 & 10.12 & 56.0 & 56.4 & 54.4 & 64.8 & 65.0 & 64.2 & 41.7 & 42.3 & 41.1 & 53.2 & 51.2 & 52.8 & 63.4 & 62.1 & 62.2 & 44.0 & 44.3 & 44.5 \\ \hline
\texttt{03dd} & 384 & 0.0 & 37.5 & 50.0 & 12.5 & 0.0 & 13.30 & 8.58 & 73.9 & 72.9 & 73.1 & 75.1 & 75.0 & 75.8 & 55.2 & 56.7 & 57.6 & 69.5 & 65.9 & 63.1 & 72.4 & 70.2 & 68.9 & 57.2 & 57.6 & 57.7 \\ \hline
\texttt{03de} & 768 & 0.0 & 31.2 & 43.8 & 18.8 & 6.2 & 16.86 & 10.54 & 43.2 & 50.0 & 51.6 & 49.4 & 55.6 & 59.4 & 57.2 & 57.8 & 58.6 & 52.9 & 51.5 & 50.0 & 55.6 & 56.9 & 56.7 & 57.9 & 59.0 & 59.0 \\ \hline
\texttt{03fc} & 96 & 0.0 & 25.0 & 50.0 & 25.0 & 0.0 & 12.97 & 8.00 & 97.4 & 87.9 & 75.0 & 95.1 & 93.9 & 90.9 & 51.7 & 51.4 & 50.5 & 94.1 & 86.4 & 70.6 & 89.4 & 81.5 & 65.9 & 52.6 & 54.6 & 54.2 \\ \hline
\texttt{0660} & 24 & 25.0 & 0.0 & 50.0 & 0.0 & 25.0 & 15.53 & 8.00 & 51.1 & 55.2 & 34.4 & 28.3 & 31.0 & 31.2 & 41.6 & 41.0 & 40.0 & 71.2 & 65.2 & 47.5 & 41.3 & 33.4 & 31.2 & 45.8 & 45.3 & 44.2 \\ \hline
\texttt{0661} & 96 & 14.1 & 6.2 & 34.4 & 6.2 & 39.1 & 14.78 & 10.00 & 52.9 & 43.5 & 41.9 & 44.4 & 38.2 & 30.3 & 40.1 & 39.0 & 37.5 & 44.0 & 42.2 & 43.8 & 41.9 & 36.8 & 28.3 & 39.1 & 36.7 & 34.2 \\ \hline
\texttt{0662} & 192 & 14.1 & 6.2 & 59.4 & 6.2 & 14.1 & 16.61 & 9.59 & 54.1 & 52.5 & 43.1 & 33.1 & 30.1 & 28.6 & 44.5 & 43.5 & 43.2 & 63.2 & 67.6 & 63.1 & 45.5 & 45.8 & 39.5 & 47.2 & 47.7 & 48.6 \\ \hline
\texttt{0663} & 384 & 6.2 & 18.8 & 43.8 & 6.2 & 25.0 & 15.70 & 9.64 & 60.0 & 59.4 & 49.7 & 60.5 & 58.6 & 39.8 & 48.7 & 48.4 & 48.6 & 61.1 & 58.8 & 52.5 & 53.9 & 48.4 & 38.6 & 50.5 & 50.6 & 51.4 \\ \hline
\texttt{0666} & 96 & 6.2 & 12.5 & 62.5 & 12.5 & 6.2 & 13.19 & 8.49 & 75.9 & 64.4 & 62.2 & 69.1 & 57.3 & 51.2 & 48.8 & 46.9 & 46.0 & 68.9 & 67.8 & 64.7 & 64.2 & 63.1 & 58.6 & 51.2 & 51.0 & 49.5 \\ \hline
\texttt{0667} & 192 & 1.6 & 31.2 & 46.9 & 6.2 & 14.1 & 11.74 & 6.83 & 89.4 & 67.4 & 56.2 & 79.1 & 65.4 & 53.0 & 55.5 & 53.3 & 52.6 & 77.1 & 66.9 & 56.2 & 70.9 & 63.6 & 52.3 & 56.8 & 56.2 & 54.9 \\ \hline
\texttt{0669} & 96 & 6.2 & 12.5 & 12.5 & 12.5 & 56.2 & 16.36 & 16.00 & 47.5 & 34.4 & 24.1 & 55.3 & 43.7 & 34.8 & 43.7 & 40.1 & 38.0 & 27.8 & 25.0 & 25.0 & 41.2 & 41.7 & 40.2 & 39.7 & 38.4 & 38.4 \\ \hline
\texttt{066b} & 192 & 1.6 & 31.2 & 21.9 & 6.2 & 39.1 & 16.31 & 11.48 & 58.5 & 50.5 & 34.1 & 62.6 & 60.7 & 47.3 & 52.7 & 51.1 & 49.1 & 44.4 & 38.6 & 36.6 & 50.7 & 46.7 & 43.4 & 49.7 & 46.7 & 44.8 \\ \hline
\texttt{066f} & 48 & 0.0 & 50.0 & 25.0 & 0.0 & 25.0 & 11.73 & 6.81 & 94.8 & 73.6 & 50.0 & 95.2 & 81.7 & 55.6 & 57.7 & 57.5 & 57.0 & 89.1 & 68.6 & 50.3 & 89.9 & 78.3 & 64.1 & 54.9 & 53.7 & 53.1 \\ \hline
\texttt{0672} & 384 & 6.2 & 12.5 & 62.5 & 12.5 & 6.2 & 17.69 & 10.94 & 31.8 & 33.8 & 42.5 & 29.9 & 33.4 & 41.7 & 44.6 & 44.6 & 44.3 & 47.4 & 45.5 & 44.7 & 51.4 & 54.4 & 60.0 & 46.5 & 47.2 & 47.1 \\ \hline
\texttt{0673} & 384 & 1.6 & 31.2 & 46.9 & 6.2 & 14.1 & 16.35 & 10.25 & 47.4 & 59.2 & 65.0 & 43.1 & 47.4 & 47.2 & 55.9 & 55.6 & 56.3 & 58.2 & 56.2 & 52.8 & 49.3 & 50.9 & 48.8 & 57.8 & 59.0 & 59.6 \\ \hline
\texttt{0676} & 384 & 1.6 & 18.8 & 59.4 & 18.8 & 1.6 & 15.97 & 9.15 & 48.1 & 50.9 & 54.4 & 48.0 & 52.2 & 55.3 & 39.6 & 39.6 & 39.7 & 64.4 & 67.4 & 67.8 & 58.6 & 60.6 & 60.2 & 40.1 & 39.4 & 39.2 \\ \hline
\texttt{0678} & 384 & 6.2 & 6.2 & 43.8 & 18.8 & 25.0 & 16.73 & 11.84 & 33.9 & 25.9 & 29.4 & 36.9 & 33.2 & 32.3 & 37.6 & 37.9 & 36.4 & 39.9 & 38.9 & 35.0 & 39.6 & 38.9 & 36.6 & 37.2 & 35.7 & 34.1 \\ \hline
\texttt{0679} & 384 & 1.6 & 18.8 & 21.9 & 18.8 & 39.1 & 16.42 & 15.25 & 46.4 & 37.2 & 33.1 & 50.8 & 42.6 & 39.4 & 49.8 & 49.0 & 48.4 & 32.8 & 27.8 & 27.2 & 36.9 & 34.8 & 33.1 & 43.4 & 41.2 & 40.1 \\ \hline
\texttt{067a} & 768 & 1.6 & 18.8 & 46.9 & 18.8 & 14.1 & 16.94 & 11.18 & 39.0 & 37.2 & 37.2 & 37.1 & 38.2 & 35.3 & 45.2 & 42.8 & 41.2 & 43.2 & 43.6 & 44.4 & 37.6 & 39.8 & 44.2 & 45.7 & 44.0 & 43.0 \\ \hline
\texttt{067b} & 384 & 0.0 & 37.5 & 25.0 & 12.5 & 25.0 & 16.55 & 11.48 & 51.7 & 53.5 & 48.4 & 49.7 & 51.0 & 47.3 & 52.2 & 52.4 & 51.8 & 44.8 & 44.2 & 39.4 & 45.5 & 47.2 & 45.9 & 49.1 & 47.3 & 46.4 \\ \hline
\texttt{067e} & 384 & 0.0 & 31.2 & 43.8 & 18.8 & 6.2 & 14.42 & 9.18 & 56.8 & 58.2 & 60.6 & 69.6 & 70.7 & 73.3 & 52.5 & 51.5 & 50.3 & 62.0 & 60.6 & 58.8 & 72.1 & 73.2 & 70.2 & 50.0 & 50.2 & 48.3 \\ \hline
\texttt{0690} & 48 & 25.0 & 0.0 & 25.0 & 50.0 & 0.0 & 14.75 & 17.40 & 67.1 & 74.2 & 75.0 & 37.8 & 39.4 & 43.0 & 40.8 & 42.5 & 43.5 & 41.6 & 48.9 & 50.0 & 36.1 & 36.2 & 40.3 & 42.6 & 42.5 & 42.6 \\ \hline
\texttt{0691} & 384 & 14.1 & 6.2 & 21.9 & 56.2 & 1.6 & 15.95 & 16.95 & 46.0 & 47.8 & 45.9 & 39.0 & 41.4 & 40.3 & 40.2 & 39.5 & 39.2 & 32.3 & 34.0 & 36.2 & 25.2 & 22.4 & 22.0 & 38.8 & 38.7 & 39.6 \\ \hline
\texttt{0693} & 384 & 6.2 & 18.8 & 18.8 & 56.2 & 0.0 & 15.99 & 16.89 & 36.8 & 44.1 & 47.5 & 37.7 & 39.6 & 43.0 & 45.2 & 43.5 & 43.8 & 33.2 & 33.4 & 32.8 & 31.6 & 31.7 & 32.2 & 40.1 & 39.3 & 40.0 \\ \hline
\texttt{0696} & 192 & 6.2 & 12.5 & 12.5 & 62.5 & 6.2 & 13.48 & 17.39 & 69.8 & 61.4 & 54.1 & 58.1 & 48.8 & 44.2 & 49.7 & 44.7 & 41.7 & 33.2 & 28.0 & 26.2 & 29.6 & 27.3 & 27.3 & 35.6 & 33.8 & 32.4 \\ \hline
\texttt{0697} & 384 & 1.6 & 31.2 & 9.4 & 56.2 & 1.6 & 13.81 & 16.85 & 50.7 & 48.9 & 50.6 & 57.8 & 53.4 & 51.6 & 50.2 & 50.2 & 50.4 & 40.1 & 41.1 & 42.2 & 42.7 & 43.3 & 45.3 & 45.7 & 43.9 & 43.5 \\ \hline
\texttt{069f} & 48 & 0.0 & 50.0 & 0.0 & 50.0 & 0.0 & 10.14 & 15.10 & 86.1 & 63.4 & 50.0 & 79.8 & 54.7 & 41.1 & 60.2 & 57.6 & 56.4 & 50.0 & 50.0 & 50.0 & 40.6 & 40.6 & 40.6 & 51.8 & 50.0 & 49.6 \\ \hline
\texttt{06b0} & 192 & 14.1 & 6.2 & 46.9 & 31.2 & 1.6 & 17.64 & 14.53 & 34.0 & 37.1 & 39.7 & 33.7 & 36.9 & 38.8 & 49.0 & 50.9 & 50.7 & 42.9 & 43.8 & 43.8 & 34.2 & 34.4 & 34.4 & 50.4 & 50.8 & 51.4 \\ \hline
\texttt{06b1} & 768 & 6.2 & 12.5 & 37.5 & 37.5 & 6.2 & 17.71 & 15.01 & 34.4 & 32.0 & 34.4 & 36.9 & 36.6 & 44.2 & 40.6 & 39.9 & 39.9 & 35.8 & 35.6 & 35.9 & 41.7 & 40.5 & 40.9 & 43.2 & 44.1 & 44.3 \\ \hline
\texttt{06b2} & 384 & 6.2 & 18.8 & 43.8 & 31.2 & 0.0 & 17.27 & 12.78 & 39.0 & 39.8 & 42.8 & 49.3 & 46.8 & 49.5 & 44.0 & 46.4 & 48.3 & 41.9 & 42.4 & 45.0 & 48.1 & 48.5 & 49.1 & 46.4 & 46.3 & 45.8 \\ \hline
\texttt{06b3} & 768 & 1.6 & 31.2 & 34.4 & 31.2 & 1.6 & 16.51 & 11.86 & 42.0 & 44.5 & 51.2 & 38.7 & 38.6 & 41.2 & 47.4 & 48.1 & 49.1 & 40.4 & 39.4 & 38.8 & 34.9 & 33.8 & 33.8 & 46.7 & 48.4 & 48.9 \\ \hline
\texttt{06b4} & 384 & 6.2 & 6.2 & 43.8 & 43.8 & 0.0 & 18.64 & 15.30 & 27.9 & 26.6 & 30.3 & 22.4 & 22.1 & 22.8 & 43.4 & 43.4 & 42.6 & 33.9 & 33.6 & 34.7 & 32.4 & 31.8 & 31.6 & 43.4 & 43.3 & 43.0 \\ \hline
\texttt{06b5} & 768 & 1.6 & 18.8 & 34.4 & 43.8 & 1.6 & 18.47 & 15.31 & 35.1 & 34.2 & 41.6 & 28.2 & 28.8 & 33.6 & 41.1 & 41.7 & 42.7 & 34.9 & 34.6 & 35.3 & 38.5 & 39.7 & 40.8 & 41.4 & 40.5 & 40.0 \\ \hline
\texttt{06b6} & 384 & 1.6 & 18.8 & 34.4 & 43.8 & 1.6 & 15.82 & 13.30 & 45.4 & 44.1 & 46.2 & 39.4 & 36.8 & 36.7 & 43.6 & 43.4 & 42.4 & 37.2 & 35.5 & 34.7 & 32.2 & 28.6 & 27.7 & 42.2 & 40.9 & 40.4 \\ \hline
\texttt{06b7} & 384 & 0.0 & 37.5 & 25.0 & 37.5 & 0.0 & 14.91 & 12.00 & 49.4 & 52.4 & 57.2 & 68.7 & 73.4 & 74.7 & 51.0 & 52.8 & 54.2 & 44.0 & 43.1 & 40.9 & 63.4 & 62.7 & 59.8 & 49.5 & 49.1 & 48.8 \\ \hline
\texttt{06b9} & 384 & 1.6 & 18.8 & 21.9 & 43.8 & 14.1 & 16.57 & 16.88 & 40.4 & 35.8 & 30.9 & 36.9 & 33.6 & 34.5 & 42.8 & 43.2 & 43.0 & 28.1 & 25.9 & 28.4 & 26.3 & 24.7 & 26.4 & 40.0 & 38.9 & 39.2 \\ \hline
\texttt{06bd} & 384 & 0.0 & 31.2 & 18.8 & 43.8 & 6.2 & 16.91 & 16.06 & 40.4 & 42.5 & 43.8 & 60.0 & 61.7 & 63.6 & 44.9 & 43.8 & 42.4 & 30.8 & 32.0 & 30.0 & 43.2 & 41.2 & 40.2 & 40.7 & 40.2 & 39.5 \\ \hline
\texttt{06f0} & 96 & 6.2 & 12.5 & 62.5 & 12.5 & 6.2 & 17.12 & 10.73 & 50.2 & 52.9 & 43.8 & 53.3 & 57.8 & 58.1 & 45.9 & 44.7 & 44.5 & 48.4 & 44.1 & 39.4 & 55.9 & 55.4 & 54.2 & 47.9 & 48.9 & 49.5 \\ \hline
\texttt{06f1} & 384 & 1.6 & 18.8 & 46.9 & 18.8 & 14.1 & 16.43 & 11.91 & 51.5 & 52.4 & 52.5 & 48.9 & 48.2 & 44.1 & 44.8 & 46.0 & 48.2 & 45.6 & 46.9 & 50.0 & 45.8 & 44.8 & 42.2 & 46.4 & 46.5 & 47.0 \\ \hline
\texttt{06f2} & 384 & 1.6 & 18.8 & 59.4 & 18.8 & 1.6 & 17.67 & 11.41 & 32.6 & 35.6 & 40.3 & 41.9 & 43.1 & 51.7 & 41.5 & 42.5 & 42.5 & 41.9 & 39.8 & 43.1 & 50.1 & 51.0 & 52.7 & 43.0 & 43.5 & 43.4 \\ \hline
\texttt{06f6} & 96 & 0.0 & 25.0 & 50.0 & 25.0 & 0.0 & 14.75 & 10.56 & 73.4 & 74.4 & 72.8 & 60.5 & 69.6 & 73.6 & 47.2 & 48.0 & 47.1 & 48.9 & 49.6 & 48.8 & 44.9 & 42.2 & 43.1 & 47.4 & 47.8 & 47.9 \\ \hline
\texttt{06f9} & 96 & 0.0 & 25.0 & 25.0 & 25.0 & 25.0 & 16.58 & 14.97 & 48.1 & 40.9 & 35.3 & 54.8 & 56.4 & 49.4 & 48.0 & 47.8 & 47.1 & 42.6 & 49.4 & 50.0 & 51.6 & 54.5 & 54.4 & 47.8 & 46.7 & 46.3 \\ \hline
\texttt{0776} & 96 & 0.0 & 25.0 & 50.0 & 25.0 & 0.0 & 17.31 & 10.73 & 36.4 & 31.8 & 36.6 & 37.8 & 38.2 & 45.3 & 48.2 & 48.9 & 48.6 & 57.4 & 65.0 & 67.8 & 58.2 & 63.8 & 67.7 & 51.2 & 50.9 & 50.8 \\ \hline
\texttt{0778} & 192 & 1.6 & 6.2 & 46.9 & 31.2 & 14.1 & 15.84 & 13.02 & 44.9 & 28.0 & 27.5 & 53.1 & 45.3 & 45.6 & 38.8 & 37.0 & 36.3 & 29.0 & 26.1 & 26.6 & 44.4 & 40.2 & 41.1 & 37.8 & 36.8 & 36.5 \\ \hline
\texttt{0779} & 192 & 0.0 & 25.0 & 25.0 & 25.0 & 25.0 & 16.02 & 13.66 & 52.4 & 45.2 & 38.8 & 43.8 & 37.2 & 29.8 & 49.5 & 48.0 & 47.0 & 32.2 & 31.4 & 31.2 & 29.8 & 29.5 & 30.9 & 45.7 & 44.5 & 43.6 \\ \hline
\texttt{077a} & 384 & 0.0 & 18.8 & 43.8 & 31.2 & 6.2 & 14.65 & 10.16 & 68.0 & 54.6 & 42.8 & 55.9 & 51.5 & 45.3 & 44.2 & 43.5 & 43.0 & 46.8 & 44.0 & 45.9 & 54.7 & 55.1 & 55.3 & 42.1 & 42.1 & 42.0 \\ \hline
\texttt{077e} & 192 & 1.6 & 31.2 & 34.4 & 31.2 & 1.6 & 14.65 & 10.26 & 52.0 & 55.4 & 54.4 & 51.8 & 52.2 & 48.8 & 42.7 & 43.5 & 45.2 & 50.5 & 57.2 & 56.6 & 48.3 & 51.2 & 51.6 & 42.2 & 42.6 & 41.7 \\ \hline
\texttt{07b0} & 192 & 6.2 & 6.2 & 68.8 & 18.8 & 0.0 & 16.77 & 11.31 & 35.9 & 36.1 & 36.2 & 41.5 & 40.3 & 39.2 & 41.0 & 39.3 & 38.7 & 41.9 & 39.9 & 39.1 & 46.9 & 47.1 & 47.3 & 42.5 & 42.9 & 42.7 \\ \hline
\texttt{07b1} & 768 & 1.6 & 18.8 & 59.4 & 18.8 & 1.6 & 15.91 & 10.88 & 49.4 & 48.2 & 47.8 & 45.8 & 47.3 & 48.1 & 42.6 & 42.4 & 40.9 & 46.1 & 48.8 & 49.4 & 46.3 & 45.7 & 44.5 & 43.6 & 43.1 & 42.9 \\ \hline
\texttt{07b4} & 768 & 1.6 & 6.2 & 59.4 & 31.2 & 1.6 & 18.74 & 13.52 & 20.8 & 24.0 & 24.1 & 23.9 & 27.0 & 28.6 & 41.0 & 39.2 & 38.2 & 37.5 & 40.6 & 45.3 & 37.2 & 36.2 & 35.8 & 40.9 & 40.3 & 39.1 \\ \hline
\texttt{07b5} & 384 & 0.0 & 25.0 & 50.0 & 25.0 & 0.0 & 16.13 & 10.51 & 39.0 & 40.2 & 41.9 & 43.6 & 45.4 & 46.6 & 53.0 & 53.1 & 53.2 & 44.0 & 41.6 & 44.1 & 51.8 & 53.6 & 53.6 & 51.8 & 51.5 & 50.8 \\ \hline
\texttt{07b6} & 768 & 0.0 & 18.8 & 43.8 & 31.2 & 6.2 & 17.59 & 13.48 & 30.8 & 28.5 & 32.8 & 36.4 & 34.5 & 32.2 & 34.9 & 36.2 & 36.6 & 37.4 & 39.9 & 39.7 & 31.9 & 30.8 & 33.9 & 38.9 & 39.5 & 38.5 \\ \hline
\texttt{07bc} & 384 & 0.0 & 12.5 & 50.0 & 37.5 & 0.0 & 18.59 & 12.74 & 34.5 & 33.2 & 32.5 & 34.6 & 35.0 & 38.4 & 37.0 & 35.3 & 34.8 & 37.1 & 35.0 & 30.6 & 45.6 & 45.3 & 44.4 & 36.7 & 36.2 & 34.6 \\ \hline
\texttt{07e0} & 96 & 6.2 & 0.0 & 87.5 & 0.0 & 6.2 & 15.81 & 9.12 & 32.2 & 41.6 & 49.4 & 35.2 & 38.0 & 41.4 & 39.8 & 39.9 & 40.2 & 66.4 & 76.1 & 70.6 & 56.8 & 65.8 & 58.9 & 46.3 & 48.1 & 50.5 \\ \hline
\texttt{07e1} & 384 & 1.6 & 6.2 & 71.9 & 6.2 & 14.1 & 15.97 & 9.60 & 51.7 & 42.9 & 40.6 & 49.4 & 47.7 & 41.6 & 41.9 & 41.2 & 42.0 & 52.9 & 46.9 & 49.4 & 52.3 & 47.8 & 43.3 & 40.3 & 39.3 & 39.6 \\ \hline
\texttt{07e2} & 384 & 1.6 & 6.2 & 84.4 & 6.2 & 1.6 & 18.71 & 10.86 & 20.8 & 29.6 & 35.0 & 19.6 & 24.7 & 33.8 & 37.8 & 38.3 & 37.9 & 47.1 & 51.1 & 59.7 & 47.9 & 55.6 & 64.7 & 41.7 & 41.9 & 41.1 \\ \hline
\texttt{07e3} & 384 & 0.0 & 18.8 & 68.8 & 6.2 & 6.2 & 17.03 & 9.93 & 36.4 & 50.2 & 53.8 & 39.6 & 44.8 & 45.8 & 38.3 & 38.3 & 39.8 & 62.9 & 70.5 & 68.4 & 57.0 & 60.2 & 59.2 & 44.6 & 45.0 & 45.0 \\ \hline
\texttt{07e6} & 192 & 0.0 & 12.5 & 75.0 & 12.5 & 0.0 & 18.69 & 10.71 & 30.8 & 28.9 & 35.6 & 32.1 & 31.1 & 33.4 & 39.3 & 40.9 & 41.4 & 48.2 & 52.1 & 53.1 & 46.4 & 53.2 & 60.2 & 43.9 & 46.1 & 47.0 \\ \hline
\texttt{07e9} & 192 & 0.0 & 12.5 & 50.0 & 12.5 & 25.0 & 16.28 & 10.73 & 32.8 & 26.0 & 35.0 & 44.9 & 38.9 & 42.2 & 41.5 & 41.5 & 42.4 & 39.9 & 32.8 & 34.4 & 53.3 & 51.4 & 50.0 & 44.3 & 44.3 & 43.8 \\ \hline
\texttt{07f0} & 192 & 1.6 & 6.2 & 84.4 & 6.2 & 1.6 & 14.42 & 9.30 & 63.1 & 62.9 & 62.8 & 67.8 & 68.4 & 64.4 & 52.6 & 50.7 & 48.9 & 64.4 & 63.5 & 66.2 & 70.4 & 70.4 & 69.2 & 57.9 & 57.2 & 55.2 \\ \hline
\texttt{07f1} & 192 & 0.0 & 18.8 & 68.8 & 6.2 & 6.2 & 13.51 & 8.43 & 81.8 & 65.2 & 62.5 & 88.7 & 77.9 & 71.6 & 49.9 & 49.0 & 47.3 & 64.6 & 58.5 & 54.7 & 73.6 & 67.1 & 64.1 & 51.5 & 50.5 & 49.3 \\ \hline
\texttt{07f2} & 384 & 0.0 & 12.5 & 75.0 & 12.5 & 0.0 & 17.12 & 9.95 & 34.8 & 36.8 & 40.3 & 36.3 & 37.6 & 43.8 & 47.8 & 47.8 & 48.0 & 59.1 & 63.6 & 61.3 & 53.4 & 57.3 & 60.3 & 49.3 & 49.1 & 48.8 \\ \hline
\texttt{07f8} & 192 & 0.0 & 6.2 & 68.8 & 18.8 & 6.2 & 16.02 & 11.31 & 33.4 & 37.6 & 40.9 & 45.5 & 51.2 & 49.7 & 41.3 & 40.9 & 40.7 & 46.9 & 48.4 & 49.4 & 51.4 & 52.0 & 51.9 & 43.7 & 43.2 & 42.3 \\ \hline
\texttt{0ff0} & 12 & 0.0 & 0.0 & 100.0 & 0.0 & 0.0 & 10.74 & 5.66 & 100.0 & 100.0 & 100.0 & 99.8 & 100.0 & 99.7 & 54.1 & 48.2 & 44.1 & 100.0 & 100.0 & 100.0 & 100.0 & 100.0 & 100.0 & 55.1 & 51.9 & 48.8 \\ \hline
\texttt{1668} & 16 & 6.2 & 0.0 & 37.5 & 0.0 & 56.2 & 13.78 & 8.00 & 59.0 & 33.0 & 13.4 & 57.8 & 35.8 & 23.8 & 34.2 & 31.3 & 29.4 & 59.1 & 40.8 & 14.7 & 53.6 & 46.6 & 29.4 & 34.2 & 32.3 & 30.7 \\ \hline
\texttt{1669} & 32 & 1.6 & 6.2 & 9.4 & 6.2 & 76.6 & 16.55 & 17.23 & 50.6 & 27.8 & 7.5 & 55.7 & 39.4 & 23.6 & 36.6 & 33.5 & 32.1 & 23.3 & 26.4 & 16.2 & 36.9 & 34.4 & 29.2 & 33.8 & 31.8 & 29.2 \\ \hline
\texttt{166a} & 128 & 1.6 & 6.2 & 46.9 & 6.2 & 39.1 & 15.37 & 9.66 & 49.8 & 42.0 & 16.6 & 58.0 & 45.4 & 27.2 & 37.0 & 34.2 & 32.4 & 50.4 & 49.8 & 41.6 & 49.2 & 43.7 & 37.5 & 37.1 & 35.6 & 35.2 \\ \hline
\texttt{166b} & 64 & 0.0 & 18.8 & 18.8 & 6.2 & 56.2 & 16.62 & 14.97 & 56.1 & 44.9 & 20.6 & 56.8 & 33.1 & 22.7 & 41.4 & 39.9 & 39.7 & 44.2 & 46.0 & 32.8 & 23.4 & 16.1 & 13.4 & 38.6 & 36.4 & 35.0 \\ \hline
\texttt{166e} & 192 & 0.0 & 12.5 & 50.0 & 12.5 & 25.0 & 15.50 & 10.31 & 62.3 & 58.4 & 27.8 & 70.8 & 58.5 & 35.2 & 43.7 & 41.1 & 39.5 & 56.6 & 51.0 & 39.4 & 52.7 & 44.1 & 37.8 & 43.4 & 41.9 & 40.3 \\ \hline
\texttt{167e} & 128 & 1.6 & 18.8 & 46.9 & 18.8 & 14.1 & 13.54 & 8.00 & 89.1 & 73.4 & 55.3 & 83.1 & 76.3 & 58.8 & 46.0 & 44.4 & 43.1 & 63.1 & 52.4 & 50.0 & 63.8 & 58.7 & 54.1 & 43.3 & 43.4 & 43.2 \\ \hline
\texttt{1681} & 32 & 14.1 & 6.2 & 9.4 & 56.2 & 14.1 & 13.56 & 16.97 & 76.9 & 58.1 & 53.4 & 62.4 & 43.2 & 34.7 & 46.6 & 43.9 & 43.1 & 19.5 & 10.2 & 8.4 & 29.4 & 26.3 & 26.6 & 39.9 & 40.2 & 40.7 \\ \hline
\texttt{1683} & 192 & 6.2 & 12.5 & 12.5 & 62.5 & 6.2 & 14.71 & 18.65 & 58.2 & 44.8 & 34.4 & 54.7 & 48.6 & 37.2 & 40.4 & 40.4 & 40.0 & 18.8 & 17.6 & 21.6 & 26.5 & 23.8 & 23.0 & 36.5 & 36.5 & 36.7 \\ \hline
\texttt{1686} & 192 & 6.2 & 6.2 & 18.8 & 68.8 & 0.0 & 16.79 & 17.66 & 30.8 & 28.6 & 29.4 & 32.9 & 32.1 & 32.8 & 39.2 & 38.2 & 38.1 & 26.5 & 24.8 & 24.7 & 22.4 & 24.1 & 25.2 & 37.2 & 37.3 & 37.7 \\ \hline
\texttt{1687} & 384 & 1.6 & 18.8 & 9.4 & 68.8 & 1.6 & 15.76 & 19.55 & 44.9 & 40.5 & 41.6 & 42.8 & 38.1 & 36.6 & 47.2 & 46.9 & 47.8 & 23.2 & 18.9 & 22.2 & 28.8 & 28.2 & 29.7 & 41.2 & 41.0 & 42.7 \\ \hline
\texttt{1689} & 128 & 6.2 & 6.2 & 18.8 & 43.8 & 25.0 & 15.59 & 18.60 & 51.2 & 40.6 & 23.4 & 45.6 & 32.4 & 19.4 & 43.6 & 40.0 & 38.3 & 23.0 & 21.1 & 24.7 & 28.7 & 28.6 & 22.8 & 37.0 & 35.5 & 34.5 \\ \hline
\texttt{168b} & 384 & 1.6 & 18.8 & 21.9 & 43.8 & 14.1 & 16.85 & 16.97 & 32.5 & 34.9 & 30.9 & 40.6 & 39.8 & 38.8 & 42.2 & 41.7 & 41.5 & 29.5 & 34.2 & 33.8 & 45.4 & 45.8 & 46.4 & 39.8 & 39.1 & 39.9 \\ \hline
\texttt{168e} & 384 & 1.6 & 18.8 & 34.4 & 43.8 & 1.6 & 17.67 & 15.03 & 40.2 & 42.4 & 53.1 & 46.5 & 49.1 & 51.1 & 40.6 & 41.1 & 41.0 & 37.5 & 38.4 & 37.8 & 52.2 & 54.4 & 56.4 & 40.2 & 40.0 & 39.7 \\ \hline
\texttt{1696} & 128 & 1.6 & 6.2 & 9.4 & 81.2 & 1.6 & 14.35 & 17.38 & 56.6 & 54.0 & 43.1 & 62.7 & 56.6 & 44.7 & 38.2 & 35.9 & 35.0 & 31.9 & 27.6 & 27.5 & 36.4 & 33.8 & 29.8 & 29.2 & 27.4 & 27.2 \\ \hline
\texttt{1697} & 64 & 0.0 & 25.0 & 0.0 & 75.0 & 0.0 & 11.76 & 18.78 & 85.4 & 72.2 & 50.6 & 76.8 & 67.3 & 56.4 & 50.0 & 47.7 & 45.8 & 34.4 & 37.1 & 43.1 & 32.6 & 32.2 & 32.7 & 38.8 & 37.1 & 36.5 \\ \hline
\texttt{1698} & 192 & 6.2 & 0.0 & 37.5 & 50.0 & 6.2 & 18.65 & 16.88 & 28.0 & 14.2 & 12.5 & 29.8 & 30.6 & 30.5 & 36.7 & 34.8 & 34.2 & 31.0 & 29.2 & 22.8 & 25.7 & 22.2 & 22.2 & 35.2 & 35.2 & 35.3 \\ \hline
\texttt{1699} & 384 & 1.6 & 6.2 & 21.9 & 56.2 & 14.1 & 15.97 & 19.16 & 39.5 & 34.0 & 31.2 & 39.1 & 36.2 & 35.0 & 36.2 & 35.0 & 34.1 & 19.4 & 16.8 & 14.7 & 27.5 & 27.6 & 27.2 & 32.7 & 32.0 & 30.9 \\ \hline
\texttt{169a} & 768 & 1.6 & 6.2 & 34.4 & 56.2 & 1.6 & 18.71 & 17.37 & 19.6 & 22.5 & 23.8 & 22.1 & 27.1 & 27.3 & 38.6 & 40.1 & 41.6 & 30.6 & 28.5 & 28.7 & 32.4 & 33.3 & 32.8 & 41.1 & 42.3 & 42.2 \\ \hline
\texttt{169b} & 384 & 0.0 & 18.8 & 18.8 & 56.2 & 6.2 & 17.02 & 18.61 & 35.4 & 45.4 & 45.0 & 34.5 & 32.0 & 31.1 & 43.8 & 43.7 & 43.6 & 29.6 & 27.8 & 28.4 & 24.3 & 23.2 & 24.2 & 39.6 & 38.2 & 37.9 \\ \hline
\texttt{169e} & 192 & 0.0 & 12.5 & 25.0 & 62.5 & 0.0 & 17.14 & 15.48 & 33.4 & 30.4 & 32.8 & 28.3 & 26.8 & 31.2 & 45.5 & 45.4 & 44.3 & 42.2 & 44.5 & 40.3 & 31.4 & 29.6 & 26.7 & 39.8 & 37.9 & 37.4 \\ \hline
\texttt{16a9} & 192 & 1.6 & 6.2 & 21.9 & 31.2 & 39.1 & 16.42 & 18.99 & 38.8 & 24.0 & 16.2 & 45.9 & 35.1 & 25.9 & 34.3 & 33.2 & 33.7 & 20.4 & 16.9 & 18.8 & 27.4 & 29.6 & 29.1 & 33.8 & 33.7 & 33.8 \\ \hline
\texttt{16ac} & 384 & 1.6 & 6.2 & 46.9 & 31.2 & 14.1 & 18.64 & 14.96 & 22.4 & 18.1 & 16.2 & 29.7 & 26.4 & 25.2 & 37.0 & 38.4 & 41.3 & 33.2 & 31.9 & 31.2 & 44.6 & 41.7 & 40.3 & 36.5 & 36.1 & 35.9 \\ \hline
\texttt{16ad} & 384 & 0.0 & 12.5 & 25.0 & 37.5 & 25.0 & 17.30 & 18.59 & 28.4 & 24.0 & 25.3 & 46.3 & 39.1 & 36.2 & 38.5 & 38.2 & 38.5 & 26.0 & 26.0 & 25.0 & 32.2 & 33.2 & 32.7 & 36.9 & 35.9 & 34.6 \\ \hline
\texttt{16bc} & 384 & 0.0 & 6.2 & 43.8 & 43.8 & 6.2 & 18.55 & 16.16 & 17.8 & 13.9 & 15.9 & 30.8 & 28.2 & 29.1 & 35.1 & 35.9 & 35.6 & 29.0 & 30.4 & 31.2 & 40.4 & 39.7 & 39.8 & 34.1 & 33.9 & 33.8 \\ \hline
\texttt{16e9} & 64 & 0.0 & 6.2 & 18.8 & 18.8 & 56.2 & 16.49 & 18.80 & 44.0 & 21.4 & 12.2 & 48.9 & 30.1 & 23.3 & 41.8 & 39.2 & 37.5 & 19.4 & 18.4 & 8.8 & 29.6 & 25.1 & 26.2 & 37.8 & 36.7 & 35.9 \\ \hline
\texttt{177e} & 32 & 6.2 & 25.0 & 37.5 & 25.0 & 6.2 & 13.08 & 8.94 & 69.0 & 86.8 & 80.9 & 78.2 & 84.4 & 75.0 & 56.0 & 53.8 & 51.2 & 68.1 & 78.4 & 72.2 & 65.7 & 69.5 & 65.0 & 50.7 & 49.0 & 47.2 \\ \hline
\texttt{178e} & 96 & 0.0 & 25.0 & 50.0 & 25.0 & 0.0 & 14.75 & 11.03 & 74.5 & 74.2 & 74.4 & 71.4 & 71.4 & 72.0 & 43.0 & 43.7 & 44.4 & 40.5 & 34.5 & 32.8 & 51.0 & 50.2 & 48.6 & 42.6 & 43.8 & 43.8 \\ \hline
\texttt{1796} & 64 & 0.0 & 18.8 & 18.8 & 56.2 & 6.2 & 17.17 & 17.42 & 44.1 & 33.1 & 40.3 & 47.1 & 45.8 & 48.1 & 46.1 & 44.0 & 43.4 & 35.4 & 42.9 & 48.1 & 39.0 & 41.0 & 40.6 & 41.5 & 39.8 & 38.3 \\ \hline
\texttt{1798} & 384 & 1.6 & 6.2 & 59.4 & 31.2 & 1.6 & 18.95 & 13.02 & 27.0 & 17.6 & 17.5 & 31.7 & 25.4 & 27.0 & 37.7 & 37.7 & 39.2 & 37.6 & 39.4 & 41.6 & 37.9 & 38.1 & 40.6 & 41.7 & 41.7 & 42.0 \\ \hline
\texttt{179a} & 384 & 0.0 & 12.5 & 50.0 & 37.5 & 0.0 & 18.73 & 14.88 & 32.2 & 32.4 & 35.6 & 36.5 & 37.3 & 36.9 & 42.2 & 42.7 & 41.8 & 38.5 & 36.2 & 37.8 & 44.5 & 45.0 & 46.2 & 40.9 & 40.6 & 40.2 \\ \hline
\texttt{17ac} & 384 & 0.0 & 6.2 & 68.8 & 18.8 & 6.2 & 19.14 & 11.48 & 26.8 & 24.2 & 24.1 & 29.3 & 27.2 & 27.7 & 35.1 & 33.0 & 32.6 & 38.4 & 38.2 & 39.7 & 33.7 & 34.0 & 37.5 & 37.1 & 37.1 & 37.7 \\ \hline
\texttt{17e8} & 32 & 0.0 & 0.0 & 75.0 & 0.0 & 25.0 & 14.20 & 8.00 & 75.9 & 67.0 & 25.3 & 61.0 & 54.5 & 41.7 & 39.4 & 37.7 & 35.6 & 96.0 & 80.6 & 29.1 & 81.5 & 66.0 & 48.8 & 43.0 & 41.8 & 39.7 \\ \hline
\texttt{18e7} & 32 & 0.0 & 25.0 & 0.0 & 75.0 & 0.0 & 12.97 & 21.92 & 73.0 & 68.9 & 69.1 & 72.8 & 60.1 & 56.6 & 41.6 & 40.1 & 39.5 & 3.0 & 0.2 & 0.0 & 18.4 & 14.2 & 13.6 & 35.1 & 34.3 & 33.8 \\ \hline
\texttt{19e1} & 96 & 1.6 & 6.2 & 34.4 & 56.2 & 1.6 & 18.59 & 18.78 & 15.1 & 3.5 & 6.9 & 30.6 & 24.4 & 24.1 & 34.1 & 33.8 & 33.2 & 23.9 & 26.5 & 32.2 & 31.9 & 33.9 & 33.8 & 32.7 & 33.0 & 33.0 \\ \hline
\texttt{19e3} & 192 & 0.0 & 12.5 & 25.0 & 62.5 & 0.0 & 18.74 & 18.82 & 25.4 & 24.0 & 25.6 & 26.2 & 23.8 & 26.7 & 36.2 & 36.4 & 37.1 & 27.8 & 29.9 & 27.2 & 36.5 & 36.8 & 38.3 & 36.8 & 36.9 & 36.7 \\ \hline
\texttt{19e6} & 192 & 0.0 & 6.2 & 18.8 & 68.8 & 6.2 & 16.03 & 18.81 & 29.8 & 30.8 & 28.4 & 36.6 & 36.9 & 43.6 & 41.4 & 38.4 & 36.2 & 22.8 & 20.9 & 22.8 & 27.3 & 24.9 & 25.9 & 35.5 & 35.1 & 35.4 \\ \hline
\texttt{1bd8} & 24 & 0.0 & 0.0 & 100.0 & 0.0 & 0.0 & 19.51 & 9.80 & 0.9 & 0.9 & 6.9 & 6.6 & 10.1 & 17.2 & 36.3 & 38.1 & 39.3 & 74.3 & 92.2 & 98.1 & 61.5 & 79.9 & 94.1 & 43.8 & 46.9 & 48.4 \\ \hline
\texttt{1be4} & 96 & 0.0 & 0.0 & 50.0 & 50.0 & 0.0 & 19.51 & 16.00 & 1.2 & 0.8 & 1.6 & 7.5 & 8.4 & 12.3 & 30.5 & 30.4 & 31.3 & 45.8 & 49.8 & 50.0 & 44.5 & 46.2 & 50.0 & 33.6 & 33.4 & 33.0 \\ \hline
\texttt{1ee1} & 48 & 0.0 & 0.0 & 25.0 & 50.0 & 25.0 & 14.19 & 22.07 & 47.2 & 22.5 & 16.2 & 46.1 & 27.1 & 17.5 & 31.7 & 29.9 & 29.6 & 5.5 & 0.0 & 0.3 & 15.7 & 12.8 & 12.5 & 30.2 & 29.7 & 28.9 \\ \hline
\texttt{3cc3} & 8 & 0.0 & 0.0 & 0.0 & 100.0 & 0.0 & 10.74 & 16.00 & 98.5 & 99.4 & 98.4 & 94.8 & 90.8 & 77.3 & 51.9 & 43.9 & 38.0 & 68.8 & 81.9 & 37.5 & 42.8 & 42.6 & 40.0 & 34.4 & 33.1 & 32.0 \\ \hline
\texttt{6996} & 2 & 0.0 & 0.0 & 0.0 & 0.0 & 100.0 & 19.58 & 16.00 & 37.1 & 8.2 & 0.0 & 38.4 & 15.6 & 0.2 & 32.0 & 28.4 & 27.3 & 8.0 & 5.9 & 0.0 & 15.4 & 16.9 & 2.3 & 27.4 & 24.1 & 20.6 \\ \hline
\end{longtable}